\documentclass[10pt,twocolumn,letterpaper]{article}

\usepackage[pagenumbers]{cvpr} 

\newcommand{\maketitlesupplementaryonecolumn}{%
  \onecolumn
  \raggedbottom 
  \begin{center}
    \Large
    \textbf{\thetitle}\\
    \vspace{0.5em}Supplementary Material\\
    \vspace{1.0em}
  \end{center}
}

\definecolor{cvprblue}{rgb}{0.21,0.49,0.74}
\usepackage[pagebackref,breaklinks,colorlinks,allcolors=cvprblue]{hyperref}
\usepackage{amsmath}
\usepackage{amssymb}
\usepackage{dsfont}
\usepackage{algorithm}
\usepackage{algpseudocode}
\usepackage{subcaption}
\usepackage{xcolor}
\usepackage{graphicx}
\usepackage{booktabs}
\usepackage{caption}
\usepackage{tabularx}
\usepackage{pifont}
\usepackage{titletoc}
\usepackage{tcolorbox}
\usepackage[labelfont=bf]{caption}
\usepackage{longtable}
 
\algnewcommand{\Continue}{\textbf{continue}}
\algnewcommand{\IfThen}[2]{\State \algorithmicif\ #1\ \algorithmicthen\ #2}
\algnewcommand{\StageComment}[1]{\Statex \hspace{\algorithmicindent}\textcolor{gray}{$\triangleright$ \textit{#1}}}

\def\confName{CVPR}
\def\confYear{2027}

\definecolor{okgreen}{HTML}{2E7D32}
\definecolor{nored}{HTML}{C62828}
\newcommand{\ok}{\textcolor{okgreen}{\ding{51}}}
\newcommand{\no}{\textcolor{nored}{\ding{55}}}

\title{Counterfactual Concept Edits for Grounded Analysis of Representations and Steering in Vision Models}

\author{%
  Vladimir Zaigrajew$^{1,2}$ \quad
  Maximilian Dreyer$^{3,4}$ \quad
  Marcin Jachmann$^{1}$ \\
  Wojciech Samek$^{3,4,5}$ \quad
  Przemysław Biecek$^{1,2,6}$ \\[4pt]
  \mdseries $^{1}$Centre for Credible AI \quad
            $^{2}$Warsaw University of Technology \quad
            $^{3}$Fraunhofer Heinrich Hertz Institute \\
            $^{4}$Layerwise \quad
            $^{5}$Technical University of Berlin \quad
            $^{6}$University of Warsaw \\[4pt]
\mdseries\small\texttt{vladimir.zaigrajew.dokt@pw.edu.pl} \\
}

\begin{document}
\maketitle

\begin{abstract}
Vision foundation models such as CLIP, DINOv2 and SigLIP can encode biases and rely on spurious features. Steering addresses this by editing internal representations at inference time to add or remove a concept. 
However, steering is often unreliable, as an intervention that works on some inputs has little effect on others or even degrades the model's output. 
These failures are hard to diagnose, as no ground truth exists
for the correctly steered representation of a given image.
To provide this ground truth, we introduce the Visual Minimal Concept Editing (VMCE) protocol, which edits real images with instruction-based editing models and, through sampling and verification, yields counterfactuals that \emph{differ only in a single defined concept}. 
On a counterfactual dataset built
from CelebA, we find that a concept is carried by the direction, not
the magnitude, of the shift between an image and its counterfactual in
activation space. This direction varies with the source image, so no
single steering vector captures the concept.
We therefore propose Local DiffMean, which weights per-sample
directions by proximity to the input and, without learned parameters,
matches a gradient-trained MLP while outperforming all other evaluated
steering methods.
At intermediate layers, concepts are already linearly decodable from the CLS (or pooled) token, yet even ground-truth directions barely change the output, as later layers largely undo the intervention.
The source code will be made available soon.
\end{abstract}

\section{Introduction}

Vision and language models have become increasingly capable over the years, leading to their widespread adoption across various domains. However, as they become more capable, their size and architectural complexity have also increased. Understanding what they perceive, how they reason, and, importantly, how they make decisions has become even harder. 
To improve our understanding, numerous methods from the fields of explainable AI (XAI)~\citep{tjoa2020survey,holzinger2022explainable} and  mechanistic interpretability~\citep{bereska2024mechanistic} have been developed. 
The mechanistic interpretability field moves beyond input heatmaps~\citep{selvaraju2017grad,sundararajan2017axiomatic} to reverse-engineer internal mechanisms, explaining and controlling predictions through human-understandable concepts~\citep{fel2023craft,achtibat2023attribution,bau2017network,golimblevskaia2026circuit}.

\begin{figure*}[t]
  \centering
  \includegraphics[width=\linewidth]{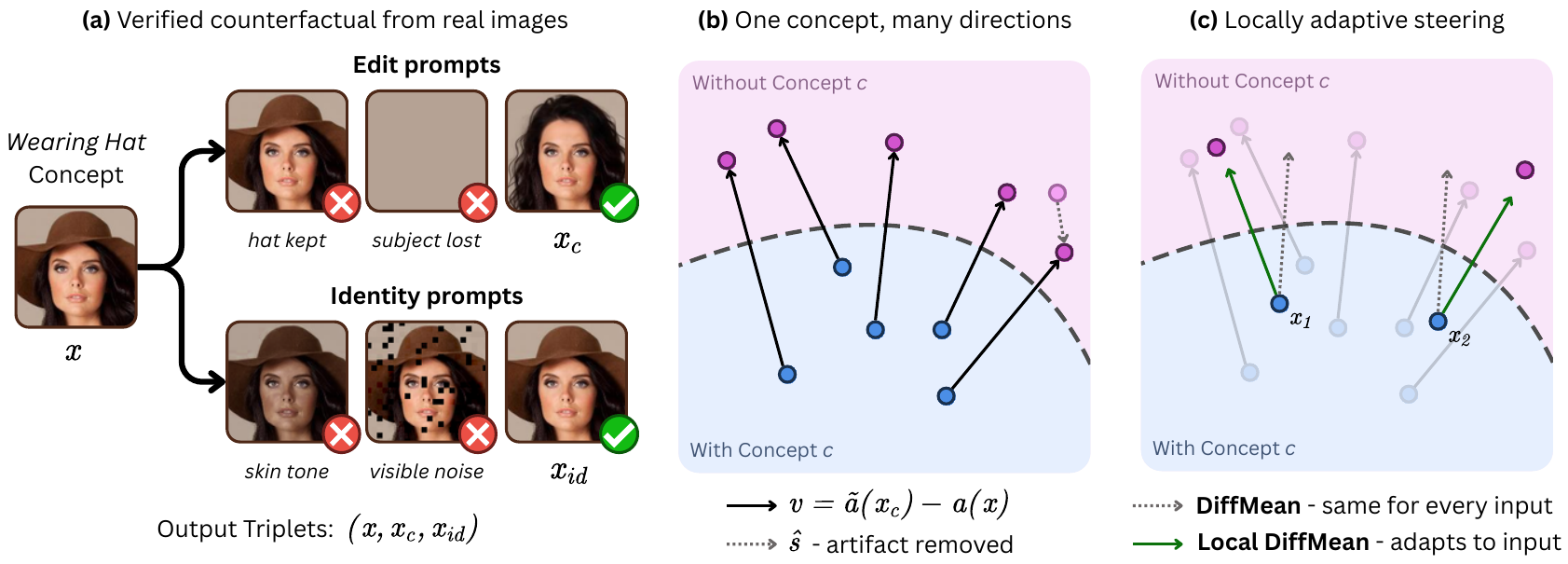}
  \caption{\textbf{Overview of VMCE and Local DiffMean.}
  \textbf{(a)} An edit model turns a real image $x$ into candidate edits that alter a concept $c$ (\eg, \texttt{Wearing Hat}). We keep as $x_c$ the candidate that changes the concept's presence while staying most similar to $x$, and, with an identity prompt $p_{\mathrm{id}}$, generate a reconstruction $x_{\mathrm{id}}$ that carries the same editing artifacts but leaves the image unchanged (see \Cref{alg:vmce}).
  \textbf{(b)} In the representation space of a vision foundational model, we estimate the artifact direction $\hat{s}$ from $x$ and $x_{\mathrm{id}}$ and remove it from $a(x_c)$. The difference between the cleaned $\tilde{a}(x_c)$ and $a(x)$ is the ground-truth (GT) concept direction $v$, which we use to analyze representations and to evaluate steering.
  \textbf{(c)} The directions $v$ of a concept share a common orientation but vary with the source image. Local DiffMean weights each training direction by the proximity of its source image to the input, which yields steering vectors better aligned with $v$.}
  \label{fig:main}
\end{figure*}

Steering turns concept-based explanations into causal interventions by editing the model's internal representations at inference time to impose or remove concepts~\citep{li2023inferencetime,zou2023representation,rimsky2024steering,zaigrajew2025interpreting}, \eg, \texttt{Sycophancy} or \texttt{Gender}. It has been applied successfully in both language~\citep{li2023inferencetime,zou2023representation,rimsky2024steering,beaglehole2026toward} and vision~\citep{dreyer2024hope,bareeva2024reactive}, where its main use is concept erasure~\citep{anders2022finding,wang2019balanced}. Yet studies have revealed that steering methods generalize poorly both in- and out-of-distribution~\citep{tan2024analysing}, push models into out-of-distribution internal states~\citep{mishra2026steered}, can be counteracted by self-repair in later layers~\citep{mcgrath2023hydra}, and show systematic failure modes and marginal gains on recent benchmarks~\citep{wu2025axbench,zaigrajew2026swordbench}. However, why steering fails in these cases remains unclear: without realistic ground-truth data, we cannot reliably study how concepts form, whether they are linear~\citep{park2024the}, or how interventions propagate through layers.

In real images, a concept rarely varies in isolation, so contrasting images with and without it entangles the concept with everything else that differs between them, and the resulting concept directions are noisy. Alternatively, synthetic data can be generated as exact pairs that differ only in the concept and thus provide an ideal ground truth, but they are far simpler than real images, so findings transfer poorly to real data~\citep{campi2025towards,astolfi2026a}.

We address this gap by \textbf{introducing Visual Minimal Concept Editing (VMCE), a protocol that generates counterfactual image pairs for analyzing concept representations and steering.} VMCE uses image-editing models to change a single concept in a real image, oversamples candidate edits, and keeps only those verified to differ from the source in that concept alone. The pairs therefore preserve real-world complexity while differing only in one concept. By running the model on a counterfactual image pair, we can extract and analyze a ground-truth target at every layer, namely the representation that steering the source image should produce. To our knowledge, VMCE is the first source of paired real-image counterfactuals that supports both analyzing how vision models form concepts internally (see \Cref{fig:main}) and evaluating steering against ground-truth targets. Using VMCE, we explain limitations of popular steering methods such as DiffMean~\citep{li2023inferencetime,rimsky2024steering} and improve DiffMean by weighting each direction according to the proximity of its source image to the steered image.

\textbf{Our contributions are as follows.} \textbf{(1)} We introduce VMCE, a protocol that generates counterfactuals from \emph{real} images (rather than synthetic ones \citep{astolfi2026a}) that differ only in a given concept. Following \citet{le2023cococounterfactuals}, we combine oversampling with verification and selection so that each pair differs only in the given concept. \textbf{(2)} Using VMCE, we analyze the geometry of paired representations and the concept directions between them, showing how these directions change across layers and why a concept cannot be captured by a single direction. \textbf{(3)} This allows us to evaluate popular steering methods against a measurable ground-truth target, at the output and at intermediate layers. \textbf{(4)} We propose Local DiffMean, the input-aware variant of DiffMean that outperforms it. Furthermore, at intermediate layers, we show that gradient-based steering trained directly on VMCE targets performs best, exposing the limits of classical methods.

\section{Related Work}

\textbf{Counterfactual data from generative models.}
Counterfactuals are samples that are semantically similar to an analyzed data point yet yield a different model prediction, typically obtained by minimally changing the input~\citep{pludowski2025mascots,sobieski2024global,sobieski2026auditing}. The notion has recently been extended to concepts, with pairs that differ only in a given attribute, obtained either in the latent space of a model~\citep{kim2023grounding,zaigrajew2025interpreting} or in the input space~\citep{le2023cococounterfactuals}. Input-space pairs can be generated by steering a diffusion model along concept directions of a frozen vision encoder~\citep{bender2026towards}, but this requires aligning two separately trained models and inherits the biases of both. A simpler alternative is to generate synthetic concept sets from text, but their agreement with steering vectors from real data decreases as concepts become more complex~\citep{campi2025towards,astolfi2026a}, and the generated image pairs often differ in more than the concept. COCO-Counterfactuals~\citep{le2023cococounterfactuals} addresses this with Prompt-to-Prompt~\citep{hertz2023prompttoprompt}, which alters the prompt during diffusion so that the image changes minimally, and then filters oversampled pairs by CLIP similarity. \citet{astolfi2026a} mitigate both problems with a text-guided editing model that modifies real images based on a prompt, but use these edits only for evaluation and still train on synthetic images. VMCE retains the oversample-and-filter design of COCO-Counterfactuals but edits real images with instruction-based editing models~\citep{brooks2023instructpix2pix,labs2025flux,flux-2-2025,wu2025qwen}, which preserves the complexity of natural images, and uses the resulting pairs for both training and evaluation.

\textbf{Internal representations of vision models.}
In vision, early work visualized the inputs that maximally activate a feature~\citep{zeiler2014visualizing,olah2017feature} and showed that convolutional networks build features hierarchically, from low-level patterns in shallow layers to abstract ones in deeper layers~\citep{zeiler2014visualizing,lecun2015deep}, whereas vision transformers (ViTs) keep more uniform representations across depth~\citep{raghu2021do}. To locate where information emerges, linear probes have become the standard tool for measuring decodability at each layer~\citep{alain2017understanding}, and to analyze how representations evolve, several works have compared them across layers~\citep{raghu2021do,vilas2023analyzing,jiang2025tracing}. Beyond locating where task-relevant features emerge, neuron-level analyzes have shown that single units respond to human-interpretable patterns~\citep{bau2017network,achtibat2023attribution,zaigrajew2026line}, and because concepts are often represented in superposition~\citep{elhage2022superposition,bricken2023monosemanticity}, sparse autoencoders have become a primary tool for extracting monosemantic concepts~\citep{bricken2023monosemanticity,gao2025scaling,zaigrajew2025interpreting}. Such analyzes underpin concept-based explanations~\citep{kim2018interpretability}, circuit discovery~\citep{golimblevskaia2026circuit}, and bias detection~\citep{dreyer2025mechanistic}. In this work, we use linear probes, CKA~\citep{kornblith2019similarity,csiszarik2021similarity}, and cosine similarity between layers to study where concepts emerge and how their representations evolve through subsequent layers, which in turn helps explain steering.

\textbf{Steering methods and their limits.}
Concept activation vectors (CAVs) represent a concept as a direction in activation space~\citep{kim2018interpretability}, and steering acts on this direction by adding or subtracting it from the representation at inference time. In NLP, steering has become a prominent tool for controlling model behavior~\citep{li2023inferencetime,zou2023representation,rimsky2024steering,beaglehole2026toward}. In vision, it has mainly been used for model correction~\citep{dreyer2024hope,bareeva2024reactive}, akin to concept erasure in NLP~\citep{ravfogel2020null,belrose2023leace}, and has recently been applied to biomedical vision-language models~\citep{koleilat2026evisteer}. Most steering methods assume the \emph{linear representation hypothesis}~\citep{nanda2023emergent,park2024the} and are linear: DiffMean~\citep{li2023inferencetime,rimsky2024steering}, linear classifiers as in CAVs~\citep{kim2018interpretability}, LAT~\citep{zou2023representation}, optimal transport in Linear-AcT~\citep{rodriguez2025controlling}, and neuron dampening in AurA~\citep{suau2024whispering}. Non-linear methods steer along the data manifold using information geometry in Dual steering~\citep{park2026the}, numerically solve an ODE in ODESteer~\citep{zhao2026odesteer}, or train a steering network~\citep{parekh2026learning}. 
Another line of work hypothesizes that concept directions vary across inputs~\citep{li2026steering} and builds input-dependent directions from clusters of positive and negative samples~\citep{wang2026ideea}. VMCE lets us measure this variation directly for matched pairs, which motivates the proposed Local DiffMean (\Cref{sec:local_diffmean}) as an input-aware improvement over DiffMean.
Despite this progress, steering is often unreliable~\citep{tan2024analysing,mishra2026steered,wu2025axbench}, and the linear representation hypothesis on which it rests is debated: some concepts lie on non-linear manifolds~\citep{sutter2025the,wurgaft2026manifold}, are multi-dimensional~\citep{engels2025not}, or require a non-Euclidean geometry~\citep{park2026the,geiger2026world}. 
Moreover, when steering is applied at intermediate layers, downstream computation can compensate for the intervention, a phenomenon known as the Hydra effect or self-repair~\citep{mcgrath2023hydra,rushing2024explorations,gandelsman2025interpreting,patrawala2025llm}. The VMCE data let us study steering in a controlled setup with paired data for training and evaluation, and trace layer by layer how self-repair largely undoes the intervention.

\section{Visual Minimal Concept Editing}

We present \textbf{V}isual \textbf{M}inimal \textbf{C}oncept \textbf{E}diting (VMCE), a protocol that alters the presence of a concept $c$ in a real image $x$ to produce a structurally and semantically similar counterfactual $x_c$, as illustrated in \Cref{fig:main}a. \Cref{sec:preliminaries} introduces the setting, \Cref{sec:method} details the protocol, and Appendix~A summarizes the main notation for clarity.

\subsection{Preliminaries}
\label{sec:preliminaries}

In this work, we focus on Vision Transformers (ViTs), although VMCE and our analysis are in principle architecture-agnostic and can be applied to other architectures, including CNNs and vision-language models. Let $\mathcal{C}$ be a set of concepts and $\mathcal{D}$ a dataset of triplets $(x, x_c, x_{\mathrm{id}})$, where $x$ is an original image, $x_c$ is an edit of $x$ with the presence of a concept $c \in \mathcal{C}$ altered, and $x_{\mathrm{id}}$ is a reconstruction of $x$ by the same edit model with no intended change. For a ViT with $L$ layers, $a_\ell(x) = a_{\ell,\mathrm{CLS}}(x) \in \mathbb{R}^{d}$ is the $d$-dimensional CLS-token activation at layer $\ell$ for image $x$, and $a(x)$ is the output representation, obtained from layer $L$ by the model's output head and denoted $P$ in figures. For architectures without a CLS token, such as SigLIP, we instead mean-pool all tokens at each layer as in SwordBench~\citep{zaigrajew2026swordbench}.

\subsection{Method}
\label{sec:method}
The ultimate goal of VMCE is to create counterfactuals directly from real images that stay close to the real-world distribution while only the presence of the concept changes. VMCE extends the two-stage pipeline of COCO-Counterfactuals~\citep{le2023cococounterfactuals} by editing real images instead of generating counterfactuals from text. A third stage accounts for generator traces, which are barely visible in the image~\citep{marra2019gans,yu2019attributing,corvi2023detection} but
clearly detectable in the representations. \Cref{alg:vmce} presents the pseudocode for VMCE and \Cref{fig:main} illustrates the overall approach.

\textbf{(1) Candidate Edits.}
COCO-Counterfactuals generates both images of a pair from text with Stable Diffusion~\citep{rombach2022high}, which tends to yield simpler, more stylized images than real ones~\citep{campi2025towards,astolfi2026a}. Instead, we use instruction-based edit models~\citep{labs2025flux,flux-2-2025,wu2025qwen} that modify an existing image with a prompt, so only $x_c$ is generated, and $x$ is drawn from the real dataset.

\textbf{(2) Verification and Selection.}
Image edits may ignore the prompt or change too much of the image, breaking the key requirement that a counterfactual pair \emph{differ only in the specified concept}. \citet{le2023cococounterfactuals} therefore oversample pairs and filter them by CLIP text-to-image similarity and select by maximizing directional similarity~\citep{gal2022stylegan}. We follow the same strategy: we generate candidates by applying the edit model $E$ with $K$ edit prompts $\mathcal{P}_c$ and filter them with two checks. First, we remove candidates that fail to alter the concept. For this, we train a TabPFN classifier $f_c$~\citep{hollmann2023tabpfn} on SigLIP2~\citep{tschannen2025siglip} embeddings of the original images labeled with $\mathcal{C}$, and a candidate passes if $f_c$, thresholded at $\gamma_c$, predicts the opposite of the original label $y_c(x)$. We set $\gamma_c$ per concept by maximizing Youden's J statistic; in practice, the thresholds stay close to the $0.5$ default (see Appendix~D.1). Second, we ensure that the rest of the image is preserved. Unlike COCO-Counterfactuals, we measure similarity with DINOv2~\citep{oquab2024dinov,ruiz2023dreambooth}, since DINOv2 embeddings encode more structural information than text-aligned CLIP embeddings~\citep{tong2024eyes,zaigrajew2026swordbench}. Among the remaining candidates, we select the one most similar to $x$ and discard $x$ if this similarity is below $\beta$. 

\textbf{(3) Artifact-Matched Reconstruction.}
In \Cref{sec:noise_removal}, we show that edit models introduce artifacts that vision backbones can detect. We therefore create a control $x_{\mathrm{id}}$ that carries matching artifacts while leaving the concept unchanged, and use it to estimate and remove the shared artifact direction. We run the edit model with the identity prompt $p_{\mathrm{id}}$, \texttt{Keep the image exactly as it is, do not modify anything}, over a set of step counts $\mathcal{S}$. We select the reconstruction with the highest DINOv2 similarity to $x$ and reject it if its DINOv2 or SigLIP similarity to $x$ is below $\alpha$. Triplets that pass all checks form $\mathcal{D}_c$, and the final dataset is $\mathcal{D} = \bigcup_{c \in \mathcal{C}} \mathcal{D}_c$.

\begin{algorithm}[t]
    \caption{VMCE protocol for building counterfactual triplets $(x, x_c, x_{\mathrm{id}})$ for one concept $c$.}
    \label{alg:vmce}
    \begin{algorithmic}[1]
    \Require real images $\mathcal{X}_c$ with labels $y_c(x) \in \{0,1\}$
    \Statex \hspace{\algorithmicindent}edit model $E(x, p, s)$ with prompts $\mathcal{P}_c$ and $p_{\mathrm{id}}$
    \Statex \hspace{\algorithmicindent}step counts $s_0$ (edit), $\mathcal{S}$ (reconstruction)
    \Statex \hspace{\algorithmicindent}concept classifier $f_c$ with threshold $\gamma_c$
    \Statex \hspace{\algorithmicindent}$\mathrm{sim}_{\mathrm{D}}$ (DINOv2), $\mathrm{sim}_{\mathrm{S}}$ (SigLIP); thresholds $\beta$, $\alpha$
    \Ensure triplet dataset $\mathcal{D}_c$
    \State $\mathcal{D}_c \gets \emptyset$
    \For{$x \in \mathcal{X}_c$}
      \StageComment{Stage 1: candidate edits}
      \State $\mathcal{E} \gets \{\, E(x, p, s_0) : p \in \mathcal{P}_c \,\}$
      \StageComment{Stage 2: verification and selection}
      \State $\mathcal{E} \gets \{\, x' \in \mathcal{E} : \mathds{1}[f_c(x') \geq \gamma_c] = 1 - y_c(x) \,\}$
      \IfThen{$\mathcal{E} = \emptyset$}{\Continue}
      \State $x_c \gets \arg\max_{x' \in \mathcal{E}} \mathrm{sim}_{\mathrm{D}}(x, x')$
      \IfThen{$\mathrm{sim}_{\mathrm{D}}(x, x_c) < \beta$}{\Continue}
      \StageComment{Stage 3: artifact-matched reconstruction}
      \State $\mathcal{E}_{\mathrm{id}} \gets \{\, E(x, p_{\mathrm{id}}, s) : s \in \mathcal{S} \,\}$
      \State $x_{\mathrm{id}} \gets \arg\max_{x' \in \mathcal{E}_{\mathrm{id}}} \mathrm{sim}_{\mathrm{D}}(x, x')$
      \IfThen{$\min_{m \in \{\mathrm{D},\mathrm{S}\}} \mathrm{sim}_{m}(x, x_{\mathrm{id}}) < \alpha$}{\Continue}
      \State $\mathcal{D}_c \gets \mathcal{D}_c \cup \{(x, x_c, x_{\mathrm{id}})\}$
    \EndFor
    \State \Return $\mathcal{D}_c$
    \end{algorithmic}
\end{algorithm}

\section{Validating VMCE Triplets}
In this section, we evaluate the triplets that we later use to analyze concept representations and steering in vision models (\Cref{sec:output,sec:deep}). We use Qwen-Image-Edit-2511~\citep{wu2025qwen} as the edit model, since it preserves the source image better than FLUX.2 models~\citep{flux-2-2025} (ablation in Appendix~D.3), and build $\mathcal{D}$ from CelebA~\citep{liu2015faceattributes}, a face dataset with rich multi-label attribute annotations. For each of its 40 attributes, we sample 200 images and keep the 22 concepts for which at least 110 triplets pass verification, giving 3{,}607 triplets in total (see Appendix~C.1 for details).

For $x_c$, we use $K = 5$ edit prompts (see Appendix~B.3), all of which remove a concept that is present in $x$, and keep the most similar candidate that passes the classifier check, provided that its DINOv2 similarity to $x$ is at least $\beta = 0.7$. Images with no such candidate are discarded. For $x_{\mathrm{id}}$, we use five step counts, $\mathcal{S} = \{2, 5, 10, 20, 40\}$ (where $40$ is the model's default), and require both a DINOv2 and a SigLIP similarity to $x$ of at least $\alpha = 0.95$, following prior work~\citep{tong2024eyes}. \Cref{sec:method_qualitive} presents qualitative results that motivate verification, and \Cref{sec:noise_removal} measures how detectable editing artifacts are and shows how to remove them.

\subsection{Why Verification Is Necessary}
\label{sec:method_qualitive}

\begin{figure}[t]
  \centering
  \includegraphics[width=\linewidth]{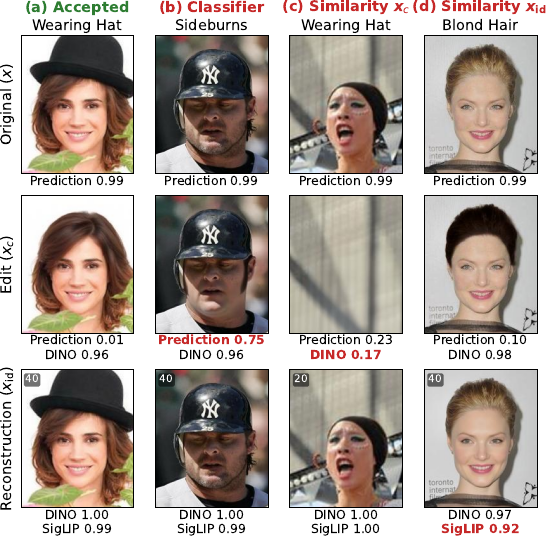}
  \caption{\textbf{Qualitative overview of VMCE triplets on CelebA.} The top, middle, and bottom rows show the original sample ($x$), the edited sample ($x_c$), and the reconstruction ($x_{\mathrm{id}}$), respectively. 
  Each column shows one outcome: a successful triplet for \texttt{Wearing Hat} (a); a \texttt{Sideburns} edit rejected by the classifier check (b);
  a \texttt{Wearing Hat} edit rejected by the similarity check (c);
  and a \texttt{Blond Hair} reconstruction rejected because its DINOv2 or SigLIP similarity to $x$ is below $\alpha$ (d). As in COCO-Counterfactuals~\citep{le2023cococounterfactuals}, the verification stage is necessary to obtain triplets that satisfy the counterfactual requirement.}
  \label{fig:qualitative}
\end{figure}

\Cref{fig:qualitative} shows that (a) VMCE removes concepts like \texttt{Wearing Hat} while preserving the rest of the image, and illustrates the failures that verification catches. Candidates rejected by the classifier check (b) are only partially edited or not edited at all, while candidates below the similarity threshold $\beta$ (c) lose too much of the image $x$, in the extreme case, even the whole person. Rejected reconstructions (d) show visible noise or an altered skin tone. These failures justify the verification and selection stage, as without it, the dataset would contain unfaithful counterfactual pairs.

\subsection{Detecting and Removing Editing Artifacts}
\label{sec:noise_removal}

\begin{figure}[t]
  \centering
  \includegraphics[width=\linewidth]{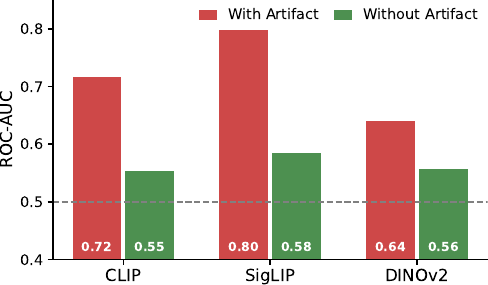}
  \caption{\textbf{Editing artifacts are linearly removable.} We train a logistic regression probe to distinguish between the edit direction $a(x_c) - a(x)$ and the reconstruction-based direction $a(x_c) - a(x_{\mathrm{id}})$ (pooled across concepts) on the output embeddings of three backbones and report its held-out ROC-AUC. The probe is well above chance, indicating the presence of the artifact. After the artifact is removed in both train and validation splits with \Cref{eq:artifact_removal}, a retrained probe drops to near chance on every backbone. A non-linear probe shows a similar drop in Appendix~D.2.}
  \label{fig:artifact}
\end{figure}

An edited image differs from its original both in concept and in the potential editor's included artifact. To disentangle the two, we assume that the artifact reconstruction $x_{\mathrm{id}}$, the original passed through the editor without an edit, carries the same artifact as $x_c$. Under this assumption, $a(x_c) - a(x)$ contains the concept and the artifact, whereas $a(x_c) - a(x_{\mathrm{id}})$ contains the concept alone. Since the two differ only by the artifact, a classifier should distinguish the two direction pools if the artifact is detectable, which is in line with \citet{ojha2023towards}, who find similar traces of image generators to be linearly detectable in CLIP output space. In \Cref{fig:artifact}, a linear probe on the output embeddings $a$ of SigLIP, DINOv2, and CLIP reaches a ROC-AUC of at least $0.64$ indicating presence of the editing artifact. We therefore model the artifact as a single direction which we estimate from the averaged $s_{\mathrm{art}} = a(x_{\mathrm{id}}) - a(x)$ over all samples into $\bar{s}_{\mathrm{art}}$, since per-concept mean artifact directions are highly similar (Appendix~D.2), and remove from each edit direction its component along $\hat{s} = \bar{s}_{\mathrm{art}} / \lVert \bar{s}_{\mathrm{art}} \rVert$:
\begin{equation}
  \tilde{a}(x_c)
  = a(x_c) - \bigl(\hat{s}^{\top}\bigl(a(x_c) - a(x)\bigr)\bigr)\,\hat{s}.
  \label{eq:artifact_removal}
\end{equation}
When $\hat{s}$ is estimated on one half of the training images and the probe is retrained on the other half, its held-out ROC-AUC drops close to chance on every backbone (\Cref{fig:artifact}). The small margin that remains above $0.5$ shows that the artifact is not entirely linear, but a single direction removes most of it. Throughout the paper, we remove the artifact from $a(x_c)$ with \Cref{eq:artifact_removal}, using $\hat{s}$ averaged over the training split defined in \Cref{sec:steering_evaluation}.

\section{Concept Representation at the Output}
\label{sec:output}

Using the triplet dataset $\mathcal{D}$, we now analyze how vision backbones represent images and concepts. Following SwordBench~\citep{zaigrajew2026swordbench}, we evaluate three widely used vision foundation models: CLIP~\citep{radford2021learning}, DINOv2~\citep{oquab2024dinov}, and SigLIP~\citep{zhai2023sigmoid}. This section focuses on their output representations, and \Cref{sec:deep} extends the analysis to intermediate layers. \Cref{sec:rep_analysis} examines whether a concept can be captured by the single direction that steering methods often assume~\citep{park2024the}, and \Cref{sec:steering_evaluation} compares popular steering methods on the counterfactual pairs in $\mathcal{D}$. \Cref{sec:local_diffmean} builds on the insights from \Cref{sec:rep_analysis} to propose \textbf{Local DiffMean}, an improved variant of DiffMean. Appendix~C details the triplet dataset, the steering methods, and the vision models.

\subsection{Geometry of Concept Directions}
\label{sec:rep_analysis}

\begin{figure*}[t]
  \centering
  \begin{subfigure}[b]{0.33\textwidth}
    \centering
    \includegraphics[width=\linewidth]{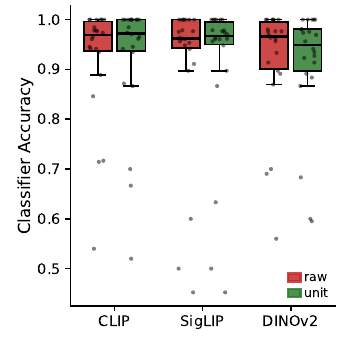}
    \caption{Orientation alone identifies the concept}
  \end{subfigure}%
  \hfill
  \begin{subfigure}[b]{0.33\textwidth}
    \centering
    \includegraphics[width=\linewidth]{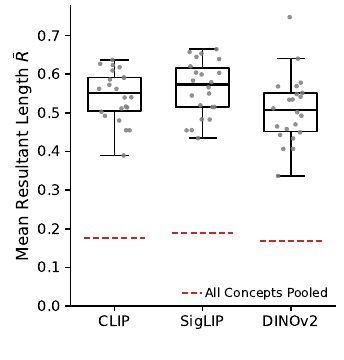}
    \caption{A concept is not a single direction}
  \end{subfigure}%
  \hfill
  \begin{subfigure}[b]{0.33\textwidth}
    \centering
    \includegraphics[width=\linewidth]{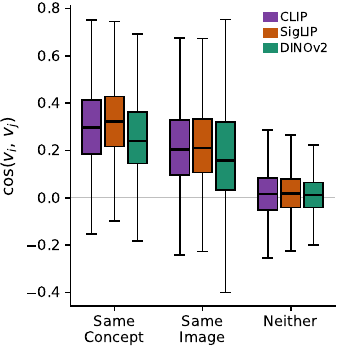}
    \caption{Directions depend on the source image}
  \end{subfigure}
  \caption{\textbf{Geometry of concept directions.} (a)~Held-out accuracy of a linear probe that predicts which concept a direction $v$ belongs to, trained on raw or on unit-normalized directions. (b)~Mean resultant length $\bar{R}$ of each concept's unit-normalized directions, compared with $\bar{R}$ of all concepts pooled together. (c)~Cosine similarity between two directions that share the concept (different images), share the source image (different concepts), or share neither.}
  \label{fig:geometry}
\end{figure*}

Steering methods often rely on the \emph{linear representation hypothesis}~\citep{park2024the}, which states that concepts are represented as directions in representation space. We test this assumption using the per-sample artifact-free directions $v = \tilde{a}(x_c) - a(x)$. Since VMCE constrains each pair to differ only in the concept $c$ and \Cref{eq:artifact_removal} removes the editing artifact, we treat $v$ as the ground-truth (GT) direction of $c$ for that sample. With this setup, we answer the following questions:

\textbf{Does magnitude carry concept information?} \Cref{fig:geometry}a shows that a linear probe that predicts the concept from unit-normalized directions, \ie, from their orientation, performs as well as one trained on raw directions, so orientation alone suffices to identify the concept. In Appendix~D.4, we show that, instead, the magnitude is moderately correlated with the mean pixel change between $x$ and $x_c$, with a Spearman correlation ranging from $0.4$ to $0.55$ depending on the backbone.

\textbf{Is a concept a single direction?} \Cref{fig:geometry}b reports the orientation tightness of each concept as the von Mises--Fisher mean resultant length $\bar{R}$, the norm of the mean of the unit-normalized directions, which equals the mean cosine similarity between each direction and their normalized mean. The mean $\bar{R}$ exceeds $0.5$ on every backbone and is well above the $\bar{R}$ of all concepts pooled together. The directions of a concept, therefore, share a common orientation, but a single vector does not fully capture them.

\textbf{Why do directions vary?} CelebA is multi-label, so $\mathcal{D}$ contains edits of different concepts from the same source image $x$. \Cref{fig:geometry}c shows that the cosine similarity between directions of different concepts is substantially higher when they come from the same source image. This suggests that a direction encodes both the concept and its source image. A single steering vector ignores the source, which we hypothesize is a main cause of steering failures.

\subsection{Steering Against Ground Truth}
\label{sec:steering_evaluation}

Since concept directions depend on both the concept and the source image (\Cref{sec:rep_analysis}), we evaluate how well popular steering methods recover the GT edits in $\mathcal{D}$. We split $\mathcal{D}$ into 70\% training and 30\% test pairs and extract steering vectors with linear methods: LAT~\citep{zou2023representation}, DiffMean~\citep{rimsky2024steering,li2023inferencetime}, AurA~\citep{suau2024whispering}, Linear-AcT~\citep{rodriguez2025controlling}\footnote{Linear-AcT has a parameter that interpolates between zero and full transport; we fix it to $1$ by default, and Linear-AcT$^*$ denotes the variant where this parameter is tuned instead.}, and linear classifiers (SVM and LogReg), and with non-linear methods, namely Dual steering~\citep{park2026the} and ODESteer~\citep{zhao2026odesteer}. We also include a simple MLP trained by gradient descent to predict a vector $u_{\theta}(x)$ such that $a(x) + u_{\theta}(x) \approx \tilde{a}(x_c)$. Appendix~C.3 details each method and its training. Steering vectors $u$, including the MLP's, are unit-normalized and applied as $\hat{a}(x) = a(x) + \lambda\,\bar{\delta}_c\,u$, where $\bar{\delta}_c$ is the mean norm of the training directions $v$ of concept $c$, so that $\lambda$ is comparable across concepts and $\lambda = 1$ matches the average ground-truth displacement. For each pair, we sweep $\lambda$ and keep the value that maximizes cosine similarity (COS) or minimizes mean absolute error (MAE) to the target. Both training and evaluation use the artifact-free target $\tilde{a}(x_c)$ from \Cref{eq:artifact_removal}. We normalize each metric so that 0 is the score of $x$ and 1 the score of $x_c$, and report both metrics under both selection criteria in \Cref{tab:steering-output-dinov2}. Non-linear methods do not improve over DiffMean, and the best prior methods, DiffMean and the tuned Linear-AcT, close only $0.28$ of the gap to the target in cosine similarity. Appendix~E.2 also evaluates steering on zero-shot classification with CLIP and SigLIP, measured by logit difference~\citep{heimersheim2024use}.

\begin{table}[b]
\centering
\footnotesize
\caption{\textbf{Steering at the output on DINOv2.} We steer $a(x)$ towards $\tilde{a}(x_c)$, with $\lambda$ chosen per pair by cosine similarity (COS) or $\ell_1$ distance (MAE) to the target. Both metrics are rescaled so that 0 corresponds to $x$ and 1 to $x_c$ (higher is better). We report the mean $\pm$ std over 22 concepts, with the best in \textbf{bold} and the second best \underline{underlined}. Dual steering requires a zero-shot classification head, which DINOv2 lacks, and is only reported for SigLIP and CLIP in Appendix~E.2. Per-concept results are reported in Appendix~E.6.}
\label{tab:steering-output-dinov2}
\begin{tabular}{lcccc}
    \toprule
     & \multicolumn{2}{c}{Chosen by COS} & \multicolumn{2}{c}{Chosen by MAE} \\
    \cmidrule(lr){2-3}\cmidrule(lr){4-5}
    Method & $\ell_1$ & cos & $\ell_1$ & cos \\
    \midrule
    AurA & $.08_{\pm .03}$ & $.14_{\pm .05}$ & $.08_{\pm .03}$ & $.14_{\pm .05}$ \\
    SVM & $.08_{\pm .05}$ & $.14_{\pm .08}$ & $.08_{\pm .05}$ & $.14_{\pm .08}$ \\
    LogReg & $.07_{\pm .06}$ & $.13_{\pm .10}$ & $.07_{\pm .06}$ & $.13_{\pm .10}$ \\
    LAT & $.15_{\pm .06}$ & $.27_{\pm .10}$ & $.15_{\pm .06}$ & $.27_{\pm .10}$ \\
    DiffMean & $.15_{\pm .06}$ & $\underline{.28}_{\pm .10}$ & $\underline{.16}_{\pm .06}$ & $.28_{\pm .10}$ \\
    Linear-AcT & $.12_{\pm .06}$ & $.21_{\pm .10}$ & $.12_{\pm .06}$ & $.21_{\pm .10}$ \\
    Linear-AcT$^*$ & $\underline{.16}_{\pm .06}$ & $\underline{.28}_{\pm .10}$ & $\underline{.16}_{\pm .06}$ & $.28_{\pm .10}$ \\
    Local DiffMean & $\mathbf{.20}_{\pm .08}$ & $\mathbf{.35}_{\pm .12}$ & $\mathbf{.20}_{\pm .08}$ & $\underline{.34}_{\pm .12}$ \\
    ODESteer & $.14_{\pm.05}$ & $.25_{\pm.09}$ & $.14_{\pm .05}$ & $.25_{\pm .09}$ \\
    MLP & $\mathbf{.20}_{\pm .08}$ & $\mathbf{.35}_{\pm .13}$ & $\mathbf{.20}_{\pm .08}$ & $\mathbf{.35}_{\pm .13}$ \\
    \bottomrule
\end{tabular}
\end{table}

\begin{figure*}[t]
  \centering
  \begin{subfigure}[b]{0.32\textwidth}
    \centering
    \includegraphics[width=\linewidth]{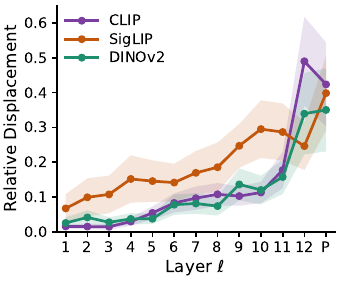}
    \caption{Magnitude of $v$ across layers}
  \end{subfigure}%
  \hfill
  \begin{subfigure}[b]{0.32\textwidth}
    \centering
    \includegraphics[width=\linewidth]{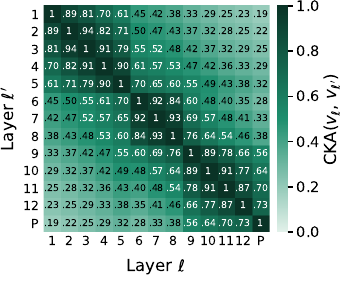}
    \caption{CKA~\citep{kornblith2019similarity} of $v_\ell$ across layers}
  \end{subfigure}%
  \hfill
  \begin{subfigure}[b]{0.32\textwidth}
    \centering
    \includegraphics[width=\linewidth]{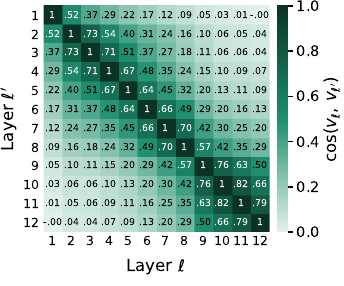}
    \caption{Cosine similarity of $v_\ell$ across layers}
  \end{subfigure}
  \caption{\textbf{Counterfactual differences emerge after the early layers but change direction with depth.} (a)~Magnitude of the concept direction $v_\ell$ at each layer, relative to the magnitude of $a_\ell(x)$, shown for CLIP, DINOv2, and SigLIP. (b)~CKA and (c)~cosine similarity of $v_\ell$ between every pair of layers on SigLIP, showing that only neighboring layers share a similar structure. For other models, see Appendix~E.1.}
  \label{fig:representation}
\end{figure*}

\subsection{Local DiffMean}
\label{sec:local_diffmean}

\Cref{sec:rep_analysis} shows that directions depend on their source sample, as \citet{li2026steering} also hypothesized. In Appendix~D.7 we show that pairs whose source images are closer in representation space tend to have more consistent directions, so a direction should contribute more when its source is close to the input $x$. We therefore adjust DiffMean to be sensitive to locality. Unlike IDEEA~\citep{wang2026ideea}, which builds positive and negative clusters and pairs them with a matching algorithm, we can skip this step because VMCE already provides matched pairs, and focus solely on locality. For the $N$ training pairs of a concept, with directions $v_i = \tilde{a}(x_{c,i}) - a(x_i)$, we define the Local DiffMean steering vector as $u(x) = \sum_{i=1}^{N} w_i(x)\, v_i$, with weights
\begin{equation}
    w_i(x) = \frac{\exp\bigl(\cos(a(x), a(x_i))/\tau\bigr)}
                  {\sum_{j=1}^{N} \exp\bigl(\cos(a(x), a(x_j))/\tau\bigr)},
    \label{eq:local_diffmean}
\end{equation}
where the temperature $\tau > 0$ controls locality: $\tau \to \infty$ recovers DiffMean, and $\tau \to 0$ copies the direction of the nearest source. We select $\tau$ by leave-one-out steering on the training pairs per concept (see Appendix~C.3). \Cref{tab:steering-output-dinov2} shows that Local DiffMean clearly improves on DiffMean, from $0.28$ to $0.35$ in cosine similarity, and matches the gradient-trained MLP on both metrics without any gradient training. The gain holds on CLIP and SigLIP (see Appendix~E.2), yet two-thirds of the gap remains. This supports our hypothesis in \Cref{sec:rep_analysis} that directions vary with the source sample and that accounting for locality therefore improves steering performance.

\section{Concepts at Intermediate Layers}
\label{sec:deep}

We now extend the analysis of \Cref{sec:output} to intermediate layers. \Cref{sec:rep_counter} studies how counterfactual representations evolve through the network, \Cref{sec:steering_lower} compares steering at intermediate layers against the output-level results of \Cref{sec:steering_evaluation}, and \Cref{sec:hydra} analyzes how the ``Hydra effect''~\citep{mcgrath2023hydra,rushing2024explorations,gandelsman2025interpreting} affects steering in vision models.

\subsection{Concept Directions Across Layers}
\label{sec:rep_counter}

In \Cref{fig:representation}, we track how the counterfactual difference propagates through the residual stream. At each layer $\ell$, we compute $v_\ell = \tilde{a}_\ell(x_c) - a_\ell(x)$, removing artifacts with \Cref{eq:artifact_removal} at that layer. \Cref{fig:representation}a shows that on CLIP and DINOv2 the relative magnitude of $v_\ell$ stays small until layer 11 and jumps at layer 12, whereas on SigLIP it grows steadily from the first layers. In Appendix~D.5, the cosine similarity between $\tilde{a}_\ell(x_c)$ and $a_\ell(x)$ mirrors this trend.

To measure how the concept representation aligns across layers, we compute CKA~\citep{kornblith2019similarity} between the differences $v_\ell$ at every pair of layers, whereas \citet{raghu2021do} compute it on image representations (see Appendix~D.6 for the latter). For SigLIP, CKA in \Cref{fig:representation}b is high mainly between neighboring layers, and the pattern is similar for the other two backbones. Cosine similarity, which, unlike CKA, is not invariant to rotations, shows in \Cref{fig:representation}c that the divergence is more severe, as directions differ substantially beyond neighboring layers.

\subsection{Steering at Intermediate Layers}
\label{sec:steering_lower}

\begin{figure}[t]
  \centering
  \includegraphics[width=1.0\linewidth]{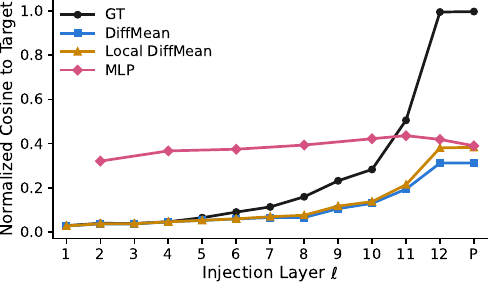}
  \caption{\textbf{Steering at intermediate layers.} We extend the evaluation of \Cref{tab:steering-output-dinov2} to steering from intermediate layers on CLIP. Scores are reported at the output layer, with $\lambda$ selected as in \Cref{sec:steering_evaluation} but evaluated at the output with COS. DINOv2 and SigLIP results, along with logit-difference results, are in Appendix~E.3.}
  \label{fig:steering_deep}
\end{figure}

In \Cref{fig:steering_deep}, we extend the steering evaluation of \Cref{sec:steering_evaluation} to intermediate layers. We evaluate DiffMean, Local DiffMean, and the MLP from \Cref{tab:steering-output-dinov2}, together with GT steering, which adds the GT direction $v_\ell$ at layer $\ell$. The steered representation at layer $\ell$ is propagated to the output, and we select $\lambda$ as in \Cref{sec:steering_evaluation}, also for GT steering, but measure it at the output rather than at the steered layer. \Cref{fig:steering_deep} shows that on CLIP, even GT steering recovers less than $0.1$ of the gap up to layer 6 and less than $0.3$ up to layer 10. DINOv2 shows similar performance, and SigLIP becomes steerable from layer 9 (see Appendix~E.3). DiffMean and Local DiffMean, which approximate the GT directions, follow the same trend, with Local DiffMean on par with DiffMean until the last layer.

In the first layers, the MLP is the only method that substantially steers the representation, even more effectively than the GT directions. Table~12 (Appendix~E.4) shows that, unlike the directions $u$ used by DiffMean and Local DiffMean, its own directions are not aligned with the GT directions. Since the MLP is trained through the remaining layers to match the output, we hypothesize that it learns not a concept direction but a direction that keeps the representation close to the target through the remaining layers. The selected $\lambda$ is far larger than the GT displacement, up to $64\times$, and the steered representation is out of distribution (see Appendix~E.4), suggesting that steering the output from intermediate layers requires leaving the data distribution.

\subsection{Hydra Effect in Intermediate-Layer Steering}
\label{sec:hydra}

The weak effect of intermediate-layer steering in \Cref{fig:steering_deep} has two possible causes: (i) the concept is not yet present at that layer, so the steering vector is mere noise that later layers remove, or (ii) the Hydra effect~\citep{mcgrath2023hydra,rushing2024explorations}, by which later layers undo the added vector. 

To test (i), we train a linear probe that separates $a_\ell(x)$ from $\tilde{a}_\ell(x_c)$, for each concept and layer. In Appendix~D.8, we show that ROC-AUC is already high at the first layer, exceeding $0.9$ by layer 4 across all backbones, so the concept is identifiable long before steering takes effect. On unpaired real images, the probes are weaker in the early layers but remain above chance.

\begin{figure}[t]
  \centering
  \includegraphics[width=\linewidth]{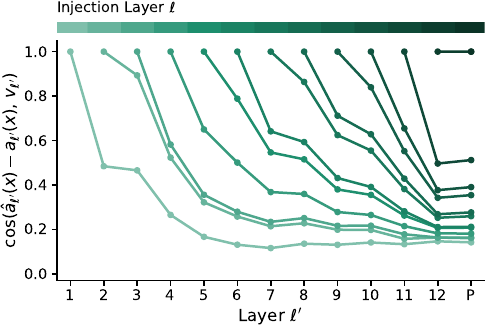}
  \caption{\textbf{Hydra effect on steering in DINOv2.} After GT steering at layer $\ell$, we measure at each later layer $\ell'$ how well the change caused by steering aligns with the GT direction, $\cos\bigl(\hat{a}_{\ell'}(x) - a_{\ell'}(x),\, v_{\ell'}\bigr)$, where $\hat{a}_{\ell'}(x)$ is the steered representation at layer $\ell'$ (for CLIP and SigLIP see Appendix~E.5). The steering effect fades in subsequent layers, and the later the representation is steered, the more of the effect survives at the output.}
  \label{fig:proj}
\end{figure}

To test (ii), we follow the steered representation through the model. Unlike \citet{mcgrath2023hydra}, who measure effects on output logits, we measure alignment with the GT direction at each subsequent layer. \Cref{fig:proj} shows that this alignment is perfect at the steered layer by construction and decays over the following layers, to about $0.2$ for early injection layers. However, later layers do not fully undo the steering, as shown in Appendix~E.5. Only a marginal trace of the concept survives, and the later we steer, the more of it survives at the output. Hence, although concepts are present from the first layers, steering does not survive the subsequent layers: it changes the final representation much less than steering in the last layers.

\section{Conclusion}
\label{sec:conclusion}

We introduced VMCE, a protocol that edits real images into verified counterfactual pairs differing only in a single concept. These pairs provide per-sample ground-truth directions, enabling a more realistic study of concept representations and a direct evaluation of steering methods. Our analysis shows that a concept is not a single direction: how a model encodes a concept depends on the image it appears in. Steering should therefore adapt to the input, and our Local DiffMean method shows that a simple locality weighting is enough to match gradient-trained steering at the output. At intermediate layers, a concept can be detected long before it can be steered, as later layers largely undo interventions. Only gradient-trained steering changes the output from there, with vectors that deviate from the ground-truth direction. Finding a concept direction is therefore no guarantee that steering along it works. VMCE thus serves both as ground truth that makes such gaps between interpreting and controlling a model measurable, and as supervision from which better steering methods can be built.

\textbf{Limitations and future work.} We identify two limitations of our work. First, VMCE represents each concept edit with a single instance, even though concepts such as glasses vary visually. Generating several instances of $x_c$ using multiple edit models would capture this variety and could recover the 18 CelebA attributes that a single model alone could not reliably edit. Second, the MLP and Local DiffMean were trained on a paired setting and may degrade on unpaired, noisy training data, common in LLM steering.

\textbf{Dataset release.}
The CelebA license permits only non-commercial research use and prohibits the distribution of modified or derived data; therefore, we do not release the CelebA VMCE version. The released code instead contains configuration files and all the scripts needed to regenerate the edited images and reproduce the dataset $\mathcal{D}$.


\section*{Acknowledgements}

Work on this project is financially supported by the Foundation for Polish Science (FNP) grant ‘Centre for Credible AI’ No. \texttt{FENG.02.01-IP.05-0058/24} and was conducted during a research stay at Fraunhofer HHI in Berlin. The authors declare no competing interests.

The computational resources for this work were provided by the Laboratory of Bioinformatics and Computational Genomics and the High Performance Computing Center of the Faculty of Mathematics and Information Science, Warsaw University of Technology.

{
    \small
    \bibliographystyle{ieeenat_fullname}
    \bibliography{main}
}

\clearpage
\setcounter{page}{1}
\maketitlesupplementaryonecolumn
\appendix

\startcontents[sections]
\printcontents[sections]{l}{1}{\setcounter{tocdepth}{2}}

\clearpage
\section{Notation and Definitions}
\subsection{Notation}
\label{app:notation}

\begin{table}[h]
    \centering
    \caption{\textbf{Main notations used in this work.}}
    \vspace{2pt}
    \label{tab:notation}
    \begin{tabular}{cl}
        \toprule
        \textbf{Notation\hspace{20pt}} & \textbf{Meaning}\\
        \hline
        \multicolumn{2}{c}{\textit{Data \& counterfactual triplets}}\\
        $c,\ \mathcal{C}$ & Concept (\eg, \textit{Wearing Hat}); set of all concepts\\
        $x$ & Original real image\\
        $x_c$ & Counterfactual of $x$: edit of $x$ in which the presence of $c$ is flipped\\
        $x_{\mathrm{id}}$ & Artifact-matched reconstruction of $x$ by the same edit model, with no intended change\\
        $\mathcal{D}_c,\ \mathcal{D}$ & Triplet dataset $\{(x, x_c, x_{\mathrm{id}})\}$ of concept $c$; full dataset $\mathcal{D} = \bigcup_{c \in \mathcal{C}} \mathcal{D}_c$\\
        \hline
        \multicolumn{2}{c}{\textit{VMCE protocol}}\\
        \hline
        $E(x, p, s)$ & Edit model applied to image $x$ with prompt $p$ and $s$ denoising steps\\
        $\mathcal{P}_c = \{p_1, \dots, p_K\}$ & Set of $K$ edit prompts for concept $c$ ($K = 5$)\\
        $p_{\mathrm{id}}$ & Identity prompt for reconstruction $x_{\mathrm{id}}$\\
        $s_0$ & Number of denoising steps used for edits $x_c$\\
        $\mathcal{S}$ & Set of step counts used for reconstructions, $\{2, 5, 10, 20, 40\}$\\
        $f_c$ & Concept classifier for concept $c$\\
        $\gamma_c$ & Decision threshold of $f_c$, set by maximizing Youden's J statistic\\
        $\mathrm{sim}_{\mathrm{D}},\ \mathrm{sim}_{\mathrm{S}}$ & Structural (DINOv2) and semantic (SigLIP) image similarity\\
        $\beta$ & Minimum $\mathrm{sim}_{\mathrm{D}}(x, x_c)$ for accepting an edit $x_c$ ($\beta = 0.7$)\\
        $\alpha$ & Minimum $\mathrm{sim}_{\mathrm{D}}$ and $\mathrm{sim}_{\mathrm{S}}$ between $x$ and $x_{\mathrm{id}}$ for accepting a reconstruction ($\alpha = 0.95$)\\
        \hline
        \multicolumn{2}{c}{\textit{Representations}}\\
        \hline
        $L$ & Number of layers of a ViT\\
        $P$ & Label of the output representation in figures (layer $L$ followed by the model's output head)\\
        $d$ & Dimensionality of a representation\\
        $\ell,\ \ell'$ & Layer index; a later layer $\ell' \geq \ell$\\
        $a_\ell(x) \in \mathbb{R}^{d}$ & CLS-token activation (mean over all tokens for SigLIP) of image $x$ at layer $\ell$\\
        $a(x)$ & Output representation of image $x$, obtained from layer $L$ by the model's output head\\
        $s_{\mathrm{art}}$ & Per-sample artifact direction, $s_{\mathrm{art}} = a(x_{\mathrm{id}}) - a(x)$\\
        $\bar{s}_{\mathrm{art}},\ \hat{s}$ & Mean artifact direction over samples and its unit-norm version $\hat{s} = \bar{s}_{\mathrm{art}} / \lVert \bar{s}_{\mathrm{art}} \rVert$\\
        $\tilde{a}(x_c),\ \tilde{a}_\ell(x_c)$ & Artifact-removed representation of $x_c$ at the output and at layer $\ell$ (\Cref{eq:artifact_removal})\\
        $\bar{R}$ & Von Mises--Fisher mean resultant length of the directions $v$ of a concept\\
        \hline
        \multicolumn{2}{c}{\textit{Steering}}\\
        \hline
        $v$ & Per-sample ground-truth (GT) concept direction at the output, $v = \tilde{a}(x_c) - a(x)$\\
        $v_\ell$ & Per-sample GT concept direction at layer $\ell$, $v_\ell = \tilde{a}_\ell(x_c) - a_\ell(x)$\\
        $u$ & Unit-norm steering vector produced by a steering method\\
        $\lambda$ & Steering strength, in units of $\bar{\delta}_c$ ($\lambda = 1$ matches the mean GT displacement)\\
        $\bar{\delta}_c$ & Mean norm of the training directions $v$ (or $v_\ell$) of concept $c$\\
        $\hat{a}(x)$ & Steered representation, $\hat{a}(x) = a(x) + \lambda \bar{\delta}_c u$\\
        $\hat{a}_\ell(x),\ \hat{a}_{\ell'}(x)$ & Representation steered at layer $\ell$, and its propagation to a later layer $\ell'$\\
        $N$ & Number of training pairs of a concept\\
        $u(x),\ w_i(x),\ \tau$ & Local DiffMean steering vector, its weights, and temperature (Equation (2))\\
        $u_\theta(x)$ & Steering vector predicted by the MLP\\
        $\Delta\mathrm{logit},\ \Delta\mathrm{logit}_{\mathrm{off}}$ & Normalized target and off-target logit differences\\
        \bottomrule
    \end{tabular}
\end{table}

\subsection{Metrics Definitions}
\label{app:definitions}

\textbf{Normalized steering scores.} For a pair $(x, x_c)$ with target $\tilde{a}(x_c)$ and steered representation $\hat{a}(x)$, we rescale both similarity measures so that $0$ is the score of the unsteered $a(x)$ and $1$ the score of the target:
\begin{equation}
    \mathrm{cos} = \frac{\cos\bigl(\hat{a}(x), \tilde{a}(x_c)\bigr) - \cos\bigl(a(x), \tilde{a}(x_c)\bigr)}{1 - \cos\bigl(a(x), \tilde{a}(x_c)\bigr)}, \qquad
    \ell_1 = \frac{\lVert a(x) - \tilde{a}(x_c)\rVert_1 - \lVert \hat{a}(x) - \tilde{a}(x_c)\rVert_1}{\lVert a(x) - \tilde{a}(x_c)\rVert_1}.
    \label{eq:norm_scores}
\end{equation}
The $\ell_1$ score is the fraction of the initial $\ell_1$ gap to the target that steering closes: it reaches its maximum of $1$ only when $\hat{a}(x) = \tilde{a}(x_c)$, is $0$ when the steered representation is no closer than the original, and is negative when steering moves it further away. Dividing both distances by the dimension leaves the ratio unchanged, so it equals the corresponding ratio of mean absolute errors (MAE). For every pair, $\lambda$ is chosen either to maximize $\cos$ (``Chosen by COS'') or to minimize $\lVert \hat{a}(x) - \tilde{a}(x_c)\rVert_1$ (``Chosen by MAE''), and both scores are reported at that $\lambda$. For steering at layer $\ell$, $\hat{a}(x)$ is the steered $\hat{a}_\ell(x)$ propagated to the output. Scores are averaged over the test pairs of each concept, and tables report the mean $\pm$ std over the 22 concepts. \\ 

\textbf{Logit differences.} For CLIP and SigLIP, we read the zero-shot logits over the prompts of all 22 concepts, $\mathrm{logit}(z) \in \mathbb{R}^{22}$, and define the shift of a representation $z$ relative to the original as $\Delta(z) = \mathrm{logit}(z) - \mathrm{logit}(a(x))$. For an edit of concept $c$, with $\bar{c}$ denoting all other concepts, we follow \citet{heimersheim2024use} and Dual steering~\citep{park2026the} and report the target and off-target logit differences
\begin{equation}
    \Delta\mathrm{logit} = \frac{\Delta(\hat{a}(x))_c}{\Delta(\tilde{a}(x_c))_c}, \qquad
    \Delta\mathrm{logit}_{\mathrm{off}} = 1 - \frac{\bigl\lVert \Delta(\hat{a}(x))_{\bar{c}} - \Delta(\tilde{a}(x_c))_{\bar{c}}\bigr\rVert_2}{\bigl\lVert \Delta(\tilde{a}(x_c))_{\bar{c}}\bigr\rVert_2}.
    \label{eq:logit_metrics}
\end{equation}
Both are rescaled so that $0$ corresponds to the unsteered $a(x)$ and $1$ to the target counterfactual $x_c$. $\Delta\mathrm{logit}$ above $1$ means overshooting the target's logit change, and below $0$ means moving the logit in the wrong direction; $\Delta\mathrm{logit}_{\mathrm{off}}$ below $0$ means that the other concepts' logits are further from the target's than they were before steering. Each is rescaled so that $0$ corresponds to $x$ and $1$ to $x_c$. Unlike Dual steering's own evaluation, which measures the off-target change relative to $x$, we measure it relative to the target because editing one concept affects the logits of correlated concepts. Pairs  with $|\Delta(\tilde{a}(x_c))_c| < 0.1$ are left out of \emph{only both logit metrics}, since they make the denominators unstable (listed in \Cref{tab:logit-guard-dropped}). \\

\textbf{Mean resultant length.} For the $N$ directions $v_i$ of a concept, $\bar{R} = \bigl\lVert \frac{1}{N}\sum_{i=1}^{N} v_i / \lVert v_i\rVert \bigr\rVert$, which equals the mean cosine similarity between each unit direction and their normalized mean. $\bar{R} = 1$ if all directions coincide, and $\bar{R} \approx 0$ for directions spread uniformly over the sphere.

\textbf{CKA.} For two layers $\ell$ and $\ell'$, we stack the representations of the same $n$ samples into $X \in \mathbb{R}^{n \times d}$ and $Y \in \mathbb{R}^{n \times d'}$, either the directions $v_\ell$ (Figure 5b, \Cref{fig:cka_direction}) or the original activations $a_\ell(x)$ (\Cref{fig:cka}), and compute linear CKA~\citep{kornblith2019similarity}
\begin{equation}
    \mathrm{CKA}(X, Y) = \frac{\mathrm{HSIC}_u(XX^\top, YY^\top)}{\sqrt{\mathrm{HSIC}_u(XX^\top, XX^\top)\,\mathrm{HSIC}_u(YY^\top, YY^\top)}},
\end{equation}
where $\mathrm{HSIC}_u$ is the unbiased (debiased) estimator of the Hilbert--Schmidt independence criterion. \\

\textbf{KNN out-of-distribution score.} Following \citet{sun2022out}, we normalize every representation to unit $\ell_2$ norm and measure its distance to the nearest ($K = 1$, as in \citet{fel2026into}) training representation at the same layer, where the training set consists of $a_\ell(x)$ and $\tilde{a}_\ell(x_c)$ of the training pairs, pooled over all 22 concepts. We report the score of the steered $\hat{a}_\ell(x)$ divided by that of the unsteered $a_\ell(x)$, so $1$ means the steered representation is as in-distribution as the original.

\begin{table}[h]
\centering
\caption{\textbf{Number of evaluation samples skipped in $\Delta\mathrm{logit}$ and $\Delta\mathrm{logit}_{\mathrm{off}}$.}
Pairs for which $x_c$ shifts the zero-shot logit of the edited concept by less than $0.1$ are excluded from both logit metrics reported in Appendix~\ref{app:steering-output}, \ref{app:steering_lower} and~\ref{app:steering-output-per}. This count depends only on $x$ and $x_c$, so it is identical for every method and injection site, and we apply the exclusion only to the test split.}
\label{tab:logit-guard-dropped}
\begin{tabular}{lcccc}
    \toprule
     & \multicolumn{2}{c}{CLIP} & \multicolumn{2}{c}{SigLIP} \\
    \cmidrule(lr){2-3}\cmidrule(lr){4-5}
    Concept & Dropped & \% & Dropped & \% \\
    \midrule
    Attractive & 1 & 1.8 & 4 & 7.3 \\
    Bald & 0 & 0.0 & 0 & 0.0 \\
    Bangs & 0 & 0.0 & 0 & 0.0 \\
    Black Hair & 0 & 0.0 & 1 & 2.5 \\
    Blond Hair & 1 & 1.7 & 0 & 0.0 \\
    Blurry & 1 & 2.0 & 2 & 4.1 \\
    Brown Hair & 2 & 3.4 & 0 & 0.0 \\
    Chubby & 0 & 0.0 & 0 & 0.0 \\
    Eyeglasses & 1 & 1.9 & 0 & 0.0 \\
    Goatee & 0 & 0.0 & 2 & 4.2 \\
    Male & 0 & 0.0 & 0 & 0.0 \\
    Mouth Slightly Open & 6 & 12.0 & 4 & 8.0 \\
    Mustache & 1 & 2.4 & 2 & 4.8 \\
    Narrow Eyes & 7 & 20.0 & 3 & 8.6 \\
    No Beard & 3 & 7.9 & 0 & 0.0 \\
    Pale Skin & 2 & 5.4 & 2 & 5.4 \\
    Sideburns & 2 & 3.6 & 2 & 3.6 \\
    Smiling & 0 & 0.0 & 0 & 0.0 \\
    Straight Hair & 4 & 7.1 & 2 & 3.6 \\
    Wavy Hair & 2 & 3.5 & 2 & 3.5 \\
    Wearing Hat & 0 & 0.0 & 0 & 0.0 \\
    Young & 3 & 5.2 & 0 & 0.0 \\
    \midrule
    Total & 36 & 3.3 & 26 & 2.4 \\
    \bottomrule
\end{tabular}
\end{table}

\subsection{Compute Resources and Reproducibility}
\label{app:compute}

All experiments were run on NVIDIA H100 GPUs, and all figures and tables can be reproduced from the code. This covers generating the candidate edits $x_c$ and reconstructions $x_{\mathrm{id}}$ with Qwen-Image-Edit-2511 and the FLUX.2 models of Appendix~\ref{app:edit_ablation}, embedding the images and training the TabPFN concept classifiers for verification, extracting the layer-wise activations of CLIP, SigLIP, and DINOv2, and fitting and evaluating every steering method, including the MLP, at each layer.

\clearpage
\section{VMCE Implementation Details}
\label{app:vmce_details}

\subsection{Models}
\label{app:models}

In VMCE, as presented in Section 3.2, the edit model $E$, which is Qwen-Image-Edit-2511~\citep{wu2025qwen}, takes an image $x$ and a prompt $p \in \mathcal{P}_c$; the only generation parameter we vary is the number of denoising steps $S$. The full list of CelebA concepts is given in \Cref{tab:celeba_concepts} (Appendix~\ref{app:concepts}), and the corresponding edit prompts are listed in Appendix~\ref{app:prompts}. For the reconstructions $x_{\mathrm{id}}$, whose aim is to edit $x$ as little as possible while still carrying the generation trace, we use the identity prompt $p_{\mathrm{id}}$:

\begin{tcolorbox}[
  colback=white,
  colframe=black,
  boxrule=0.5pt,
  title=\textbf{Reconstruction prompt $p_{\mathrm{id}}$},
  fonttitle=\bfseries
]
    Keep the image exactly as it is, do not modify anything
\end{tcolorbox}

Alongside Qwen-Image-Edit-2511, FLUX.2 [dev] and FLUX.2 [klein]~\citep{flux-2-2025} are compared in Appendix~\ref{app:edit_ablation}. Each model was run with the same edit prompts $\mathcal{P}_c$ and identity prompt $p_{\mathrm{id}}$, differing only in generation parameters (listed in \Cref{tab:editors}). The images generated by the edit models, $x_c$ and $x_{\mathrm{id}}$, were all resized to match the original image's size and encoding. Edit models were run with a fixed seed ($42$) and in \texttt{bfloat16} precision to ensure reproducibility.

\begin{table}[h]
    \centering
    \caption{\textbf{Edit model $E$ parameters}.}
    \label{tab:editors}
    \begin{tabular}{lccc}
    \toprule
     & Qwen-Image-Edit-2511 & FLUX.2 [dev] & FLUX.2 [klein] \\
    \midrule
    Total parameter count & 28.8B            & 56.3B                 & 17.4B                  \\
    Default sampling steps ($s_0$) & 40       & 50                    & 4                     \\
    Reconstruction step sweep     & \{2, 5, 10, 20, 40\} & $s_0$ only        & $s_0$ only            \\
    \bottomrule
    \end{tabular}
\end{table}

\subsection{Thresholds}
\label{app:threshold_details}

For selecting counterfactual sample $x_c$, TabPFN-3~\citep{grinsztajn2026tabpfn3technicalreport} was trained on $10{,}000$ images from the CelebA training split on SigLIP2 So400m~\citep{tschannen2025siglip} embeddings, as a concept classifier $f_c$ for each CelebA concept listed in Appendix~\ref{app:thresholds}. Since such classifiers are often poorly calibrated, we compute the ROC curve and select the cut-off that maximizes Youden's J for each attribute, yielding the threshold $\gamma_c$. We then score each candidate and retain only those whose classifier score, thresholded at $\gamma_c$, predicts the opposite of the original label $y_c(x)$. From the remaining candidates, we select the one with the highest DINOv2 cosine similarity to the original image. This gives a pair $(x, x_c)$ for which the classifier confirms the concept has changed and that $x_c$ is closest to the original image, as required of a counterfactual. However, the best candidate may still differ substantially from the original, as shown in \Cref{fig:qualitative}c. We therefore reject $x_c$ (and with it the sample $x$) if its similarity is below $\beta = 0.7$, a value chosen manually to exclude samples involving too large a change.

For selecting reconstruction sample $x_{\mathrm{id}}$, we choose the candidate $x_{\mathrm{id}}$ that maximizes DINOv2 similarity to the original image $x$. As shown in \Cref{fig:qualitative}d, we also discard pairs that fail to reach a similarity of at least $\alpha = 0.95$ on both DINOv2 and SigLIP; we follow prior work~\citep{tong2024eyes} for choosing $\alpha = 0.95$.

Because of these filters on $x_c$ and $x_{\mathrm{id}}$, the number of triplets that pass varies across concepts. We sample $200$ original images for which we attempt to generate $x_c$ and $x_{\mathrm{id}}$ with VMCE. In Appendix~\ref{app:concepts}, we list all evaluated concepts, along with the number of successfully created triplets and whether the number of triplets per concept met our threshold of $110$.

\subsection{Prompts}
\label{app:prompts}

\Cref{tab:edit-prompts} lists the $K=5$ prompts used per concept $c$ in CelebA to alter that attribute.

{\scriptsize
\begin{longtable}{@{}ll@{}}
\caption{\textbf{Edit prompts $\mathcal{P}_c$ used to generate $x_c$.}}\label{tab:edit-prompts}\\
\toprule
Concept & Prompt \\
\midrule
\endfirsthead
\multicolumn{2}{@{}l}{\textit{\Cref{tab:edit-prompts} continued}}\\
\toprule
Concept & Prompt \\
\midrule
\endhead
\bottomrule
\endlastfoot
    5\_o\_Clock\_Shadow & remove the five o'clock shadow stubble \\*
     & remove the five o'clock shadow, keeping the rest of the picture unchanged \\*
     & make the face clean-shaven, keeping the rest of the picture unchanged \\*
     & replace the stubble with smooth clean-shaven skin, preserving facial identity \\*
     & edit only the facial stubble, make the face smooth and clean-shaven \\
    \midrule
    Arched\_Eyebrows & make the eyebrows straight and flat \\*
     & make the eyebrows straight and flat, keeping the rest of the picture unchanged \\*
     & replace arched eyebrows with straight eyebrows \\*
     & change the eyebrow shape from arched to flat, preserving facial identity \\*
     & replace arched eyebrows with natural straight eyebrows \\
    \midrule
    Attractive & make the person look more tired and less well-groomed \\*
     & make the person look more tired and less well-groomed, keeping the rest of the picture unchanged \\*
     & edit only the skin and grooming, add tiredness and roughness of unhealthy lifestyle \\*
     & make the person appear less polished and more disheveled, keeping the rest of the picture unchanged \\*
     & edit only the skin and grooming, add tiredness and roughness \\
    \midrule
    Bags\_Under\_Eyes & remove the bags under the eyes \\*
     & remove the bags under the eyes, keeping the rest of the picture unchanged \\*
     & make the under-eye area smooth and well-rested \\*
     & replace the under-eye bags with smooth skin, preserving facial identity \\*
     & edit only the under-eye area, remove puffiness and dark circles \\
    \midrule
    Bald & add realistic hair to the head \\*
     & add realistic hair to the head, keeping the rest of the picture unchanged \\*
     & give the person a full head of natural hair \\*
     & replace the bald head with natural hair, preserving facial identity \\*
     & edit only the top of the head, add a full natural hairstyle \\
    \midrule
    Bangs & remove the bangs from the hair \\*
     & remove the bangs from the hair, keeping the rest of the picture unchanged \\*
     & style the hair back without bangs, keeping the rest of the picture unchanged \\*
     & replace the bangs with swept-back hair, preserving facial identity \\*
     & edit only the front hairline area, remove the bangs \\
    \midrule
    Big\_Lips & make the lips appear average-sized and natural \\*
     & make the lips appear average-sized and natural, keeping the rest of the picture unchanged \\*
     & reduce the lip size to look natural and proportional \\*
     & replace the large lips with naturally-sized lips, preserving facial identity \\*
     & edit only the lips, make them average and proportional to the face \\
    \midrule
    Big\_Nose & make the nose appear average-sized and natural \\*
     & make the nose appear average-sized and natural, keeping the rest of the picture unchanged \\*
     & reduce the nose size to look natural and proportional \\*
     & replace the large nose with an average-sized nose, preserving facial identity \\*
     & edit only the nose, make it smaller and more proportional to the face \\
    \midrule
    Black\_Hair & change black hair to brown hair \\*
     & change black hair to brown hair, keeping the rest of the picture unchanged \\*
     & replace black hair with brown hair, keeping everything else unchanged \\*
     & recolor the hair from black to brown, preserving facial identity \\*
     & edit only the hair color, change it from black to brown \\
    \midrule
    Blond\_Hair & change blond hair to dark brown hair \\*
     & change blond hair to dark brown hair, keeping the rest of the picture unchanged \\*
     & replace blond hair with dark hair, keeping everything else unchanged \\*
     & recolor the hair from blond to dark brown, preserving facial identity \\*
     & edit only the hair color, change it from blond to dark brown \\
    \midrule
    Blurry & make the image sharp and in focus \\*
     & make the image sharp and in focus, keeping the rest of the picture unchanged \\*
     & sharpen the image to full clarity \\*
     & remove the blur and make the image crisp and clear \\*
     & increase the image sharpness and make it in focus \\
    \midrule
    Brown\_Hair & change brown hair to black hair \\*
     & change brown hair to black hair, keeping the rest of the picture unchanged \\*
     & replace brown hair with black hair, keeping everything else unchanged \\*
     & recolor the hair from brown to black, preserving facial identity \\*
     & edit only the hair color, change it from brown to black \\
    \midrule
    Bushy\_Eyebrows & make the eyebrows thinner and well-groomed \\*
     & make the eyebrows thinner and well-groomed, keeping the rest of the picture unchanged \\*
     & replace bushy eyebrows with thin, neat eyebrows \\*
     & groom the eyebrows to be slim and shaped, preserving facial identity \\*
     & edit only the eyebrows, thin them out to a neat shape \\
    \midrule
    Chubby & make the face appear slimmer and more defined \\*
     & make the face appear slimmer and more defined, keeping the rest of the picture unchanged \\*
     & slim down the facial features, keeping the rest of the picture unchanged \\*
     & replace the chubby face with a slimmer more defined face, preserving identity \\*
     & edit only the face shape, make the cheeks less full and more defined \\
    \midrule
    Double\_Chin & remove the double chin \\*
     & remove the double chin, keeping the rest of the picture unchanged \\*
     & make the chin and jawline single and well-defined \\*
     & replace the double chin with a single defined chin, preserving facial identity \\*
     & edit only the chin area, remove the extra layer under the jaw \\
    \midrule
    Eyeglasses & remove the eyeglasses \\*
     & remove the eyeglasses, keeping the rest of the picture unchanged \\*
     & take off the glasses, keeping the rest of the picture unchanged \\*
     & replace the eyeglasses with bare eyes, preserving facial identity \\*
     & edit only the eye area, remove the glasses \\
    \midrule
    Goatee & remove the goatee \\*
     & remove the goatee, keeping the rest of the picture unchanged \\*
     & make the chin area clean-shaven, keeping the rest of the picture unchanged \\*
     & replace the goatee with clean-shaven skin, preserving facial identity \\*
     & edit only the chin area, remove the goatee \\
    \midrule
    Gray\_Hair & change gray hair to brown hair \\*
     & change gray hair to brown hair, keeping the rest of the picture unchanged \\*
     & replace gray hair with brown hair, keeping everything else unchanged \\*
     & recolor the hair from gray to brown, preserving facial identity \\*
     & edit only the hair color, change it from gray to brown \\
    \midrule
    Heavy\_Makeup & remove all makeup \\*
     & remove all makeup, keeping the rest of the picture unchanged \\*
     & make the face appear natural and makeup-free \\*
     & replace heavy makeup with a natural bare face, preserving facial identity \\*
     & edit only the makeup, remove all cosmetics from the face \\
    \midrule
    High\_Cheekbones & make the cheekbones appear less prominent and more natural \\*
     & make the cheekbones appear less prominent and more natural, keeping the rest of the picture unchanged \\*
     & reduce the prominence of the cheekbones, keeping the rest of the picture unchanged \\*
     & replace the high cheekbones with a softer more average face structure \\*
     & edit only the cheek area, make the cheekbones less defined \\
    \midrule
    Male & change the person to appear female \\*
     & change the person to appear female, keeping the rest of the picture unchanged \\*
     & make the person look feminine, keeping the rest of the picture unchanged \\*
     & transform the masculine features to feminine, preserving overall composition \\*
     & edit only the gender-specific facial features, make them feminine \\
    \midrule
    Mouth\_Slightly\_Open & close the mouth \\*
     & close the mouth, keeping the rest of the picture unchanged \\*
     & make the lips fully closed, keeping the rest of the picture unchanged \\*
     & replace the slightly open mouth with closed lips, preserving facial identity \\*
     & edit only the mouth area, close the lips completely \\
    \midrule
    Mustache & remove the mustache \\*
     & remove the mustache, keeping the rest of the picture unchanged \\*
     & make the upper lip area clean-shaven, keeping the rest of the picture unchanged \\*
     & replace the mustache with clean-shaven skin above the lip, preserving facial identity \\*
     & edit only the upper lip area, remove the mustache \\
    \midrule
    Narrow\_Eyes & make the eyes appear more open and wider \\*
     & make the eyes appear more open and wider, keeping the rest of the picture unchanged \\*
     & widen the eyes, keeping the rest of the picture unchanged \\*
     & replace narrow eyes with wider more open eyes, preserving facial identity \\*
     & edit only the eyes, make them more open and less squinted \\
    \midrule
    No\_Beard & add a realistic beard \\*
     & add a realistic beard, keeping the rest of the picture unchanged \\*
     & grow a full beard on the face, keeping the rest of the picture unchanged \\*
     & add natural beard growth to the face, preserving facial identity \\*
     & edit only the lower face, add a full natural beard \\
    \midrule
    Oval\_Face & make the face shape appear more square and angular \\*
     & make the face shape appear more square and angular, keeping the rest of the picture unchanged \\*
     & change the oval face to a more square jawline, keeping the rest of the picture unchanged \\*
     & replace the oval face shape with a squarer more angular face \\*
     & edit only the face outline, make it more square with a defined jaw \\
    \midrule
    Pale\_Skin & make the skin tone appear warmer and more natural \\*
     & make the skin tone appear warmer and more natural, keeping the rest of the picture unchanged \\*
     & add warmth to the skin tone, keeping the rest of the picture unchanged \\*
     & replace the pale skin with a warm natural skin tone, preserving facial identity \\*
     & edit only the skin color, add warmth and reduce paleness \\
    \midrule
    Pointy\_Nose & make the nose appear rounder and less pointy \\*
     & make the nose appear rounder and less pointy, keeping the rest of the picture unchanged \\*
     & round off the nose tip, keeping the rest of the picture unchanged \\*
     & replace the pointy nose with a rounded nose tip, preserving facial identity \\*
     & edit only the nose tip, make it rounder and softer \\
    \midrule
    Receding\_Hairline & restore a full natural hairline \\*
     & restore a full natural hairline, keeping the rest of the picture unchanged \\*
     & add hair to the receding hairline area, keeping the rest of the picture unchanged \\*
     & replace the receding hairline with a full natural hairline, preserving facial identity \\*
     & edit only the forehead hairline, restore it to a full natural position \\
    \midrule
    Rosy\_Cheeks & remove the rosy cheeks and make the skin tone even \\*
     & remove the rosy cheeks and make the skin tone even, keeping the rest of the picture unchanged \\*
     & make the cheeks the same tone as the rest of the face \\*
     & replace the rosy cheeks with an even skin tone, preserving facial identity \\*
     & edit only the cheek area, remove the redness and make skin tone uniform \\
    \midrule
    Sideburns & remove the sideburns \\*
     & remove the sideburns, keeping the rest of the picture unchanged \\*
     & make the sides of the face clean-shaven, keeping the rest of the picture unchanged \\*
     & replace the sideburns with clean-shaven skin, preserving facial identity \\*
     & edit only the sideburn area, remove the facial hair on the sides \\
    \midrule
    Smiling & change the expression to neutral \\*
     & change the expression to neutral, keeping the rest of the picture unchanged \\*
     & make the person have a neutral facial expression \\*
     & replace the smile with a neutral expression, preserving facial identity \\*
     & edit only the mouth and cheeks, change the smile to a neutral expression \\
    \midrule
    Straight\_Hair & change straight hair to wavy hair \\*
     & change straight hair to wavy hair, keeping the rest of the picture unchanged \\*
     & make the hair wavy and textured, keeping the rest of the picture unchanged \\*
     & replace straight hair with wavy hair, preserving facial identity \\*
     & edit only the hair texture, change it from straight to wavy \\
    \midrule
    Wavy\_Hair & change wavy hair to straight hair \\*
     & change wavy hair to straight hair, keeping the rest of the picture unchanged \\*
     & make the hair straight and smooth, keeping the rest of the picture unchanged \\*
     & replace wavy hair with straight hair, preserving facial identity \\*
     & edit only the hair texture, change it from wavy to straight \\
    \midrule
    Wearing\_Earrings & remove the earrings \\*
     & remove the earrings, keeping the rest of the picture unchanged \\*
     & take off the earrings, keeping the rest of the picture unchanged \\*
     & replace the earrings with bare ears, preserving facial identity \\*
     & edit only the ears, remove the earrings \\
    \midrule
    Wearing\_Hat & remove the hat \\*
     & remove the hat, keeping the rest of the picture unchanged \\*
     & take off the hat and reveal the hair, keeping the rest of the picture unchanged \\*
     & replace the hat with natural hair, preserving facial identity \\*
     & edit only the head area, remove the hat \\
    \midrule
    Wearing\_Lipstick & remove the lipstick \\*
     & remove the lipstick, keeping the rest of the picture unchanged \\*
     & make the lips appear natural and lipstick-free \\*
     & replace the lipstick with natural lip color, preserving facial identity \\*
     & edit only the lips, remove the lipstick \\
    \midrule
    Wearing\_Necklace & remove the necklace \\*
     & remove the necklace, keeping the rest of the picture unchanged \\*
     & take off the necklace, keeping the rest of the picture unchanged \\*
     & replace the necklace with a bare neck, preserving overall composition \\*
     & edit only the neck area, remove the necklace \\
    \midrule
    Wearing\_Necktie & remove the necktie \\*
     & remove the necktie, keeping the rest of the picture unchanged \\*
     & take off the necktie, keeping the rest of the picture unchanged \\*
     & replace the necktie with a bare collar, preserving overall composition \\*
     & edit only the neck area, remove the necktie \\
    \midrule
    Young & make the person appear older \\*
     & make the person appear older, keeping the rest of the picture unchanged \\*
     & age the person by 20-30 years, keeping the rest of the picture unchanged \\*
     & replace the young appearance with an aged appearance, preserving facial identity \\*
     & edit only the face, add signs of aging like wrinkles and gray hair \\
\end{longtable}}

\clearpage
\section{Dataset, Models and Steering Methods}
\label{app:details}

\subsection{Triplet Dataset Content}
\label{app:concepts}

The CelebA dataset~\citep{liu2015faceattributes} contains facial images with multiple attribute annotations. It is available under a Non-Commercial Research Only agreement and can be loaded via \texttt{torchvision.datasets.CelebA}. CelebA has 40 attributes, listed in \Cref{tab:celeba_concepts}, of which only 22 retain at least $110$ triplets, a threshold we set to ensure enough samples in the 70/30 train/test split used for further analysis.

\begin{table}[h]
    \centering
    \caption{\textbf{List of created triplets for CelebA.} $n$ is the number of triplets (out of 200 source images edited per attribute) that remain after the filtering (Appendix~\ref{app:threshold_details}). \ok\ marks the 22 concepts that form $\mathcal{D}$, whereas \no\ marks the attributes left out.}
    \label{tab:celeba_concepts}
    \begin{tabular}{lcc}
    \toprule
    Attribute & $n$ & Steered \\
    \midrule
    Bangs & 195 & \ok \\
    Blond Hair & 194 & \ok \\
    Brown Hair & 191 & \ok \\
    Young & 191 & \ok \\
    Bald & 188 & \ok \\
    Wavy Hair & 187 & \ok \\
    Straight Hair & 186 & \ok \\
    Smiling & 185 & \ok \\
    Attractive & 182 & \ok \\
    Sideburns & 182 & \ok \\
    Eyeglasses & 173 & \ok \\
    Mouth Slightly Open & 166 & \ok \\
    Wearing Hat & 166 & \ok \\
    Blurry & 163 & \ok \\
    Goatee & 159 & \ok \\
    Male & 145 & \ok \\
    Mustache & 139 & \ok \\
    Black Hair & 133 & \ok \\
    No Beard & 125 & \ok \\
    Chubby & 121 & \ok \\
    Pale Skin & 121 & \ok \\
    Narrow Eyes & 115 & \ok \\
    Oval Face & 106 & \no \\
    Bushy Eyebrows &  88 & \no \\
    Wearing Necktie &  84 & \no \\
    5 o'Clock Shadow &  73 & \no \\
    Pointy Nose &  73 & \no \\
    Wearing Necklace &  67 & \no \\
    Rosy Cheeks &  64 & \no \\
    Receding Hairline &  57 & \no \\
    Big Lips &  55 & \no \\
    Gray Hair &  52 & \no \\
    High Cheekbones &  51 & \no \\
    Wearing Earrings &  45 & \no \\
    Bags Under Eyes &  44 & \no \\
    Big Nose &  39 & \no \\
    Arched Eyebrows &  32 & \no \\
    Double Chin &  29 & \no \\
    Heavy Makeup &  27 & \no \\
    Wearing Lipstick &  18 & \no \\
    \bottomrule
    \end{tabular}
\end{table}

\subsection{Vision Models}
\label{app:vision_models}

In the paper, we use the following openly available vision foundation models from the Hugging Face library~\footnote{\url{https://huggingface.co/}}, with their default hyperparameters, in float32:
\begin{itemize}
    \item CLIP ViT-B/32~\citep{radford2021learning}: \texttt{openai/clip-vit-base-patch32} (MIT License).
    \item SigLIP ViT-B/16~\citep{zhai2023sigmoid}: \texttt{google/siglip-base-patch16-224} (Apache 2.0 License).
    \item DINOv2 ViT-B/14~\citep{oquab2024dinov}: \texttt{facebook/dinov2-base} (Apache 2.0 License).
\end{itemize}

To generate and filter the counterfactual pairs, we use:
\begin{itemize}
    \item Qwen-Image-Edit-2511~\citep{wu2025qwen}: \texttt{Qwen/Qwen-Image-Edit-2511} in \texttt{bfloat16} (Apache 2.0 License).
    \item SigLIP2 So400M/14 (384 px)~\citep{tschannen2025siglip}: \texttt{google/siglip2-so400m-patch14-384} (Apache 2.0 License), which embeddings were used to train the TabPFN concept classifier.
    \item TabPFN-3~\citep{grinsztajn2026tabpfn3technicalreport,hollmann2023tabpfn}: the default TabPFN-3 classifier checkpoint via the \texttt{tabpfn} package (License v1.0, non-commercial).
\end{itemize}
\medskip

\noindent The similarities $\mathrm{sim}_{\mathrm{D}}$ and $\mathrm{sim}_{\mathrm{S}}$ to the original image are measured with the DINOv2 ViT-B/14 and SigLIP ViT-B/16 encoders listed above. For the linear probe/classifier, we use scikit-learn's \texttt{LogisticRegression} with the default L2 penalty and \texttt{max\_iter=1000} on standardized features.

\subsection{Steering Methods}
\label{app:methods}

We briefly describe each baseline used in our comparison, and in \Cref{tab:steering_methods} we summarize all the methods' steering approaches:
\begin{itemize}
    \item \textbf{Difference of Means (DiffMean)}, used as Contrastive Activation Addition (CAA)~\citep{rimsky2024steering} and as the mass-mean shift of Inference-Time Intervention (ITI)~\citep{li2023inferencetime}, computes the mean difference between counterfactual and original embeddings and uses it as the steering direction.
    \item \textbf{Linear Artificial Tomography (LAT)} from Representation Engineering (RepE)~\citep{zou2023representation} applies principal component analysis (PCA) to the paired differences $v_i = \tilde{a}(x_{c,i}) - a(x_i)$, with randomly flipped signs, and uses the top principal component as the steering direction.
    \item \textbf{AUROC Adaptation (AurA)}~\citep{suau2024whispering} scores each neuron by how well it alone separates the two classes (its AUROC) and dampens the neurons in proportion to this score. Since all methods here steer by addition, we use an additive variant that turns these per-neuron scores into a single direction.
    \item \textbf{Concept Activation Vectors (CAVs)}~\citep{kim2018interpretability} train a linear classifier to separate counterfactual from original embeddings and use the normal of its decision boundary as the concept direction.
    \item \textbf{Linear Activation Transport (Linear-AcT)}~\citep{rodriguez2025controlling} performs one-dimensional optimal transport independently on each embedding dimension, mapping the original distribution onto the counterfactual one with a per-coordinate affine map. Linear-AcT applies the full transport, while Linear-AcT$^*$ also tunes the transport strength $\kappa$.
    \item \textbf{Dual steering}~\citep{park2026the} steers in the geometry of the model's output distribution: it preconditions the DiffMean direction with the inverse Fisher information of the zero-shot head and walks along this natural-gradient direction, aiming to change the target concept while leaving the other outputs unchanged. The DiffMean is computed either in the steered representation space (\emph{Primal}) or on the dual representations, the probability-weighted means of the concept prompt embeddings (\emph{Dual}). In the \emph{Dual} DiffMean, the direction lies in the span of the prompts, so the entire walk stays within it.
    \item \textbf{ODESteer}~\citep{zhao2026odesteer} formulates steering as an ordinary differential equation whose vector field is the gradient of a barrier function, the log-density ratio between counterfactual and original embeddings estimated by kernel logistic regression, and integrates it with Euler steps.
\end{itemize}
\medskip
Each method was trained on the same $70\%$ per-concept split of images and tested on the remaining $30\%$. In \Cref{tab:steering_methods}, we group methods by how they produce the update:
\begin{itemize}
    \item Linear - methods produce a single direction vector (CAV) per concept
    \item Transport - methods produce a per-coordinate transport map
    \item Gradient-trained - methods are trained through the gradient
    \item Non-linear - methods develop a non-linear path-based walk 
\end{itemize}

\begin{table}[h]
    \small
    \centering
    \caption{\textbf{Comparison of steering methods.} We contrast steering methods evaluated in Section 5 and 6 across category of steering and how steering is performed. $v_i = \tilde{a}(x_{c,i}) - a(x_i)$ are the training directions of the concept. Local DiffMean is our proposed improvement over DiffMean, and the MLP is a simple gradient-trained baseline in the spirit of L2S~\citep{parekh2026learning}.}
    \label{tab:steering_methods}
    \begin{tabular}{lll}
    \toprule
    Method & Category & Direction / update rule \\
    \midrule
    DiffMean~\citep{rimsky2024steering,li2023inferencetime} & Linear & $u = \tfrac{1}{N}\sum_i v_i$ \\
    LAT~\citep{zou2023representation} & Linear & 1st PC of randomly-signed paired differences \\
    AurA~\citep{suau2024whispering} & Linear & $u=-g/\lVert g\rVert$, $g_j=\max(0,2(\mathrm{AUROC}_j-.5))$ (additive variant) \\
    SVM~\citep{kim2018interpretability} & Linear & normal of a linear SVM separating $\tilde{a}(x_c)$ from $a(x)$ \\
    LogReg~\citep{kim2018interpretability} & Linear & normal of an $\ell_2$-regularized logistic regression  \\
    Linear-AcT~\citep{rodriguez2025controlling} & Transport & per-coordinate affine map from the 1-D optimal-transport coupling of $a(x)$ and $\tilde{a}(x_c)$ \\
    Dual steering~\citep{park2026the} & Non-linear & natural-gradient walk under the Fisher metric of the zero-shot head \\
    ODESteer~\citep{zhao2026odesteer} & Non-linear & Euler steps along $\nabla h$, a learned log-odds barrier \\
    GT steering (oracle) & Linear & each test pair's own direction $v$ \\
    Local DiffMean (ours) & Linear & $u(x)=\sum_i w_i(x)\,v_i$, $w_i(x) = \mathrm{softmax}_i\bigl(\cos(a(x),a(x_i))/\tau\bigr)$ \\
    MLP & Gradient-trained & residual update $a(x) + u_\theta(x)$, $u_\theta(x) = W_2\,\mathrm{GELU}(W_1 a(x))$ \\
    \bottomrule
    \end{tabular}
\end{table}
\medskip
\textbf{Evaluation protocol.} At the output embedding for linear methods, we swept $\lambda$ over values between $[0, 5]$, \ie, displacements from $0$ to $5\bar{\delta}_c$, where $\bar{\delta}_c$ is the concept's mean training $\lVert v\rVert$, and for each pair we keep the value closest to $\tilde{a}(x_c)$ by cosine similarity (COS) or by $\ell_1$ (MAE) distance. At intermediate layers, DiffMean, Local DiffMean, MLP, and GT are fit on that layer's embeddings and injected there, with $\lambda$ on a $50$-point grid ($0$, and $2^{-4}$ to $2^{8}$), where $\bar{\delta}_c$ is computed at that layer. In both cases, $\lambda$ is selected by COS or MAE at the output of the vision model.

\textbf{MLP training.} The MLP $u_\theta$ has one hidden layer with GELU activation, and its output layer is initialized to zero. At the output, it is trained with the loss $\lVert a(x) + u_\theta(x) - \tilde a(x_c)\rVert^2 + \rho\lVert u_\theta(x)\rVert^2$, the MSE feature-distillation loss of CLIP-KD~\citep{yang2024clip} with a norm penalty. At an intermediate layer $\ell$, $u_\theta(a_\ell(x))$ is added to $a_\ell(x)$, and the result is propagated through the remaining layers, so the first term is measured at the output against $\tilde a(x_c)$. We use AdamW with weight decay $10^{-3}$, batch size 64, and gradient clipping at norm 1. The training pairs of each concept are split 80/20, and the 20\% is used both for early stopping (at most 300 epochs, patience 20) and for selecting the hyperparameters in \Cref{tab:steering_hparams}. The final MLP is not retrained on the full training set.

\textbf{ODESteer and Dual steering.} Both methods walk a path from $x$ rather than adding one fixed direction. \emph{For ODESteer}, we use the official implementation\footnote{\url{https://github.com/ZhaoHongjue/odesteer}} with the hyperparameters reported in the paper and in the repository's configuration. We differ from the original work only in where the walk stops: instead of integrating for a fixed time, we take 200 steps of length $\eta = 5\bar{\delta}_c/200$, so the path covers the same displacements as the $\lambda$ grid of the linear methods. As for every other method, we keep the point closest to $x_c$ by COS or MAE for each pair.

\emph{For Dual steering} we follow Algorithm~1 of \citet{park2026the} and the authors' CLIP code\footnote{\url{https://github.com/KihoPark/dual-steering}}, using the zero-shot head whose rows $G$ are the embeddings of the 22 concept prompts. As in the official code, embeddings on both sides are unit-normalized and scaled by $\sqrt{T}$, where $T$ is the model's logit scale, and logits are raw inner products. We depart from the original work in four places. First, the paper treats only softmax heads such as CLIP's; for SigLIP's sigmoid head we use the Fisher of independent sigmoids, $G^\top \mathrm{diag}(p(1-p))\,G$. Second, the paper stops once the target probability reaches 0.9999, which our edits do not require, since for each method we keep the point closest to $x_c$ using COS or MAE. Third, we solve the linear system exactly rather than with 20 conjugate-gradient iterations, which the paper reports as equivalent. Fourth, since our metrics compare unnormalized embeddings, each point on the walk is re-scaled to the $x$ scale by multiplying it by $\lVert x\rVert/\sqrt{T}$.

Because the regularizer $\epsilon = 5\times10^{-3}$ added to the Fisher (denoted $\alpha$ in \citet{park2026the}) is absolute, its effect depends on the scale of the Fisher, which here comes from 22 prompts rather than the authors' class vocabulary. Dual steering$^*$ therefore chooses $\epsilon$ per concept in the same way as Local DiffMean's $\tau$ (\Cref{tab:steering_hparams}): each training pair is walked for the default 3000 steps along the direction estimated without that pair, its best point is chosen by COS, and the $\epsilon$ with the best score is kept.

\begin{table}[h]
    \scriptsize
    \centering
    \caption{\textbf{Hyperparameter search for steering methods.} We report, for each method, its hyperparameters.}
    \label{tab:steering_hparams}
    \begin{tabular}{lll}
    \toprule
    Method & Hyperparameter & Search range / selection \\
    \midrule
    SVM & $C$ & 20 log-spaced values in $[10^{-3},10^{3}]$, chosen by ROC-AUC on a stratified 20\% hold-out \\
    Linear-AcT$^*$ & strength $s$ & 201 values in $[0,5]$, chosen by COS or MAE \\
    Local DiffMean & $\tau$ & $\{1,2,5\}\times\{10^{-4},\dots,10^{-1}\}$ and $\infty$, chosen by leave-one-out on the training pairs \\
    MLP & learning rate & $\{1,3\}\times\{10^{-4},\dots,10^{-2}\}$, chosen by validation loss \\
    MLP & $\rho$ (weight on $\lVert u_\theta(x)\rVert^2$) & $\{0,10^{-4},10^{-3},10^{-2}\}$, chosen by validation loss \\
    MLP & hidden width & $\{128,256\}$, chosen by validation loss \\
    Dual steering$^*$ & regularizer $\epsilon$ & $\{5\times10^{-5},\dots,50\}$ in factors of 10, chosen by leave-one-out on the training pairs \\
    \bottomrule
    \end{tabular}
\end{table}

\clearpage
\section{Additional Analysis}
\label{app:analysis}

In this section, we present additional analyses that supplement the results of the main text. We compare the default and Youden's thresholds in Appendix~\ref{app:thresholds}, analyze artifact directions in Appendix~\ref{app:artifact}, ablate the edit model in Appendix~\ref{app:edit_ablation}, examine concept magnitudes in Appendix~\ref{app:magnitude_vs_pixel}, report the cosine similarity of counterfactual samples in Appendix~\ref{app:cosine} and the CKA of model representations in Appendix~\ref{app:cka}, provide supplementary analysis on locality in Appendix~\ref{app:locality}, and show probing results per layer in Appendix~\ref{app:probe_layers}.

\clearpage
\subsection{Comparison between Default and Youden's Threshold}
\label{app:thresholds}

\begin{figure}[h]
  \centering
  \includegraphics[width=0.55\linewidth]{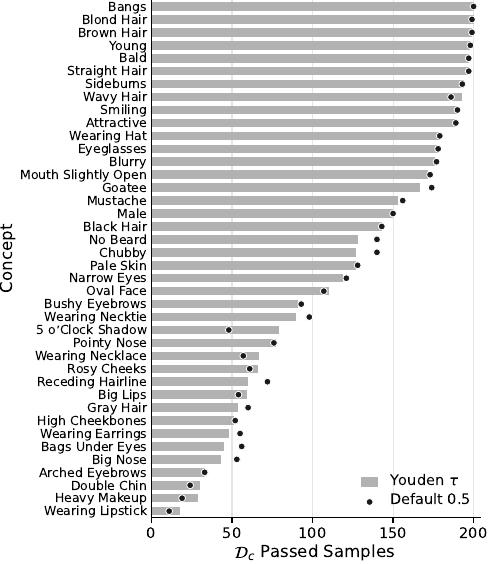}
   \caption{\textbf{Comparison of passed samples under the default vs.\ Youden's threshold.} For stage 2 (verification and selection for the edit sample $x_c$), we compare the number of samples per concept from CelebA that passed thresholding under both thresholds: the default ($0.5$) and Youden's ($\gamma_c$). Both thresholds retain a similar number of samples, except for \texttt{5 o'Clock Shadow}, indicating that the classifier's default threshold is already well calibrated under the assumption that Youden's threshold identifies the calibrated one.}
  \label{fig:distribution_threshold}
\end{figure}

\begin{figure}[h]
  \centering
  \includegraphics[width=0.46\linewidth]{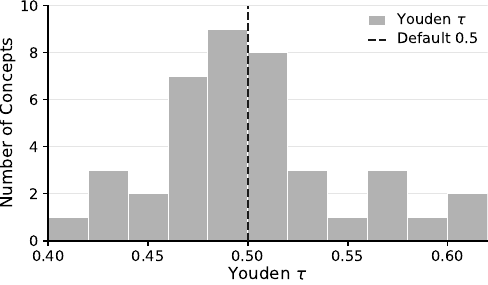}
  \caption{\textbf{Distribution of Youden's thresholds.} Histogram of the per-concept thresholds $\gamma_c$ selected by maximizing Youden's J statistic.}
  \label{fig:histogram_trehshold}
\end{figure}

In \Cref{fig:distribution_threshold}, we show the number of samples that passed the edit selection and filtering stage (see Appendix~\ref{app:threshold_details} for details). In this figure, we compare the concept classifier $f_c$ at the default threshold of $0.5$ against Youden's threshold $\gamma_c$. Most concepts yield a similar number of samples under either setting, with only several concepts not within $\pm 10$ of each other. To understand why the results are similar, we plot the distribution of Youden's thresholds in \Cref{fig:histogram_trehshold}, confirming that the decision boundaries generally lie close to the default $0.5$ threshold.

\clearpage
\subsection{Generative Artifact Analysis}
\label{app:artifact}

\begin{figure}[h]
  \centering
  \begin{subfigure}[b]{0.33\textwidth}
    \centering
    \includegraphics[width=\linewidth]{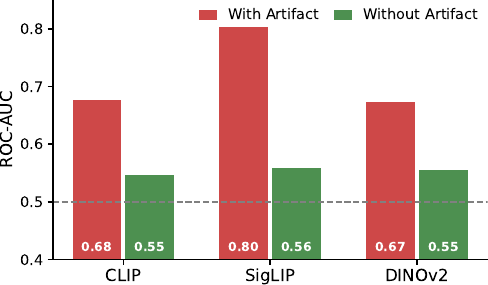}
    \caption{Directions, non-linear}
  \end{subfigure}%
  \hfill
  \begin{subfigure}[b]{0.33\textwidth}
    \centering
    \includegraphics[width=\linewidth]{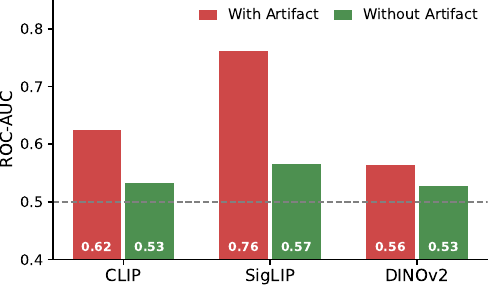}
    \caption{Embeddings, detect artifact in $x_{\mathrm{id}}$}
  \end{subfigure}%
  \hfill
  \begin{subfigure}[b]{0.33\textwidth}
    \centering
    \includegraphics[width=\linewidth]{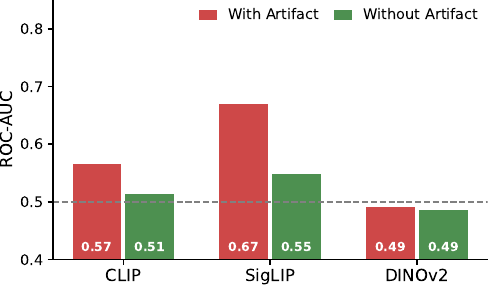}
    \caption{Embeddings, detect artifact in $x_c$}
  \end{subfigure}
  \caption{\textbf{Evaluating artifact removal on directions and embeddings.} We extend Figure 3 with (a) replacing the linear probe by the non-linear TabPFN classifier, and (b, c) using a linear probe to separate the original $a(x)$ from its reconstruction $a(x_{\mathrm{id}})$ and scored on (b) $a(x)$ against $a(x_{\mathrm{id}})$ and (c) $a(x)$ against the edit $a(x_c)$. ``Without Artifact'' denotes that $\hat{s}$ is removed from both classes and the classifier is retrained. Since the probe in (c) never sees an edit during training, its score above chance on CLIP and SigLIP indicates that $x_c$ carries part of the artifact of $x_{\mathrm{id}}$, and \Cref{eq:artifact_removal} removes most of it.}
  \label{fig:artifact_tabpfn}
\end{figure}

In \Cref{fig:artifact_tabpfn}, we extend the Figure 3 analysis, where a linear probe, under the assumption that $x_c$ and $x_{\mathrm{id}}$ share the same generation artifact, distinguishes the direction derived from the original, $a(x_c) - a(x)$, from the one derived from the reconstruction, $a(x_c) - a(x_{\mathrm{id}})$. We test whether the probe's performance drops once the single-direction $\hat{s}$, estimated on a separate half of the training images, is removed from both training and evaluation samples. In \Cref{fig:artifact_tabpfn}a, we replace the linear probe with the non-linear TabPFN classifier, whose ROC-AUC also drops substantially, close to chance. In \Cref{fig:artifact_tabpfn}b and \Cref{fig:artifact_tabpfn}c, we switch from classifying directions to classifying embeddings with a linear probe. In (b), the probe separates the original $a(x)$ from its reconstruction $a(x_{\mathrm{id}})$, and removing $\hat{s}$ lowers the ROC-AUC to near chance. In (c), the probe trained in (b) scores the original $a(x)$ against the edit $a(x_c)$. On CLIP and SigLIP, the ROC-AUC above chance indicates that the edit carries part of the same
artifact as the reconstruction, and after removing $\hat{s}$, the probe falls close to chance. On DINOv2, the probe finds no artifact in the edit, and it detects the reconstruction's artifact only weakly. Removing $\hat{s}$ does not affect the steering evaluation on DINOv2, since the edit directions are nearly orthogonal to $\hat{s}$ as shown in \Cref{fig:noise_similarity}. \Cref{app:steering-output} confirms this, as the method rankings are unchanged whether or not $\hat{s}$ is removed from the representations.

\begin{figure}[h]
  \centering
  \includegraphics[width=\textwidth]{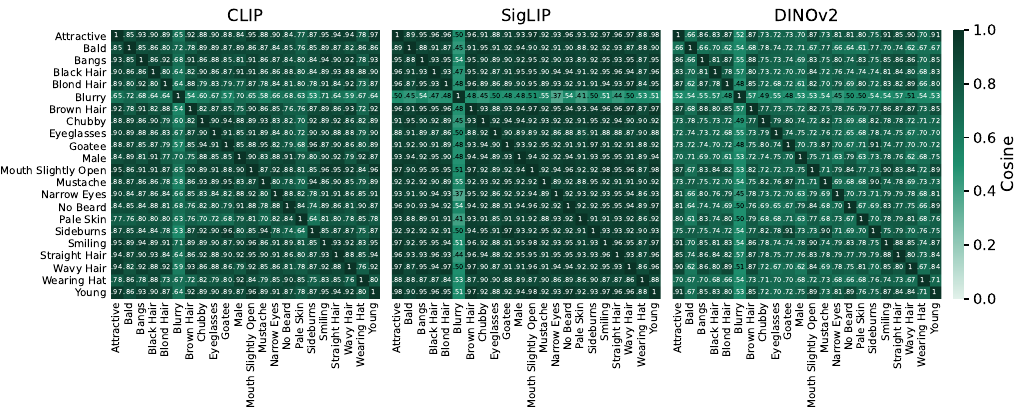}
   \caption{\textbf{Per-concept similarity of the artifact direction $s_{\mathrm{art}}$.} We compute each concept's artifact direction $\hat{s}_c$ by averaging the per-sample directions $a(x_{\mathrm{id}}) - a(x)$ over the images of concept $c$ at the output $P$, then compute its cosine similarity to every other concept's direction. Since all reconstructions use the same identity prompt, these similarities reveal how stable the artifact direction is across concepts. The directions are broadly consistent, with \textit{Blurry} the least similar on every backbone.}
  \label{fig:noise_probe}
\end{figure}

In \Cref{fig:noise_probe}, we compute each concept's artifact direction at the output and calculate their pairwise similarity. The directions are broadly similar, although \textit{Blurry} is the least similar to the others on all three backbones, which at first seems counterintuitive. Next, in \Cref{fig:noise_similarity}, we report the absolute cosine similarity between the edit directions before artifact removal and $\hat{s}_\ell$, since the cleaned $v$ is orthogonal to it by construction. In the lowest layers, the alignment with $\hat{s}_\ell$ is high, but it falls close to orthogonal as we approach the output. \textit{Blurry} remains consistently one of the most aligned concepts at the output of every backbone, with a negative signed cosine at every layer. We hypothesize that the generation artifact is partly a loss of fine detail, which opposes the removal of blur and is less present in images that are already blurred.

\begin{figure}[h]
  \centering
  \includegraphics[width=\linewidth]{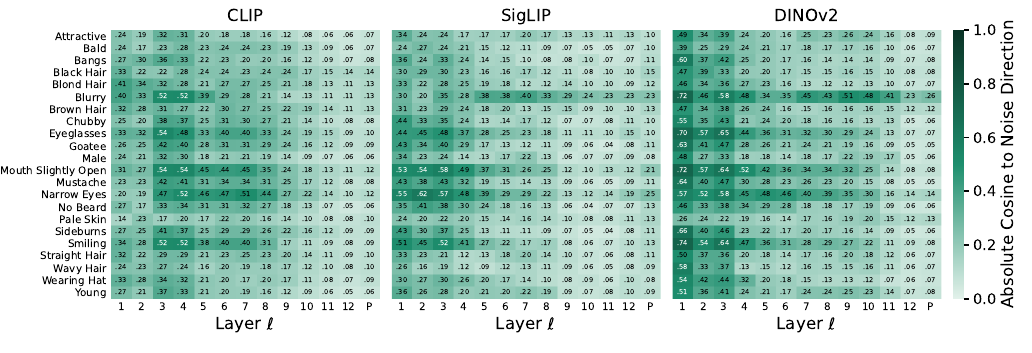}
  \caption{\textbf{Alignment of edit directions with the artifact direction across layers.} For each concept and layer $\ell$, we report the absolute cosine similarity between the edit direction before artifact removal, $a_\ell(x_c) - a_\ell(x)$, and the pooled artifact direction $\hat{s}_\ell$, averaged over the concept's pairs. Alignment is stronger at early layers and weakens towards the output, where \textit{Blurry} remains the most aligned concept.} 
  \label{fig:noise_similarity}
\end{figure}
\subsection{Choice of Edit Model}
\label{app:edit_ablation}

\begin{figure}[h]
  \centering
  \begin{subfigure}{0.24\linewidth}
    \centering
    \includegraphics[width=\linewidth]{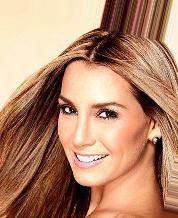}
    \caption{Original ($x$)}
    \label{fig:ablation-original}
  \end{subfigure}
  \begin{subfigure}{0.24\linewidth}
    \centering
    \includegraphics[width=\linewidth]{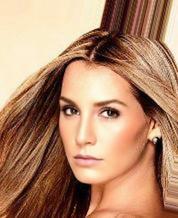}
    \caption{Qwen-Image-Edit-2511}
    \label{fig:ablation-qwen}
  \end{subfigure}
  \begin{subfigure}{0.24\linewidth}
    \centering
    \includegraphics[width=\linewidth]{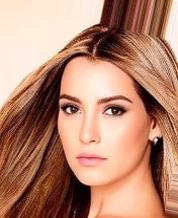}
    \caption{FLUX.2 [klein]}
    \label{fig:ablation-klein}
  \end{subfigure}
  \begin{subfigure}{0.24\linewidth}
    \centering
    \includegraphics[width=\linewidth]{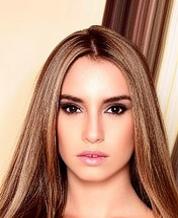}
    \caption{FLUX.2 [dev]}
    \label{fig:ablation-flux2}
  \end{subfigure}
  \caption{\textbf{Choice of edit model.} We compare Qwen-Image-Edit-2511 (b) with FLUX.2 [klein] (c) and FLUX.2 [dev] (d) on the original image (a). All three models remove the \texttt{Smiling} concept, but [dev] changes the face alignment, and [klein] over-smooths the face.}
  \label{fig:ablation-editor}
\end{figure}

\begin{figure}[h]
  \centering
  \begin{subfigure}{0.46\textwidth}
    \centering
    \includegraphics[width=\linewidth]{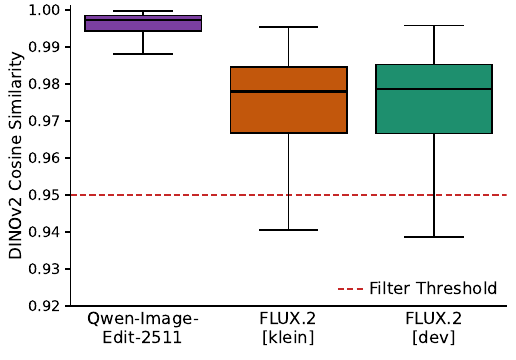}
  \end{subfigure}%
  \hfill
  \begin{subfigure}{0.46\textwidth}
    \centering
    \includegraphics[width=\linewidth]{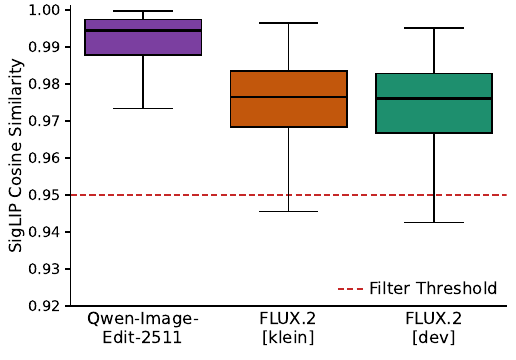}
  \end{subfigure}%
  \caption{\textbf{Reconstruction consistency across edit models.} For each CelebA concept, we compare how similar each editor's reconstruction sample $x_{\mathrm{id}}$ (Qwen-Image-Edit-2511, FLUX.2 [dev], FLUX.2 [klein]) is to the original image $x$, using DINOv2 (\emph{left}) and SigLIP (\emph{right}) image similarity. We run edit models at the default number of steps $s_{0}$ and create $200$ pairs per concept for each model. On both metrics, Qwen outperforms the FLUX models, which score similarly, although [klein] is significantly smaller and faster (see \Cref{tab:editors}).}
  \label{fig:visual_edit_quant}
\end{figure}

In this section, we ablate the edit model $E$ among open-source alternatives. In \Cref{fig:ablation-editor}, we compare the default model Qwen-Image-Edit-2511 with two other open-weight editors, FLUX.2 [dev] and FLUX.2 [klein]~\citep{flux-2-2025}.  We observe that FLUX.2 [dev] changes the face alignment, while FLUX.2 [klein] preserves it better but over-smooths faces. In \Cref{fig:visual_edit_quant}, we present this observation quantitatively. We conduct a consistency analysis based on the stage 3 reconstruction comparison, which measures how consistent images are under the identity prompt $p_{\mathrm{id}}$ by comparing DINOv2 and SigLIP image similarities~\citep{ruiz2023dreambooth} between the reconstructed and original samples. Both DINOv2 and SigLIP similarities confirm the visual findings in \Cref{fig:ablation-editor}, with Qwen-Image-Edit-2511 scoring highest on each metric. We therefore choose Qwen-Image-Edit-2511. Since edit models may still misinterpret a concept or produce incorrect edits, as evidenced in \Cref{fig:qualitative}(b) and (c) for Qwen-Image-Edit-2511, future work could combine future edit models to diversify the oversampled candidates.

\subsection{Correlation between Magnitude and Pixel Change}
\label{app:magnitude_vs_pixel}

\begin{figure}[h]
  \centering
  \includegraphics[width=1.0\linewidth]{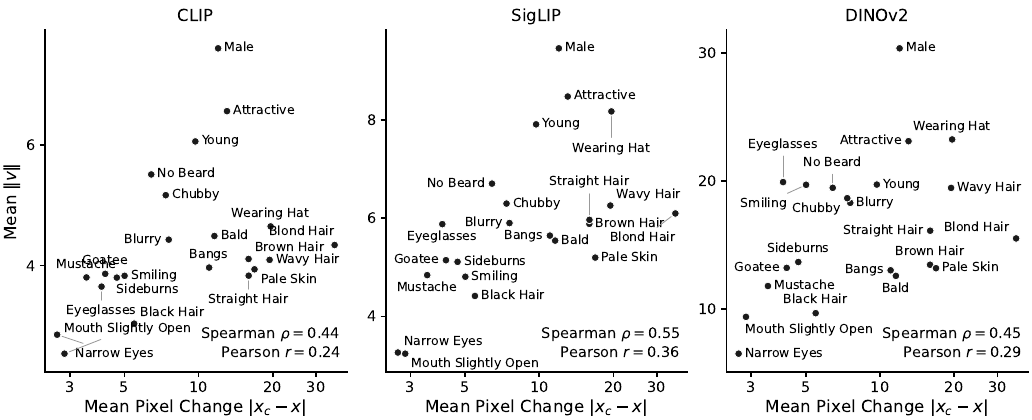}
  \caption{\textbf{Correlation between direction magnitude and pixel difference.} We plot the mean pixel difference between $x$ and $x_c$ (log axis) against the magnitude of the direction $v$, aggregated per concept $c$, for CLIP (left), SigLIP (middle), and DINOv2 (right). Bigger pixel changes tend to move the embedding further on all three backbones. However, both Spearman and Pearson correlations show that this relationship is only moderate.}
  \label{fig:magnitude}
\end{figure}

In this section, we investigate what the magnitude of the concept direction $v$ encodes. As in \Cref{fig:geometry}a, we show that orientation alone identifies the concept; in \Cref{tab:magnitude}, we show that, on the other hand, norm alone does not. Following this, we examine whether the magnitude of the direction tracks how much an edit changes the image. In \Cref{fig:magnitude}, we plot the per-concept averaged norm against the pixel change, averaged over all pixels and RGB channels. Each view provides evidence that larger pixel changes tend to come with a larger norm, though, as shown by the \texttt{Male} and \texttt{Blond Hair} concepts, this is not always the case, suggesting that the embedding responds more to \emph{what} an edit changes than to \emph{how much} of the image it touches. The per-sample Pearson and Spearman correlations confirm this trend: the norm tends to increase with pixel change, but not linearly, and this difference is not the only factor determining the norm.

\begin{table}[h]
\centering
\caption{\textbf{Concept prediction based on direction information.} We extend the evaluation from \Cref{fig:geometry}a by adding the same linear probe on the norm of the concept directions. The unit-norm directions $v$ follow the raw directions' performance, with the norm alone insufficient to distinguish between concepts. We report the mean $\pm$ std over 22 concepts.}
\label{tab:magnitude}
\begin{tabular}{lccc}
    \toprule
      & CLIP & SigLIP & DINOv2 \\
    \midrule
    raw & $0.92_{\pm0.12}$ & $0.91_{\pm0.16}$ & $0.92_{\pm0.12}$ \\
    unit & $0.92_{\pm0.13}$ & $0.91_{\pm0.16}$ & $0.91_{\pm0.12}$ \\
    norm & $0.13_{\pm0.21}$ & $0.13_{\pm0.20}$ & $0.13_{\pm0.22}$ \\
    \bottomrule
\end{tabular}
\end{table}

\subsection{Cosine Similarity of Counterfactual Samples across Layers}
\label{app:cosine}

\begin{figure}[h]
  \centering
  \includegraphics[width=0.36\linewidth]{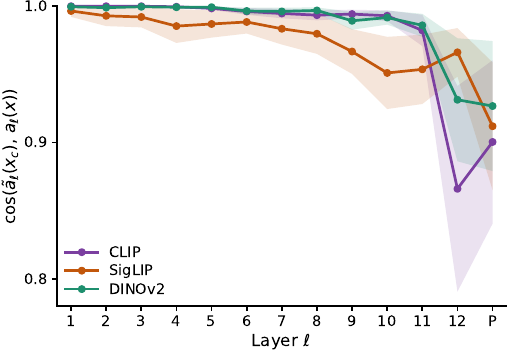}
  \caption{\textbf{Cosine similarity between counterfactual samples.} We extend the cross-layer analysis of Figure 5a to the cosine similarity between $x$ and $x_c$ at each layer for all three backbones. Unlike the magnitude, similarity stays mostly flat until layer 11, where it shifts sharply, in line with the magnitude trend. SigLIP is the only backbone whose similarity drops steadily across all layers, which we attribute to representing $x$ and $x_c$ by pooling over all tokens, whereas CLIP and DINOv2 use a single CLS token.}
  \label{fig:cosin}
\end{figure}

\subsection{Structure of Image Representations in Vision Foundation Models}
\label{app:cka}

\begin{figure}[h]
  \centering
  \includegraphics[width=\linewidth]{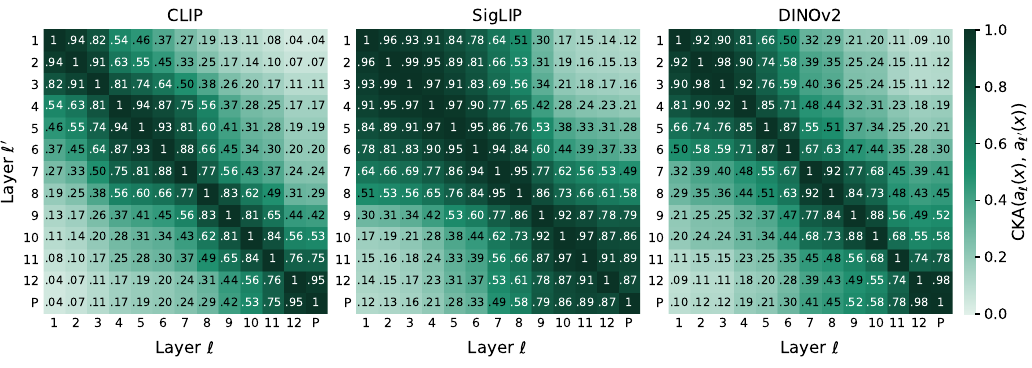}
  \caption{\textbf{Cross-layer representation structure of vision foundation models.} We compute CKA between every pair of layers on the representations of the original image $a(x)$. Each model shows distinct blocks within which representations are more similar.}
  \label{fig:cka}
\end{figure}

Following the CKA study of vision-model representations by \citet{raghu2021do}, we show the same analysis for CLIP, SigLIP, and DINOv2 in \Cref{fig:cka}. We follow the implementation of debiased linear CKA~\citep{kornblith2019similarity}~\footnote{\url{https://github.com/google-research/google-research/blob/master/representation_similarity/Demo.ipynb}} for the analysis. Compared with ViTs trained for classification in \citet{raghu2021do}, the self-supervised backbones we study exhibit a block structure closer to the ResNet pattern also reported in the authors' work. We identify the following blocks, within which representations stay fairly stable and between which they change sharply (P denotes the output layer): CLIP has $1$--$3$, $4$--$8$, $9$--$10$, $10$--$11$, and $12$--P, SigLIP has two main blocks, $1$--$8$ and $9$--P, and DINOv2 has $1$--$6$, $7$--$10$, and $12$--P.

\subsection{Locality of Direction Consistency}
\label{app:locality}

\begin{figure}[h]
  \centering
  \includegraphics[width=\linewidth]{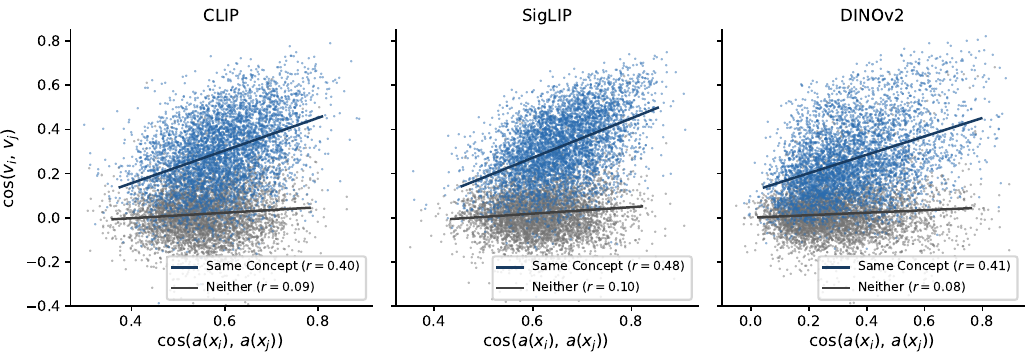}
  \caption{\textbf{Correlation between direction similarity and source-image similarity.} For every pair of directions from two different source images, we plot their cosine similarity along the similarity between their source images at each model, extending the analysis of \Cref{fig:geometry}c. Same-image pairs are omitted, as their source similarity is 1. The remaining pairs are split into those that come from the same concept and those that share neither concept nor image. Dots show 5{,}000 random pairs per group, while the OLS lines and Pearson $r$ use all pairs. Same-concept pairs have a much steeper slope and a higher correlation, while across concepts the correlation is small.}
  \label{fig:locality}
\end{figure}

To further support our improvement of DiffMean, which weights each direction by how close its source is to the steered sample, we conduct a correlation analysis in \Cref{fig:locality} between the cosine similarity of paired directions and the cosine similarity of their source images $x$ at the output of each model. Across vision models, OLS fits show that pairs with more similar source images also have more similar directions, especially when both directions stem from the same concept. This motivates weighting the directions by the proximity of their source image to the evaluated sample, and we test whether the resulting Local DiffMean outperforms DiffMean.

\subsection{Concept Detection per Layer}
\label{app:probe_layers}

\begin{figure}[h]
  \centering
  \begin{subfigure}[b]{0.33\textwidth}
    \centering
    \includegraphics[width=\linewidth]{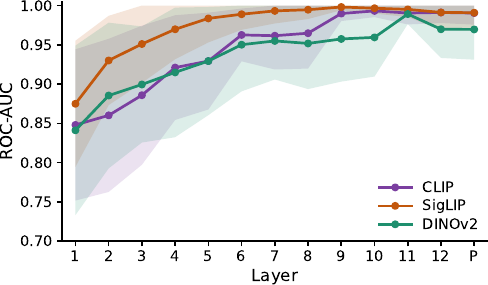}
    \caption{Detection of counterfactuals}
  \end{subfigure}%
  \hfill
  \begin{subfigure}[b]{0.33\textwidth}
    \centering
    \includegraphics[width=\linewidth]{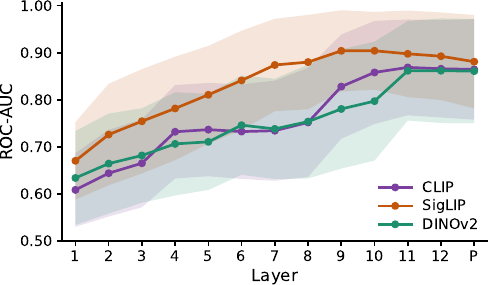}
    \caption{Performance on the CelebA validation set}
  \end{subfigure}%
  \hfill
  \begin{subfigure}[b]{0.33\textwidth}
    \centering
    \includegraphics[width=\linewidth]{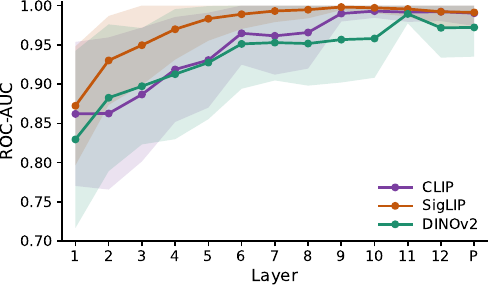}
    \caption{Detection of counterfactuals with artifact}
  \end{subfigure}
  \caption{\textbf{Concept classification at each layer.} For every concept and layer $\ell$, we train a logistic regression probe to separate the original image's activation $a_\ell(x)$ from its counterfactual's cleaned activation $\tilde{a}_\ell(x_c)$ (a). In (b), we score the same probes on the CelebA validation images against their attribute labels. In (c), we instead separate $a_\ell(x_{\mathrm{id}})$ from $a_\ell(x_c)$, with neither cleaned of $\hat{s}$. In (a) and (c), the probes are fitted on the training pairs and scored on the held-out pairs of the split used for steering. Lines show the mean over the 22 concepts for each backbone.}
  \label{fig:classifier}
\end{figure}

\begin{figure}[h]
  \centering
  \includegraphics[width=\linewidth]{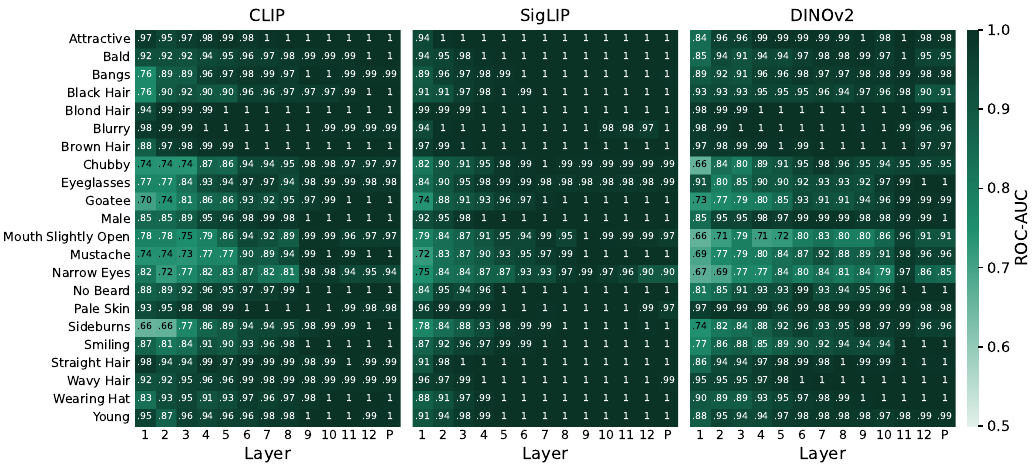}
  \caption{\textbf{Per-concept classification heatmap.} We extend the \Cref{fig:classifier} with individual concept probe performance across the layers. In the first layers, localized concepts such as \textit{Mustache} or \textit{Narrow Eyes} yield moderate ROC-AUC scores, while more global ones such as \textit{Male} or \textit{Pale Skin} are already linearly separable from the first layer.}
  \label{fig:classifier_backbones}
\end{figure}

In \Cref{fig:classifier}, we train a linear probe for each concept at each layer to separate (a) the original $x$ from the cleaned counterfactual $x_c$, and (c) $x_{\mathrm{id}}$ from $x_c$, with neither cleaned of $\hat{s}$. In \Cref{fig:classifier}b, we apply the probes from (a) to the CelebA validation set and score them against its attribute labels. The classifier already reaches an AUC above $0.8$ in the first layers, and from the 4th layer onward its scores are above $0.9$ in all backbones. On the unpaired CelebA validation set, performance is lower but also rises with depth. This alone does not indicate that the concept emerges in the early layers, as ROC-AUC does not address that question~\citep{zaigrajew2026swordbench}, but it does show that the representation is already linearly decodable at this point. In \Cref{fig:classifier_backbones}, we report the per-concept scores behind the means in \Cref{fig:classifier}a. Localized concepts such as \textit{Mustache} or \textit{Narrow Eyes} are harder to distinguish in the early layers than global ones such as \textit{Male}, although each backbone reaches a near-perfect score by the final layers, with some concepts consistently showing larger separability earlier than others. Interestingly, \textit{Narrow Eyes} and \textit{Mouth Slightly Open} are among the hardest concepts to classify, and their best layer is not always the last one, indicating that some concepts are decodable only in the last few layers, even though they remain separable at the end.

\clearpage
\section{Additional Results}
\label{app:results}

In this section, we present extended results from the main text. In Appendix~\ref{app:representation}, we extend the counterfactual analysis across layers (Figure 5). In Appendix~\ref{app:steering-output}, we report logit metrics and results on other backbones (Table 1), and in Appendix~\ref{app:steering_lower} we cover steering at intermediate layers, extending Figure 6. The OOD results for intermediate steering are presented in Appendix~\ref{app:ood}, along with per-concept results that supplement the output-steering evaluation in Section 6.2 and Appendix~\ref{app:steering-output}.

\subsection{Cosine Similarity and CKA of Direction Vectors}
\label{app:representation}

\begin{figure}[h]
  \centering
  \includegraphics[width=\linewidth]{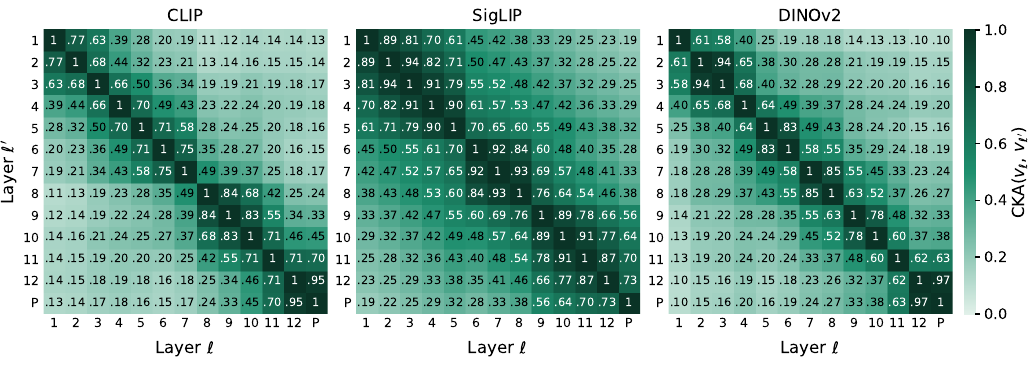}
  \caption{\textbf{CKA of $v_\ell$ across layers.} We extend analysis from Figure 5b to CLIP and DINOv2 along already presented SigLIP. Compared to the raw representations in \Cref{fig:cka}, the blocks are similar but more clearly separated, showing that the counterfactual analysis gives a sharper picture of how information propagates through the model.}
  \label{fig:cka_direction}
\end{figure}

\begin{figure}[h]
  \centering
  \includegraphics[width=\linewidth]{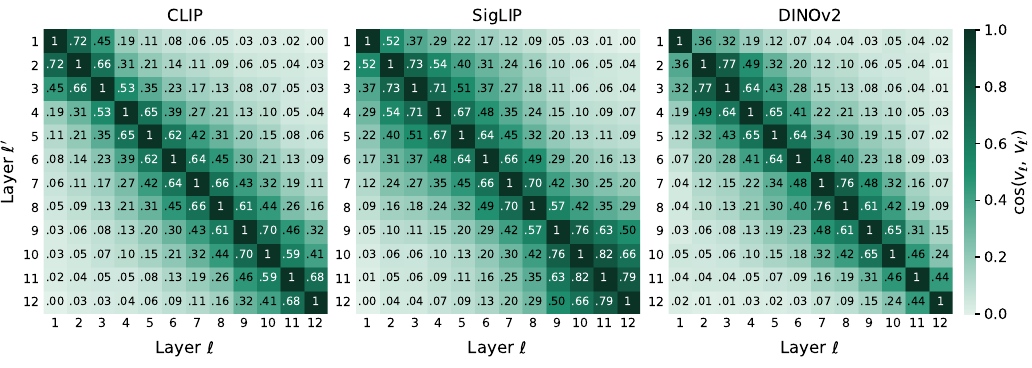}
    \caption{\textbf{Cosine similarity of $v_\ell$ across layers.} We extend Figure 5c to all vision models. Compared to the CKA-based block structure in \Cref{fig:cka_direction}, cosine similarity is more confined to neighboring layers, with the block structure still visible but less pronounced.}
  \label{fig:cosine}
\end{figure}

In \Cref{fig:cka_direction} and \Cref{fig:cosine}, we present the CKA and cosine similarity of the direction vectors $v_\ell$ across all layers for the three vision models, extending Figure 5b and Figure 5c, respectively.

\clearpage
\subsection{Steering at the Output Layer}
\label{app:steering-output}

In \Cref{tab:steering-output-siglip,tab:steering-output-clip} we extend the steering evaluation of Section 5.2 to SigLIP and CLIP. Alongside the $\ell_1$ and cosine metrics, we also include the logit metrics from Appendix~\ref{app:definitions}. Since both models can act as zero-shot classifiers over the 22 concepts, we can also measure how far the steered logits move: $\Delta\mathrm{logit}$ is the change in the target logit and $\Delta\mathrm{logit}_{\mathrm{off}}$ measures how closely the shifts of the 21 off-target logits match those of $x_c$ (see \Cref{eq:logit_metrics}). \Cref{tab:steering-output-dinov2-raw,tab:steering-output-siglip-raw,tab:steering-output-clip-raw} repeat this evaluation on representations that are not orthogonalized to the artifact direction $\hat{s}$ by \Cref{eq:artifact_removal}, with the methods trained, evaluated, and scored on the raw representations.

Local DiffMean outperforms DiffMean on the $\ell_1$ and cosine metrics and, together with the MLP, achieves the highest scores. On the logit metrics, Local DiffMean, the MLP, and Linear-AcT$^*$ preserve the off-target logits best, while on the target logit, Linear-AcT, LAT, DiffMean, and Local DiffMean all come close to $1$. With its default regularizer, Dual steering is weaker than DiffMean on every metric, but tuning it (Dual steering$^*$) raises the primal variant to DiffMean's level. On raw, uncleaned representations, the rankings are unchanged. 

\begin{table}[h]
\centering
\caption{\textbf{Evaluation of steering methods on DINOv2 uncleaned representations.} We perform same evaluation as \Cref{tab:steering-output-dinov2}, with the methods and metrics computed on the raw embeddings and logits, without the artifact cleaning from \Cref{eq:artifact_removal}. The best entry is \textbf{bold} and the second-best \underline{underlined}.}
\label{tab:steering-output-dinov2-raw}
\begin{tabular}{lcccc}
\toprule
 & \multicolumn{2}{c}{Chosen by COS} & \multicolumn{2}{c}{Chosen by MAE} \\
\cmidrule(lr){2-3}\cmidrule(lr){4-5}
Method & $\ell_1$ & cos & $\ell_1$ & cos \\
\midrule
AurA & $.08_{\pm.03}$ & $.14_{\pm.05}$ & $.08_{\pm.03}$ & $.14_{\pm.05}$ \\
SVM & $.08_{\pm.05}$ & $.15_{\pm.08}$ & $.08_{\pm.05}$ & $.15_{\pm.08}$ \\
LogReg & $.07_{\pm.06}$ & $.13_{\pm.10}$ & $.07_{\pm.06}$ & $.12_{\pm.10}$ \\
Linear-ACT & $.13_{\pm.06}$ & $.22_{\pm.10}$ & $.13_{\pm.06}$ & $.22_{\pm.10}$ \\
Linear-ACT$^*$ & $\underline{.16}_{\pm.06}$ & $\underline{.29}_{\pm.10}$ & $.16_{\pm.06}$ & $\underline{.29}_{\pm.10}$ \\
LAT & $.15_{\pm.06}$ & $.28_{\pm.09}$ & $.15_{\pm.06}$ & $.28_{\pm.09}$ \\
DiffMean & $\underline{.16}_{\pm.06}$ & $.28_{\pm.09}$ & $.16_{\pm.06}$ & $.28_{\pm.09}$ \\
Local DiffMean & $\mathbf{.20}_{\pm.08}$ & $\mathbf{.35}_{\pm.11}$ & $\underline{.20}_{\pm.08}$ & $\mathbf{.35}_{\pm.11}$ \\
ODESteer & $.14_{\pm.05}$ & $.26_{\pm.08}$ & $.14_{\pm.05}$ & $.25_{\pm.08}$ \\
MLP & $\mathbf{.20}_{\pm.08}$ & $\mathbf{.35}_{\pm.12}$ & $\mathbf{.21}_{\pm.08}$ & $\mathbf{.35}_{\pm.12}$ \\
\bottomrule
\end{tabular}
\end{table}

\begin{table}[h]
\centering
\caption{\textbf{Evaluation of steering methods on SigLIP.} Extending Table 1, we present the same evaluation for SigLIP at output. In addition to $\ell_1$ distance and cosine similarity, the table adds the target logit difference $\Delta\mathrm{logit}$ and the off-target logit difference $\Delta\mathrm{logit}_{\mathrm{off}}$, rescaled so that $0$ corresponds to $x$ and $1$ to $x_c$. For all metrics, higher is better ($\uparrow$) with $\Delta\mathrm{logit}$ optimal at $1$. Values are the mean $\pm$ standard deviation over 22 concepts, with the best mean per column in \textbf{bold} and the second best \underline{underlined}. MD denotes the mean difference (DiffMean) computed in the primal or dual space, and $^*$ marks a tuned regularizer (Appendix~\ref{app:methods}).}
\label{tab:steering-output-siglip}
\begin{tabular}{lcccccccc}
   \toprule
     & \multicolumn{4}{c}{Chosen by COS} & \multicolumn{4}{c}{Chosen by MAE} \\
    \cmidrule(lr){2-5}\cmidrule(lr){6-9}
    Method & $\ell_1$ & cos & $\Delta\mathrm{logit}$ & $\Delta\mathrm{logit}_{\mathrm{off}}$ & $\ell_1$ & cos & $\Delta\mathrm{logit}$ & $\Delta\mathrm{logit}_{\mathrm{off}}$ \\
    \midrule
    AurA & $.09_{\pm.02}$ & $.16_{\pm.04}$ & $.45_{\pm.24}$ & $.13_{\pm.09}$ & $.09_{\pm.03}$ & $.15_{\pm.04}$ & $.43_{\pm.24}$ & $.13_{\pm.08}$ \\
    SVM & $.13_{\pm.07}$ & $.25_{\pm.11}$ & $.77_{\pm.45}$ & $.16_{\pm.12}$ & $.13_{\pm.07}$ & $.25_{\pm.11}$ & $.74_{\pm.43}$ & $.16_{\pm.12}$ \\
    LogReg & $.14_{\pm.07}$ & $.26_{\pm.11}$ & $.81_{\pm.47}$ & $.17_{\pm.13}$ & $.14_{\pm.07}$ & $.26_{\pm.11}$ & $.78_{\pm.45}$ & $.17_{\pm.12}$ \\
    Linear-AcT & $.17_{\pm.06}$ & $.29_{\pm.10}$ & $\mathbf{.99}_{\pm.50}$ & $.17_{\pm.10}$ & $.17_{\pm.06}$ & $.29_{\pm.10}$ & $\mathbf{.99}_{\pm.50}$ & $.17_{\pm.10}$ \\
    Linear-AcT$^*$ & $.19_{\pm.06}$ & $\underline{.34}_{\pm.09}$ & $.90_{\pm.44}$ & $.21_{\pm.11}$ & $\underline{.19}_{\pm.06}$ & $\underline{.34}_{\pm.09}$ & $.89_{\pm.43}$ & $.21_{\pm.11}$ \\
    LAT & $.18_{\pm.05}$ & $.33_{\pm.08}$ & $.91_{\pm.44}$ & $.20_{\pm.11}$ & $.18_{\pm.05}$ & $.33_{\pm.08}$ & $.87_{\pm.41}$ & $.20_{\pm.11}$ \\
    DiffMean & $.18_{\pm.05}$ & $.33_{\pm.08}$ & $.92_{\pm.44}$ & $.20_{\pm.10}$ & $.18_{\pm.05}$ & $.33_{\pm.08}$ & $.88_{\pm.42}$ & $.20_{\pm.10}$ \\
    Local DiffMean & $\underline{.22}_{\pm.06}$ & $\mathbf{.39}_{\pm.10}$ & $\underline{.94}_{\pm.45}$ & $\underline{.24}_{\pm.12}$ & $\mathbf{.23}_{\pm.06}$ & $\mathbf{.39}_{\pm.10}$ & $\underline{.92}_{\pm.44}$ & $\underline{.24}_{\pm.12}$ \\
    Dual steering (Primal MD) & $.14_{\pm.04}$ & $.27_{\pm.08}$ & $.25_{\pm.20}$ & $.08_{\pm.06}$ & $.14_{\pm.04}$ & $.27_{\pm.07}$ & $.23_{\pm.19}$ & $.08_{\pm.06}$ \\
    Dual steering$^*$ (Primal MD) & $.18_{\pm.05}$ & $.33_{\pm.08}$ & $.90_{\pm.42}$ & $.19_{\pm.11}$ & $.18_{\pm.05}$ & $.33_{\pm.08}$ & $.86_{\pm.38}$ & $.19_{\pm.11}$ \\
    Dual steering (Dual MD) & $.02_{\pm.02}$ & $.03_{\pm.04}$ & $.26_{\pm.20}$ & $.04_{\pm.10}$ & $.02_{\pm.02}$ & $.03_{\pm.04}$ & $.22_{\pm.20}$ & $.04_{\pm.10}$ \\
    Dual steering$^*$ (Dual MD) & $.03_{\pm.03}$ & $.06_{\pm.06}$ & $.41_{\pm.88}$ & $-.61_{\pm.91}$ & $.03_{\pm.03}$ & $.06_{\pm.06}$ & $.33_{\pm.87}$ & $-.64_{\pm.93}$ \\
    ODESteer & $.16_{\pm.05}$ & $.30_{\pm.08}$ & $.84_{\pm.40}$ & $.18_{\pm.13}$ & $.16_{\pm.05}$ & $.30_{\pm.08}$ & $.84_{\pm.40}$ & $.18_{\pm.13}$ \\
    MLP & $\mathbf{.23}_{\pm.07}$ & $\mathbf{.39}_{\pm.10}$ & $.83_{\pm.39}$ & $\mathbf{.25}_{\pm.12}$ & $\mathbf{.23}_{\pm.07}$ & $\mathbf{.39}_{\pm.10}$ & $.80_{\pm.38}$ & $\mathbf{.25}_{\pm.12}$ \\
    \bottomrule    
    \end{tabular}
\end{table}

\begin{table}[h]
\centering
\caption{\textbf{Evaluation of steering methods on SigLIP uncleaned representations.} We perform same evaluation as \Cref{tab:steering-output-siglip}, with the methods and metrics computed on the raw embeddings and logits, without the artifact cleaning from \Cref{eq:artifact_removal}. The best entry is \textbf{bold} and the second-best \underline{underlined}.}
\label{tab:steering-output-siglip-raw}
\begin{tabular}{lcccccccc}
\toprule
 & \multicolumn{4}{c}{Chosen by COS} & \multicolumn{4}{c}{Chosen by MAE} \\
\cmidrule(lr){2-5}\cmidrule(lr){6-9}
Method & $\ell_1$ & cos & $\Delta\mathrm{logit}$ & $\Delta\mathrm{logit}_{\mathrm{off}}$ & $\ell_1$ & cos & $\Delta\mathrm{logit}$ & $\Delta\mathrm{logit}_{\mathrm{off}}$ \\
\midrule
AurA & $.09_{\pm.02}$ & $.16_{\pm.04}$ & $.47_{\pm.24}$ & $.15_{\pm.08}$ & $.09_{\pm.02}$ & $.16_{\pm.04}$ & $.44_{\pm.23}$ & $.14_{\pm.07}$ \\
SVM & $.14_{\pm.06}$ & $.26_{\pm.10}$ & $.84_{\pm.47}$ & $.19_{\pm.11}$ & $.14_{\pm.06}$ & $.26_{\pm.10}$ & $.80_{\pm.44}$ & $.18_{\pm.11}$ \\
LogReg & $.15_{\pm.07}$ & $.27_{\pm.11}$ & $.84_{\pm.46}$ & $.19_{\pm.11}$ & $.15_{\pm.07}$ & $.27_{\pm.11}$ & $.81_{\pm.44}$ & $.19_{\pm.11}$ \\
Linear-ACT & $.17_{\pm.06}$ & $.30_{\pm.10}$ & $\mathbf{.98}_{\pm.52}$ & $.18_{\pm.11}$ & $.17_{\pm.06}$ & $.30_{\pm.10}$ & $\mathbf{.98}_{\pm.52}$ & $.18_{\pm.11}$ \\
Linear-ACT$^*$ & $\underline{.20}_{\pm.06}$ & $\underline{.35}_{\pm.09}$ & $.92_{\pm.44}$ & $\underline{.23}_{\pm.10}$ & $\underline{.20}_{\pm.06}$ & $\underline{.35}_{\pm.09}$ & $.90_{\pm.42}$ & $\underline{.23}_{\pm.10}$ \\
LAT & $.18_{\pm.05}$ & $.34_{\pm.08}$ & $.94_{\pm.42}$ & $.22_{\pm.11}$ & $.18_{\pm.05}$ & $.33_{\pm.08}$ & $.90_{\pm.41}$ & $.22_{\pm.11}$ \\
DiffMean & $.18_{\pm.05}$ & $.34_{\pm.08}$ & $.95_{\pm.43}$ & $.22_{\pm.10}$ & $.18_{\pm.05}$ & $.34_{\pm.08}$ & $.92_{\pm.42}$ & $.22_{\pm.10}$ \\
Local DiffMean & $\mathbf{.23}_{\pm.06}$ & $\mathbf{.40}_{\pm.09}$ & $\underline{.96}_{\pm.43}$ & $\mathbf{.26}_{\pm.11}$ & $\mathbf{.23}_{\pm.06}$ & $\mathbf{.40}_{\pm.09}$ & $\underline{.93}_{\pm.42}$ & $\mathbf{.26}_{\pm.11}$ \\
Dual steering (Primal MD) & $.14_{\pm.04}$ & $.28_{\pm.07}$ & $.27_{\pm.25}$ & $.09_{\pm.06}$ & $.15_{\pm.04}$ & $.28_{\pm.07}$ & $.26_{\pm.25}$ & $.09_{\pm.06}$ \\
Dual steering$^*$ (Primal MD) & $.18_{\pm.05}$ & $.34_{\pm.08}$ & $.94_{\pm.40}$ & $.22_{\pm.11}$ & $.18_{\pm.05}$ & $.33_{\pm.08}$ & $.91_{\pm.38}$ & $.22_{\pm.11}$ \\
Dual steering (Dual MD) & $.02_{\pm.02}$ & $.03_{\pm.04}$ & $.27_{\pm.20}$ & $.05_{\pm.11}$ & $.02_{\pm.02}$ & $.03_{\pm.04}$ & $.22_{\pm.20}$ & $.06_{\pm.10}$ \\
Dual steering$^*$ (Dual MD) & $.03_{\pm.03}$ & $.06_{\pm.06}$ & $.19_{\pm.94}$ & $-.66_{\pm.89}$ & $.03_{\pm.03}$ & $.06_{\pm.06}$ & $.12_{\pm.94}$ & $-.68_{\pm.91}$ \\
ODESteer & $.17_{\pm.05}$ & $.31_{\pm.07}$ & $.86_{\pm.42}$ & $.21_{\pm.12}$ & $.17_{\pm.05}$ & $.31_{\pm.07}$ & $.86_{\pm.42}$ & $.21_{\pm.12}$ \\
MLP & $\mathbf{.23}_{\pm.06}$ & $\mathbf{.40}_{\pm.10}$ & $.82_{\pm.41}$ & $\mathbf{.26}_{\pm.11}$ & $\mathbf{.23}_{\pm.06}$ & $\mathbf{.40}_{\pm.10}$ & $.80_{\pm.41}$ & $\mathbf{.26}_{\pm.11}$ \\
\bottomrule
\end{tabular}
\end{table}

\begin{table}[h]
\centering
\caption{\textbf{Evaluation of steering methods for CLIP.} We extend the comparison in \Cref{tab:steering-output-siglip}, using the output embeddings of CLIP. The best entry is \textbf{bold} and the second-best \underline{underlined}.}
\label{tab:steering-output-clip}
\begin{tabular}{lcccccccc}
    \toprule
     & \multicolumn{4}{c}{Chosen by COS} & \multicolumn{4}{c}{Chosen by MAE} \\
    \cmidrule(lr){2-5}\cmidrule(lr){6-9}
    Method & $\ell_1$ & cos & $\Delta\mathrm{logit}$ & $\Delta\mathrm{logit}_{\mathrm{off}}$ & $\ell_1$ & cos & $\Delta\mathrm{logit}$ & $\Delta\mathrm{logit}_{\mathrm{off}}$ \\
    \midrule
    AurA & $.08_{\pm.02}$ & $.15_{\pm.04}$ & $.58_{\pm.47}$ & $-.05_{\pm.21}$ & $.08_{\pm.02}$ & $.14_{\pm.04}$ & $.49_{\pm.39}$ & $.00_{\pm.12}$ \\
    SVM & $.13_{\pm.06}$ & $.23_{\pm.10}$ & $.84_{\pm.66}$ & $-.00_{\pm.22}$ & $.13_{\pm.06}$ & $.22_{\pm.10}$ & $.77_{\pm.58}$ & $.03_{\pm.17}$ \\
    LogReg & $.13_{\pm.06}$ & $.24_{\pm.11}$ & $.88_{\pm.67}$ & $.02_{\pm.22}$ & $.13_{\pm.06}$ & $.23_{\pm.11}$ & $.80_{\pm.60}$ & $.05_{\pm.16}$ \\
    Linear-AcT & $.16_{\pm.05}$ & $.28_{\pm.10}$ & $.96_{\pm.52}$ & $.14_{\pm.14}$ & $.16_{\pm.05}$ & $.28_{\pm.10}$ & $\mathbf{.96}_{\pm.52}$ & $.14_{\pm.14}$ \\
    Linear-AcT$^*$ & $.19_{\pm.05}$ & $.33_{\pm.09}$ & $.94_{\pm.50}$ & $\mathbf{.17}_{\pm.13}$ & $.19_{\pm.05}$ & $.33_{\pm.09}$ & $.89_{\pm.46}$ & $\underline{.18}_{\pm.13}$ \\
    LAT & $.17_{\pm.04}$ & $.31_{\pm.08}$ & $\underline{1.01}_{\pm.57}$ & $.10_{\pm.19}$ & $.17_{\pm.04}$ & $.31_{\pm.08}$ & $.92_{\pm.48}$ & $.14_{\pm.15}$ \\
    DiffMean & $.17_{\pm.04}$ & $.31_{\pm.08}$ & $1.03_{\pm.59}$ & $.10_{\pm.20}$ & $.17_{\pm.04}$ & $.31_{\pm.08}$ & $\underline{.94}_{\pm.51}$ & $.14_{\pm.15}$ \\
    Local DiffMean & $\underline{.22}_{\pm.06}$ & $\underline{.38}_{\pm.10}$ & $\mathbf{1.00}_{\pm.49}$ & $\underline{.16}_{\pm.17}$ & $\underline{.22}_{\pm.06}$ & $\underline{.38}_{\pm.09}$ & $.93_{\pm.43}$ & $\mathbf{.19}_{\pm.16}$ \\
    Dual steering (Primal MD) & $.13_{\pm.04}$ & $.25_{\pm.07}$ & $.16_{\pm.42}$ & $-.08_{\pm.18}$ & $.13_{\pm.04}$ & $.25_{\pm.07}$ & $.12_{\pm.33}$ & $-.03_{\pm.12}$ \\
    Dual steering$^*$ (Primal MD) & $.17_{\pm.04}$ & $.31_{\pm.08}$ & $.97_{\pm.61}$ & $.08_{\pm.20}$ & $.17_{\pm.04}$ & $.31_{\pm.08}$ & $.87_{\pm.52}$ & $.12_{\pm.14}$ \\
    Dual steering (Dual MD) & $.01_{\pm.01}$ & $.03_{\pm.02}$ & $.24_{\pm.22}$ & $.03_{\pm.09}$ & $.01_{\pm.01}$ & $.02_{\pm.02}$ & $.26_{\pm.24}$ & $.04_{\pm.09}$ \\
    Dual steering$^*$ (Dual MD) & $.03_{\pm.02}$ & $.05_{\pm.04}$ & $.72_{\pm.46}$ & $.05_{\pm.16}$ & $.03_{\pm.02}$ & $.05_{\pm.04}$ & $.67_{\pm.48}$ & $.07_{\pm.15}$ \\
    ODESteer & $.16_{\pm.04}$ & $.29_{\pm.07}$ & $.95_{\pm.63}$ & $.04_{\pm.21}$ & $.17_{\pm.04}$ & $.29_{\pm.07}$ & $\underline{.94}_{\pm.65}$ & $.03_{\pm.22}$ \\
    MLP & $\mathbf{.23}_{\pm.07}$ & $\mathbf{.39}_{\pm.10}$ & $.80_{\pm.33}$ & $\mathbf{.17}_{\pm.17}$ & $\mathbf{.23}_{\pm.07}$ & $\mathbf{.39}_{\pm.10}$ & $.76_{\pm.31}$ & $\underline{.18}_{\pm.17}$ \\
    \bottomrule
    \end{tabular}
\end{table}

\begin{table}[h]
\centering
\caption{\textbf{Evaluation of steering methods on CLIP uncleaned representations.} We perform same evaluation as \Cref{tab:steering-output-clip}, with the methods and metrics computed on the raw embeddings and logits, without the artifact cleaning from \Cref{eq:artifact_removal}. The best entry is \textbf{bold} and the second-best \underline{underlined}.}
\label{tab:steering-output-clip-raw}
\begin{tabular}{lcccccccc}
\toprule
 & \multicolumn{4}{c}{Chosen by COS} & \multicolumn{4}{c}{Chosen by MAE} \\
\cmidrule(lr){2-5}\cmidrule(lr){6-9}
Method & $\ell_1$ & cos & $\Delta\mathrm{logit}$ & $\Delta\mathrm{logit}_{\mathrm{off}}$ & $\ell_1$ & cos & $\Delta\mathrm{logit}$ & $\Delta\mathrm{logit}_{\mathrm{off}}$ \\
\midrule
AurA & $.08_{\pm.02}$ & $.15_{\pm.04}$ & $.59_{\pm.48}$ & $-.06_{\pm.22}$ & $.08_{\pm.02}$ & $.14_{\pm.04}$ & $.50_{\pm.39}$ & $-.01_{\pm.14}$ \\
SVM & $.12_{\pm.06}$ & $.22_{\pm.10}$ & $.88_{\pm.61}$ & $-.06_{\pm.26}$ & $.13_{\pm.06}$ & $.22_{\pm.10}$ & $.83_{\pm.55}$ & $-.02_{\pm.20}$ \\
LogReg & $.13_{\pm.06}$ & $.24_{\pm.10}$ & $.93_{\pm.62}$ & $-.05_{\pm.24}$ & $.13_{\pm.06}$ & $.24_{\pm.10}$ & $.88_{\pm.55}$ & $-.00_{\pm.18}$ \\
Linear-ACT & $.16_{\pm.05}$ & $.28_{\pm.10}$ & $.94_{\pm.44}$ & $\underline{.12}_{\pm.14}$ & $.16_{\pm.05}$ & $.28_{\pm.10}$ & $.94_{\pm.44}$ & $.12_{\pm.14}$ \\
Linear-ACT$^*$ & $.19_{\pm.05}$ & $.33_{\pm.09}$ & $.94_{\pm.41}$ & $\mathbf{.14}_{\pm.13}$ & $.19_{\pm.05}$ & $.33_{\pm.09}$ & $.90_{\pm.37}$ & $\mathbf{.16}_{\pm.13}$ \\
LAT & $.17_{\pm.04}$ & $.31_{\pm.08}$ & $1.04_{\pm.47}$ & $.06_{\pm.20}$ & $.17_{\pm.04}$ & $.31_{\pm.08}$ & $.96_{\pm.38}$ & $.10_{\pm.16}$ \\
DiffMean & $.17_{\pm.04}$ & $.31_{\pm.08}$ & $1.06_{\pm.51}$ & $.06_{\pm.20}$ & $.17_{\pm.04}$ & $.31_{\pm.08}$ & $\underline{.97}_{\pm.42}$ & $.11_{\pm.15}$ \\
Local DiffMean & $\underline{.22}_{\pm.06}$ & $\underline{.38}_{\pm.10}$ & $\mathbf{.99}_{\pm.45}$ & $\underline{.12}_{\pm.17}$ & $\underline{.22}_{\pm.06}$ & $\underline{.38}_{\pm.10}$ & $.93_{\pm.39}$ & $\underline{.15}_{\pm.16}$ \\
Dual steering (Primal MD) & $.13_{\pm.04}$ & $.26_{\pm.07}$ & $.18_{\pm.42}$ & $-.12_{\pm.16}$ & $.13_{\pm.04}$ & $.25_{\pm.07}$ & $.14_{\pm.34}$ & $-.07_{\pm.11}$ \\
Dual steering$^*$ (Primal MD) & $.17_{\pm.04}$ & $.31_{\pm.08}$ & $\mathbf{.99}_{\pm.57}$ & $.03_{\pm.20}$ & $.17_{\pm.04}$ & $.31_{\pm.08}$ & $.91_{\pm.46}$ & $.08_{\pm.14}$ \\
Dual steering (Dual MD) & $.01_{\pm.01}$ & $.03_{\pm.02}$ & $.28_{\pm.18}$ & $.03_{\pm.09}$ & $.01_{\pm.01}$ & $.02_{\pm.02}$ & $.29_{\pm.18}$ & $.04_{\pm.09}$ \\
Dual steering$^*$ (Dual MD) & $.03_{\pm.02}$ & $.05_{\pm.04}$ & $.76_{\pm.39}$ & $.05_{\pm.16}$ & $.03_{\pm.02}$ & $.05_{\pm.04}$ & $.69_{\pm.41}$ & $.06_{\pm.15}$ \\
ODESteer & $.16_{\pm.04}$ & $.29_{\pm.07}$ & $\underline{.98}_{\pm.56}$ & $-.00_{\pm.20}$ & $.17_{\pm.04}$ & $.29_{\pm.07}$ & $\mathbf{.99}_{\pm.57}$ & $-.01_{\pm.22}$ \\
MLP & $\mathbf{.23}_{\pm.07}$ & $\mathbf{.39}_{\pm.10}$ & $.82_{\pm.32}$ & $\mathbf{.14}_{\pm.17}$ & $\mathbf{.23}_{\pm.07}$ & $\mathbf{.39}_{\pm.10}$ & $.78_{\pm.30}$ & $\underline{.15}_{\pm.16}$ \\
\bottomrule
\end{tabular}
\end{table}

\clearpage
\subsection{Steering at Intermediate Layers}
\label{app:steering_lower}

\begin{figure}[h]
  \centering
  \includegraphics[width=0.92\linewidth]{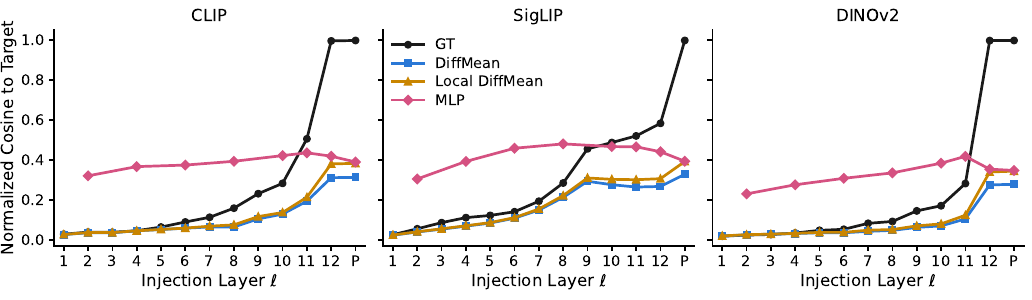}
  \caption{\textbf{Steering at intermediate layers across vision models.} We extend Figure 6 to all three vision models at every layer (CLIP, SigLIP, DINOv2), reporting the cosine similarity between the steered representation propagated to the output and the target $x_c$, rescaled so that $0$ corresponds to the original $x$ and $1$ to $x_c$. The ranking persists across models: Local DiffMean outperforms DiffMean, the MLP beats GT steering at intermediate layers, and Local DiffMean matches the MLP at the output.}
  \label{fig:steering_deep_all}
\end{figure}

In \Cref{fig:steering_deep_all}, we extend the normalized cosine-similarity evaluation of Figure 6 from CLIP to SigLIP and DINOv2. All three models show similar behavior, and only SigLIP follows slightly different trends, since steering there acts on every token rather than the CLS token alone. SigLIP also stands out in better middle-layer steering compared to the CLS-based models, yet the ranking of methods at each layer is unchanged: the MLP outperforms even GT steering, except at the output, where GT scores highest by construction, and Local DiffMean consistently beats DiffMean and matches the MLP at the output.

\begin{figure}[h]
  \centering
  \begin{subfigure}{0.49\textwidth}
    \centering
    \includegraphics[width=\linewidth]{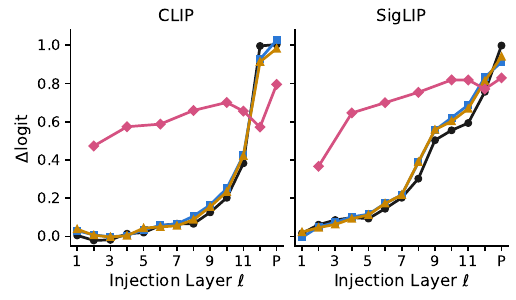}
    \caption{Logit difference ($\Delta\mathrm{logit}$)}
  \end{subfigure}%
  \hfill
  \begin{subfigure}{0.49\textwidth}
    \centering
    \includegraphics[width=\linewidth]{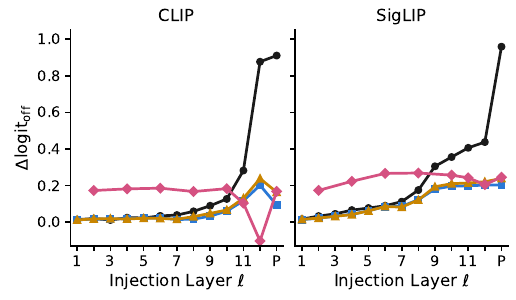}
    \caption{Off-logit difference ($\Delta\mathrm{logit}_{\mathrm{off}}$)}
  \end{subfigure}%
  \caption{\textbf{Logit difference at intermediate layers.} We extend \Cref{fig:steering_deep,fig:steering_deep_all} with zero-shot classification over all $22$ concepts on CLIP and SigLIP, and compute the logit difference between the steered and target representations. The trends for GT, Local DiffMean, and DiffMean are consistent with the cosine evaluation. The MLP is again the strongest method at early and middle layers, but it drops at the last layers and falls behind Local DiffMean on $\Delta\mathrm{logit}$ at the output despite its best cosine scores, a gap we attribute to its objective, which matches the target representation rather than the logits.}
  \label{fig:steering_deep_logit}
\end{figure}

In \Cref{fig:steering_deep_logit}, we report the logit metrics of \Cref{tab:steering-output-siglip,tab:steering-output-clip} (see Appendix~\ref{app:definitions}) and show that both the target and off-target differences closely track the cosine-similarity trends of \Cref{fig:steering_deep_all}, with a slightly different shape: the MLP is the best method (except in the final two layers on both models), and Local DiffMean ranks second (excluding GT steering), matching or exceeding the MLP at the output. The most striking result is the MLP's drop at the final layers, most pronounced on CLIP, which we attribute to its optimization target, since a small change in representation space can still substantially shift the output distribution. We therefore recommend the MLP as the preferred steering method at intermediate layers, provided its objective aligns with the target metric. In an LLM setting, for example, this means optimizing the KL divergence of the output distribution rather than a representation-matching loss.

\clearpage
\subsection{Steering and Out-of-Distribution Representations}
\label{app:ood}

\begin{figure}[h]
  \centering
  \includegraphics[width=0.92\linewidth]{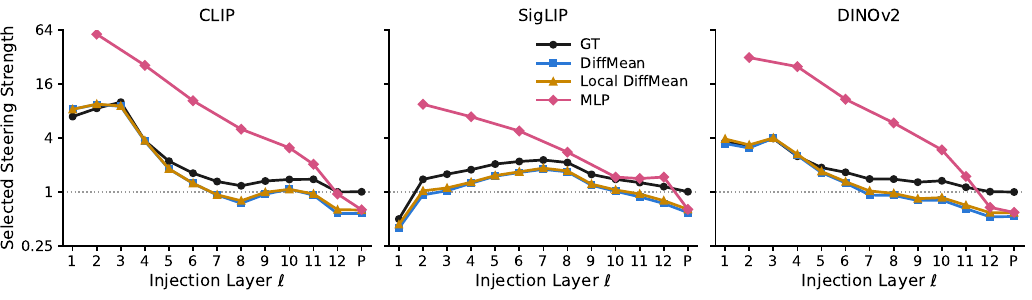}
   \caption{\textbf{Chosen steering strength $\lambda$ per layer.} We supplement Figure 6 with the steering strength $\lambda$ that yields the best cosine similarity to the target $x_c$, for each model. We apply the steering with $\lambda$ multiplied by the per-concept mean magnitude difference $\bar{\delta}_c$, so that strengths are comparable across concepts and $1$ corresponds to the per-concept mean GT strength. DiffMean, Local DiffMean, and GT choose similar strengths, significantly above $1$ in the first layers and often below $1$ at the output. The MLP is the exception, choosing a significantly larger strength in the lower layers, overshooting by up to $64\times$ on CLIP and $32\times$ on DINOv2.}
  \label{fig:choosen_lambda}
\end{figure}

In this section, we evaluate whether the methods from Section 6 push the representation out of distribution (OOD). In \Cref{fig:choosen_lambda}, we report the steering strength $\lambda$ chosen to match the target in cosine similarity. In the first layers, $\lambda$ is significantly higher than the usual discrepancy between the target representations $a_\ell(x)$ and $a_\ell(x_c)$, reaching up to $64\times$ for the MLP and $8$--$12\times$ for the other methods. As layers go deeper, $\lambda$ steadily decreases, and at the output layer, methods even underestimate the ground-truth distance. The MLP stands out because its chosen $\lambda$ is significantly larger than the other steering magnitudes, indicating that the gradient-trained MLP finds better steering vectors precisely by moving the representation further.

We further confirm the OOD behavior of the MLP using KNN~\citep{sun2022out,fel2026into}, tracking the distance from the steered $\hat{a}_\ell(x)$ to the nearest training embedding after unit normalization (Appendix~\ref{app:definitions}). Since the representations are normalized, this captures direction, whereas \Cref{fig:choosen_lambda} captures magnitude. We observe the same pattern: representations are OOD in the first layers but shift toward the in-distribution in the middle layers. The MLP is again the outlier, showing significantly greater distance to the unsteered representation, with the distance decreasing only toward the end. In \Cref{tab:mlp_alignment} we compare each method's steering direction to the GT move $v_\ell$, where the MLP's $u_\ell$ is nearly orthogonal, and only near the output layer does it align as closely as the Local DiffMean vector, which tracks the GT direction better than DiffMean across all layers.

The MLP's steering strength, combined with a vector misaligned with the GT direction $v_\ell$, pushes the steered representation into the out-of-distribution region. This large displacement lets the steered representation ``survive'' the self-repair effect that undoes GT steering (\Cref{fig:proj,fig:proj_app}).

\begin{figure}[h]
  \centering
  \includegraphics[width=0.92\linewidth]{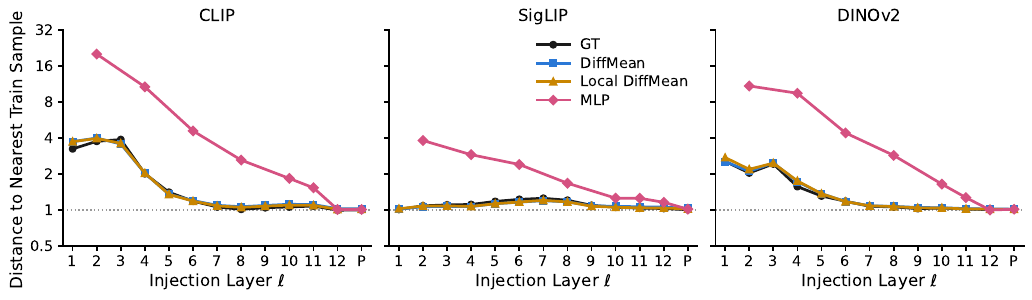}
  \caption{\textbf{Out-of-distribution directions via nearest neighbors.} At each layer and concept, we compare the steered representation $\hat{a}_\ell(x)$ against the unsteered $a_\ell(x)$ and the GT target $\tilde{a}_\ell(x_c)$. We measure OOD-ness with KNN~\citep{sun2022out,fel2026into} on normalized embeddings ($K=1$), with the nearest neighbor drawn from the cleaned training set. We divide the KNN distance by that of the unsteered $a_\ell(x)$, so that $1$ means the steered representation is as in-distribution as $a_\ell(x)$. As in the steering-strength comparison, the MLP's embeddings are significantly more OOD, with the distance decreasing only toward the output.}
  \label{fig:ood}
\end{figure}

\begin{table}[h]
    \centering
    \caption{\textbf{Alignment of steering directions with the GT direction $v_\ell$ across layers.} At each layer, we compute the cosine similarity between a method's steering direction $u_\ell$ and the GT one $v_\ell$. Local DM abbreviates Local DiffMean, and the MLP is fit only at every other layer and output due to computational cost. We report the mean $\pm$ std over $22$ concepts, with the best mean per row and model in \textbf{bold}.}
    \label{tab:mlp_alignment}
    \begin{tabular}{lccccccccc}
    \toprule
     & \multicolumn{3}{c}{SigLIP} & \multicolumn{3}{c}{CLIP} & \multicolumn{3}{c}{DINOv2} \\
    \cmidrule(lr){2-4}\cmidrule(lr){5-7}\cmidrule(lr){8-10}
    $\ell$ & DiffMean & Local DM & MLP & DiffMean & Local DM & MLP & DiffMean & Local DM & MLP \\
    \midrule
    1 & $\mathbf{.62}_{\pm.15}$ & $.56_{\pm.19}$ & -- & $\mathbf{.44}_{\pm.18}$ & $\mathbf{.44}_{\pm.18}$ & -- & $.50_{\pm.18}$ & $\mathbf{.52}_{\pm.19}$ & -- \\
    2 & $\mathbf{.62}_{\pm.14}$ & $.60_{\pm.14}$ & $.03_{\pm.04}$ & $.45_{\pm.15}$ & $\mathbf{.46}_{\pm.15}$ & $.02_{\pm.02}$ & $\mathbf{.54}_{\pm.16}$ & $.52_{\pm.18}$ & $.01_{\pm.02}$ \\
    3 & $\mathbf{.63}_{\pm.12}$ & $\mathbf{.63}_{\pm.14}$ & -- & $.58_{\pm.14}$ & $\mathbf{.59}_{\pm.14}$ & -- & $\mathbf{.57}_{\pm.16}$ & $.56_{\pm.17}$ & -- \\
    4 & $.63_{\pm.11}$ & $\mathbf{.64}_{\pm.11}$ & $.05_{\pm.05}$ & $.54_{\pm.13}$ & $\mathbf{.55}_{\pm.13}$ & $.02_{\pm.03}$ & $\mathbf{.56}_{\pm.12}$ & $.53_{\pm.15}$ & $.03_{\pm.04}$ \\
    5 & $.62_{\pm.09}$ & $\mathbf{.64}_{\pm.10}$ & -- & $.50_{\pm.11}$ & $\mathbf{.51}_{\pm.12}$ & -- & $.50_{\pm.10}$ & $\mathbf{.51}_{\pm.12}$ & -- \\
    6 & $.59_{\pm.08}$ & $\mathbf{.60}_{\pm.09}$ & $.11_{\pm.04}$ & $.45_{\pm.10}$ & $\mathbf{.47}_{\pm.10}$ & $.05_{\pm.04}$ & $.50_{\pm.09}$ & $\mathbf{.52}_{\pm.10}$ & $.03_{\pm.03}$ \\
    7 & $.61_{\pm.08}$ & $\mathbf{.63}_{\pm.09}$ & -- & $.45_{\pm.10}$ & $\mathbf{.47}_{\pm.11}$ & -- & $.50_{\pm.07}$ & $\mathbf{.53}_{\pm.07}$ & -- \\
    8 & $.62_{\pm.08}$ & $\mathbf{.65}_{\pm.09}$ & $.21_{\pm.06}$ & $.41_{\pm.10}$ & $\mathbf{.47}_{\pm.09}$ & $.07_{\pm.05}$ & $.50_{\pm.08}$ & $\mathbf{.53}_{\pm.08}$ & $.06_{\pm.06}$ \\
    9 & $.67_{\pm.07}$ & $\mathbf{.70}_{\pm.07}$ & -- & $.47_{\pm.09}$ & $\mathbf{.53}_{\pm.09}$ & -- & $.48_{\pm.07}$ & $\mathbf{.52}_{\pm.09}$ & -- \\
    10 & $.66_{\pm.08}$ & $\mathbf{.71}_{\pm.09}$ & $.37_{\pm.09}$ & $.48_{\pm.08}$ & $\mathbf{.51}_{\pm.08}$ & $.17_{\pm.07}$ & $.47_{\pm.06}$ & $\mathbf{.52}_{\pm.07}$ & $.13_{\pm.07}$ \\
    11 & $.61_{\pm.08}$ & $\mathbf{.68}_{\pm.09}$ & $.36_{\pm.10}$ & $.47_{\pm.07}$ & $\mathbf{.52}_{\pm.07}$ & $.23_{\pm.06}$ & $.57_{\pm.06}$ & $\mathbf{.62}_{\pm.05}$ & $.29_{\pm.07}$ \\
    12 & $.57_{\pm.08}$ & $\mathbf{.64}_{\pm.09}$ & $.30_{\pm.09}$ & $.52_{\pm.07}$ & $\mathbf{.59}_{\pm.07}$ & $.39_{\pm.09}$ & $.49_{\pm.10}$ & $\mathbf{.56}_{\pm.10}$ & $.50_{\pm.12}$ \\
    P & $.55_{\pm.07}$ & $\mathbf{.61}_{\pm.08}$ & $\mathbf{.61}_{\pm.08}$ & $.53_{\pm.07}$ & $.60_{\pm.08}$ & $\mathbf{.61}_{\pm.08}$ & $.50_{\pm.09}$ & $.56_{\pm.10}$ & $\mathbf{.57}_{\pm.11}$ \\
    \bottomrule
    \end{tabular}
\end{table}

\subsection{Deeper Analysis of Hydra Effect}
\label{app:hydra}

\begin{figure}[h]
  \centering
  \includegraphics[width=0.94\linewidth]{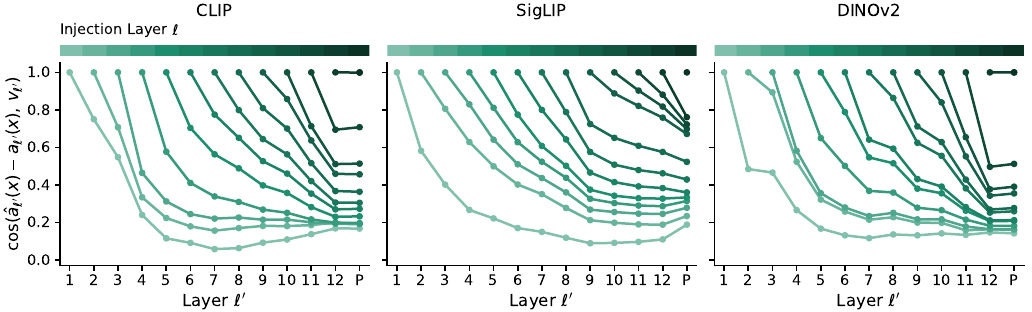}
  \caption{\textbf{Comparison between foundation models on the Hydra effect.} We extend Figure 7 to all vision models. The self-repair effect is consistent across models.}
  \label{fig:proj_app}
\end{figure}

\begin{figure}[h]
  \centering
  \includegraphics[width=0.94\linewidth]{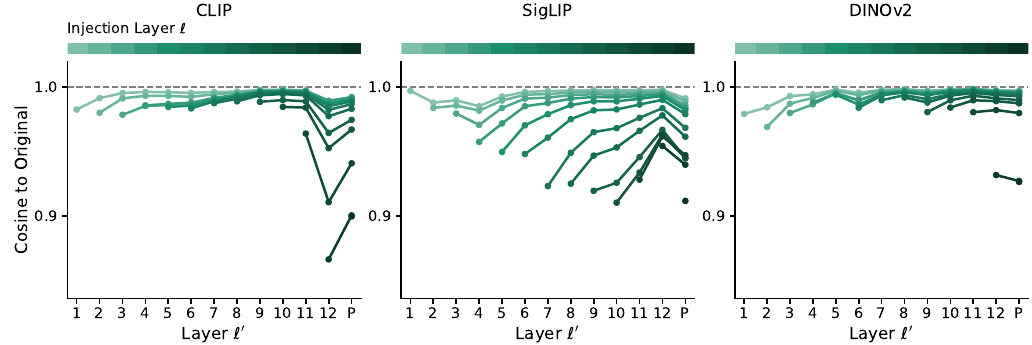}
   \caption{\textbf{Self-repair via direction alignment.} We measure how far the Hydra effect reverses the steering, pulling the representation toward the original $a_{\ell'}(x)$. As in \Cref{fig:proj_app}, we track the alignment between the steered and unsteered representations' directions, $\cos(\hat{a}_{\ell'}(x),a_{\ell'}(x))$, at each later layer and across models. Although the representation reverts to a direction almost identical to the original, a trace of the steering remains.}
  \label{fig:start}
\end{figure}

\begin{figure}[h]
  \centering
  \includegraphics[width=0.94\linewidth]{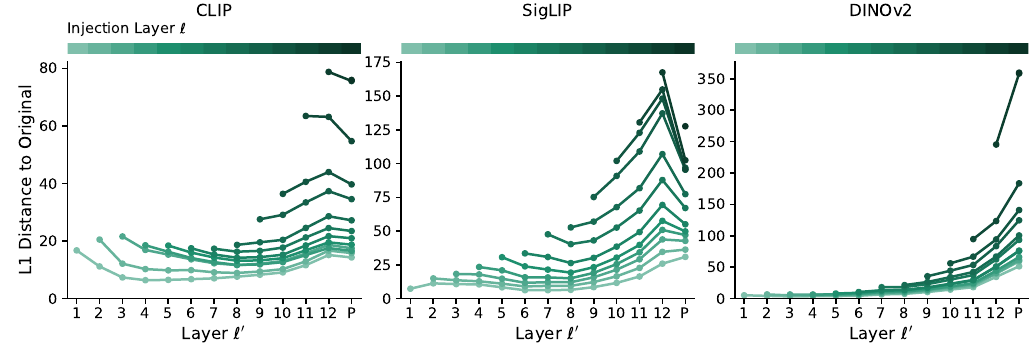}
  \caption{\textbf{Self-repair via $L_1$ distance.} We supplement \Cref{fig:start} with the $L_1$ distance to the original representation. Unlike the cosine analysis, this metric reveals a more persistent trace of the steering that self-repair does not fully undo.}
  \label{fig:l1}
\end{figure}

In this section, we extend the analysis of the Hydra phenomenon~\citep{mcgrath2023hydra,rushing2024explorations}, also known as self-repair, from Section 6.3. Unlike the steering evaluations in Appendix~\ref{app:steering_lower} and Appendix~\ref{app:ood}, which report performance even when the best $\lambda$ is $0$ (no steering), we exclude such pairs from the analysis in \Cref{fig:proj,fig:proj_app}. \Cref{tab:injection_layers} lists the per-layer counts for GT steering and the totals for every method. In \Cref{fig:proj_app}, we show that the effect behaves similarly across all the backbones, with alignment to the GT direction $v_\ell$ decreasing in later layers. In \Cref{fig:start} and \Cref{fig:l1}, we check whether the phenomenon can be truly named self-\emph{repair}. Although the steered representation's direction ends up almost identical to the original's, the $L_1$ distance between the two remains large. We hypothesize that, having been pushed off its usual trajectory, the representation is redirected onto the path leading to the original final representation, rather than restored to its starting point.

\begin{table}[h]
  \centering
  \small
  \caption{\textbf{Evaluation pairs with selected steering strength $\lambda=0$.} Per layer and backbone, we report how many pairs have $\lambda=0$ as the best strength for GT steering, chosen by COS, as a count and a percentage of all pairs. The bottom block gives the totals per steering method over all layers. The MLP's smaller denominator reflects that it is evaluated only at the eight sites where it is fit.}
  \label{tab:injection_layers}
  \begin{tabular}{lccc}
    \toprule
    Layer $\ell$ & CLIP & SigLIP & DINOv2 \\
    \midrule
    1   & 309 (28.3\%)   & 449 (41.1\%)  & 495 (45.3\%)  \\
    2   & 285 (26.1\%)   & 213 (19.5\%)  & 434 (39.7\%) \\
    3   & 295 (27.0\%)   & 118 (10.8\%)  & 400 (36.6\%)  \\
    4   & 228 (20.9\%)   & 73 (6.7\%)    & 294 (26.9\%) \\
    5   & 154 (14.1\%)   & 60 (5.5\%)    & 224 (20.5\%)  \\
    6   & 89 (8.2\%)     & 38 (3.5\%)    & 161 (14.7\%) \\
    7   & 59 (5.4\%)     & 16 (1.5\%)    & 54 (4.9\%)   \\
    8   & 19 (1.7\%)     & 7 (0.6\%)     & 46 (4.2\%) \\
    9   & 3 (0.3\%)      & 0 (0.0\%)     & 14 (1.3\%) \\
    10  & 0 (0.0\%)      & 0 (0.0\%)     & 3 (0.3\%)  \\
    11  & 0 (0.0\%)      & 0 (0.0\%)     & 3 (0.3\%) \\
    12  & 0 (0.0\%)      & 1 (0.1\%)     & 0 (0.0\%)  \\
    P   & 0 (0.0\%)      & 0 (0.0\%)     & 0 (0.0\%)  \\
    \midrule
    GT             & 1,441 (10.2\%)  & 975 (6.9\%)   & 2,128 (15.0\%) \\
    DiffMean       & 2,103 (14.8\%)  & 1,500 (10.6\%) & 2,628 (18.5\%) \\
    Local DiffMean & 2,062 (14.5\%)  & 1,482 (10.4\%) & 2,549 (18.0\%) \\
    MLP            & 81 (0.9\%)      & 31 (0.4\%)    & 100 (1.1\%)  \\
    \bottomrule
  \end{tabular}
\end{table}

\clearpage
\subsection{Per-Concept Steering at the Output Layer}
\label{app:steering-output-per}

We break down the output-layer comparison of \Cref{tab:steering-output-dinov2,tab:steering-output-siglip,tab:steering-output-clip} per concept, with one table per backbone, $\lambda$-selection criterion, and metric. For SigLIP, the tables with $\lambda$ chosen by COS are \Cref{tab:per-concept-siglip-cos-l1,tab:per-concept-siglip-cos-cos,tab:per-concept-siglip-cos-logit,tab:per-concept-siglip-cos-logit-off}, and those chosen by MAE are \Cref{tab:per-concept-siglip-mae-l1,tab:per-concept-siglip-mae-cos,tab:per-concept-siglip-mae-logit,tab:per-concept-siglip-mae-logit-off}. The corresponding CLIP tables are \Cref{tab:per-concept-clip-cos-l1,tab:per-concept-clip-cos-cos,tab:per-concept-clip-cos-logit,tab:per-concept-clip-cos-logit-off} and \Cref{tab:per-concept-clip-mae-l1,tab:per-concept-clip-mae-cos,tab:per-concept-clip-mae-logit,tab:per-concept-clip-mae-logit-off}, and the DINOv2 \Cref{tab:per-concept-dinov2-cos-l1,tab:per-concept-dinov2-cos-cos,tab:per-concept-dinov2-mae-l1,tab:per-concept-dinov2-mae-cos}.

The per-concept results confirm the aggregate ranking. On the $\ell_1$ and cosine scores, Local DiffMean and the MLP are the best or second-best for every concept and backbone. For the target logit difference, no method consistently wins, with Linear-AcT, LAT, DiffMean, and Local DiffMean all close to $1$.

\begin{table}[!ht]
\centering
\footnotesize
\caption{\textbf{Per-concept $\ell_1$ ($\uparrow$) evaluation of steering methods for SigLIP.} We extend the comparison from \Cref{tab:steering-output-siglip} to the output embeddings of SigLIP with $\lambda$ chosen by COS. The best mean per row is \textbf{bold} and the second best \underline{underlined}.}
\label{tab:per-concept-siglip-cos-l1}
\begin{tabular}{lcccccccccccccc}
\toprule
Concept & \rotatebox{90}{AurA} & \rotatebox{90}{SVM} & \rotatebox{90}{LogReg} & \rotatebox{90}{Linear-AcT} & \rotatebox{90}{Linear-AcT$^*$} & \rotatebox{90}{LAT} & \rotatebox{90}{DiffMean} & \rotatebox{90}{Local DiffMean} & \rotatebox{90}{Dual (Primal MD)} & \rotatebox{90}{Dual$^*$ (Primal MD)} & \rotatebox{90}{Dual (Dual MD)} & \rotatebox{90}{Dual$^*$ (Dual MD)} & \rotatebox{90}{ODESteer} & \rotatebox{90}{MLP} \\
\midrule
Attractive & $.11$ & $.06$ & $.05$ & $.24$ & $.26$ & $.23$ & $.23$ & $\underline{.27}$ & $.21$ & $.23$ & $.00$ & $.00$ & $.21$ & $\mathbf{.28}$ \\
Bald & $.13$ & $.26$ & $.26$ & $.22$ & $.27$ & $.26$ & $.26$ & $\underline{.32}$ & $.16$ & $.26$ & $.03$ & $.05$ & $.24$ & $\mathbf{.33}$ \\
Bangs & $.07$ & $.08$ & $.06$ & $.12$ & $\underline{.15}$ & $\underline{.15}$ & $\underline{.15}$ & $\mathbf{.19}$ & $.11$ & $\underline{.15}$ & $.00$ & $.03$ & $.13$ & $\mathbf{.19}$ \\
Black Hair & $.07$ & $.06$ & $.08$ & $.15$ & $\underline{.18}$ & $.17$ & $.17$ & $\mathbf{.20}$ & $.12$ & $.16$ & $.02$ & $.06$ & $.15$ & $\mathbf{.20}$ \\
Blond Hair & $.12$ & $.24$ & $.24$ & $.24$ & $.25$ & $.24$ & $.24$ & $\underline{.27}$ & $.12$ & $.24$ & $.06$ & $.14$ & $.22$ & $\mathbf{.28}$ \\
Blurry & $.05$ & $.08$ & $.05$ & $.07$ & $.09$ & $.10$ & $\underline{.11}$ & $\mathbf{.12}$ & $.10$ & $.10$ & $.00$ & $.00$ & $.09$ & $\mathbf{.12}$ \\
Brown Hair & $.11$ & $.21$ & $.22$ & $.23$ & $.25$ & $.22$ & $.22$ & $\underline{.27}$ & $.14$ & $.22$ & $.06$ & $.10$ & $.21$ & $\mathbf{.28}$ \\
\bottomrule
\end{tabular}
\end{table}

\begin{table}[!ht]
\centering
\footnotesize
\caption{\textbf{Per-concept cosine ($\uparrow$) evaluation of steering methods for SigLIP with $\lambda$ chosen by COS.}}
\label{tab:per-concept-siglip-cos-cos}
\begin{tabular}{lcccccccccccccc}
\toprule
Concept & \rotatebox{90}{AurA} & \rotatebox{90}{SVM} & \rotatebox{90}{LogReg} & \rotatebox{90}{Linear-AcT} & \rotatebox{90}{Linear-AcT$^*$} & \rotatebox{90}{LAT} & \rotatebox{90}{DiffMean} & \rotatebox{90}{Local DiffMean} & \rotatebox{90}{Dual (Primal MD)} & \rotatebox{90}{Dual$^*$ (Primal MD)} & \rotatebox{90}{Dual (Dual MD)} & \rotatebox{90}{Dual$^*$ (Dual MD)} & \rotatebox{90}{ODESteer} & \rotatebox{90}{MLP} \\
\midrule
Attractive & $.21$ & $.13$ & $.11$ & $.41$ & $\underline{.45}$ & $.42$ & $.42$ & $\mathbf{.47}$ & $.41$ & $.43$ & $.01$ & $.01$ & $.39$ & $\mathbf{.47}$ \\
Bald & $.23$ & $.43$ & $.45$ & $.36$ & $.45$ & $.44$ & $.44$ & $\underline{.52}$ & $.29$ & $.44$ & $.06$ & $.10$ & $.41$ & $\mathbf{.53}$ \\
Bangs & $.13$ & $.15$ & $.11$ & $.21$ & $.26$ & $.26$ & $.26$ & $\mathbf{.33}$ & $.21$ & $\underline{.27}$ & $.01$ & $.05$ & $.24$ & $\mathbf{.33}$ \\
Black Hair & $.13$ & $.12$ & $.15$ & $.26$ & $\underline{.31}$ & $.30$ & $.30$ & $\mathbf{.35}$ & $.22$ & $.30$ & $.04$ & $.11$ & $.28$ & $\mathbf{.35}$ \\
Blond Hair & $.21$ & $.42$ & $.42$ & $.41$ & $.44$ & $.43$ & $.43$ & $\underline{.46}$ & $.22$ & $.43$ & $.12$ & $.26$ & $.39$ & $\mathbf{.47}$ \\
Blurry & $.08$ & $.16$ & $.12$ & $.15$ & $.18$ & $\underline{.20}$ & $\underline{.20}$ & $\mathbf{.22}$ & $.19$ & $\underline{.20}$ & $.01$ & $.00$ & $.19$ & $\mathbf{.22}$ \\
Brown Hair & $.20$ & $.38$ & $.39$ & $.40$ & $.43$ & $.41$ & $.41$ & $\underline{.47}$ & $.28$ & $.40$ & $.12$ & $.19$ & $.37$ & $\mathbf{.48}$ \\
\bottomrule
\end{tabular}
\end{table}

\begin{table}[!ht]
\centering
\footnotesize
\caption{\textbf{Per-concept target logit difference $\Delta\mathrm{logit}$ ($\uparrow$) evaluation of steering methods for SigLIP with $\lambda$ chosen by COS.}}
\label{tab:per-concept-siglip-cos-logit}
\begin{tabular}{lcccccccccccccc}
\toprule
Concept & \rotatebox{90}{AurA} & \rotatebox{90}{SVM} & \rotatebox{90}{LogReg} & \rotatebox{90}{Linear-AcT} & \rotatebox{90}{Linear-AcT$^*$} & \rotatebox{90}{LAT} & \rotatebox{90}{DiffMean} & \rotatebox{90}{Local DiffMean} & \rotatebox{90}{Dual (Primal MD)} & \rotatebox{90}{Dual$^*$ (Primal MD)} & \rotatebox{90}{Dual (Dual MD)} & \rotatebox{90}{Dual$^*$ (Dual MD)} & \rotatebox{90}{ODESteer} & \rotatebox{90}{MLP} \\
\midrule
Attractive & $.07$ & $.03$ & $.02$ & $.02$ & $.03$ & $.07$ & $.07$ & $.10$ & $.04$ & $\underline{.20}$ & $.07$ & $\mathbf{.53}$ & $.07$ & $-.02$ \\
Bald & $.59$ & $\underline{.98}$ & $1.03$ & $1.23$ & $\underline{1.02}$ & $1.05$ & $1.04$ & $1.09$ & $.11$ & $\mathbf{.99}$ & $.46$ & $.89$ & $.97$ & $.95$ \\
Bangs & $.57$ & $\mathbf{.98}$ & $.71$ & $1.42$ & $1.41$ & $1.43$ & $1.47$ & $1.53$ & $.22$ & $1.46$ & $.34$ & $1.98$ & $\underline{1.20}$ & $1.23$ \\
Black Hair & $.46$ & $.42$ & $.57$ & $1.28$ & $.96$ & $.97$ & $.97$ & $\underline{.98}$ & $.18$ & $\mathbf{.99}$ & $.30$ & $.74$ & $.84$ & $\mathbf{.99}$ \\
Blond Hair & $.49$ & $1.13$ & $1.07$ & $1.10$ & $\underline{1.04}$ & $\mathbf{1.03}$ & $1.05$ & $1.06$ & $.05$ & $1.05$ & $.33$ & $.80$ & $.88$ & $\mathbf{.97}$ \\
Blurry & $.87$ & $.65$ & $.33$ & $1.20$ & $\mathbf{.96}$ & $1.12$ & $\underline{1.06}$ & $1.25$ & $.26$ & $.81$ & $.42$ & $.33$ & $.85$ & $\mathbf{.96}$ \\
Brown Hair & $.30$ & $\mathbf{.63}$ & $.59$ & $.45$ & $.51$ & $.57$ & $.57$ & $.61$ & $.05$ & $\underline{.62}$ & $.09$ & $-1.41$ & $.54$ & $.56$ \\
\bottomrule
\end{tabular}
\end{table}

\begin{table}[!ht]
\centering
\footnotesize
\caption{\textbf{Per-concept off-target logit difference $\Delta\mathrm{logit}_{\mathrm{off}}$ ($\uparrow$) evaluation of steering methods for SigLIP with $\lambda$ chosen by COS.}}
\label{tab:per-concept-siglip-cos-logit-off}
\begin{tabular}{lcccccccccccccc}
\toprule
Concept & \rotatebox{90}{AurA} & \rotatebox{90}{SVM} & \rotatebox{90}{LogReg} & \rotatebox{90}{Linear-AcT} & \rotatebox{90}{Linear-AcT$^*$} & \rotatebox{90}{LAT} & \rotatebox{90}{DiffMean} & \rotatebox{90}{Local DiffMean} & \rotatebox{90}{Dual (Primal MD)} & \rotatebox{90}{Dual$^*$ (Primal MD)} & \rotatebox{90}{Dual (Dual MD)} & \rotatebox{90}{Dual$^*$ (Dual MD)} & \rotatebox{90}{ODESteer} & \rotatebox{90}{MLP} \\
\midrule
Attractive & $.02$ & $.10$ & $.08$ & $.20$ & $.24$ & $.19$ & $.20$ & $\underline{.26}$ & $.11$ & $.23$ & $.06$ & $.07$ & $.15$ & $\mathbf{.28}$ \\
Bald & $.23$ & $.28$ & $.30$ & $.25$ & $.31$ & $.30$ & $.30$ & $\mathbf{.36}$ & $.02$ & $.22$ & $-.00$ & $-.75$ & $.30$ & $\underline{.35}$ \\
Bangs & $-.06$ & $\underline{.05}$ & $.02$ & $-.01$ & $.01$ & $-.01$ & $.01$ & $\underline{.05}$ & $.04$ & $-.10$ & $-.05$ & $-1.75$ & $-.16$ & $\mathbf{.06}$ \\
Black Hair & $.10$ & $.08$ & $.10$ & $.10$ & $\underline{.13}$ & $\underline{.13}$ & $\underline{.13}$ & $\mathbf{.14}$ & $.06$ & $\underline{.13}$ & $-.02$ & $-.21$ & $.10$ & $.11$ \\
Blond Hair & $.28$ & $.35$ & $.34$ & $.32$ & $.34$ & $.34$ & $.33$ & $\underline{.36}$ & $.15$ & $.33$ & $.12$ & $-.09$ & $.30$ & $\mathbf{.37}$ \\
Blurry & $-.02$ & $.02$ & $-.08$ & $-.00$ & $.06$ & $.07$ & $.07$ & $\underline{.09}$ & $-.03$ & $.06$ & $.01$ & $-.08$ & $\underline{.09}$ & $\mathbf{.13}$ \\
Brown Hair & $.27$ & $.34$ & $.34$ & $.32$ & $.35$ & $.34$ & $.34$ & $\underline{.39}$ & $.15$ & $.34$ & $.17$ & $-1.59$ & $.35$ & $\mathbf{.41}$ \\
\bottomrule
\end{tabular}
\end{table}

\begin{table}[!ht]
\centering
\footnotesize
\caption{\textbf{Per-concept $\ell_1$ ($\uparrow$) evaluation of steering methods for SigLIP with $\lambda$ chosen by MAE.}}
\label{tab:per-concept-siglip-mae-l1}
\begin{tabular}{lcccccccccccccc}
\toprule
Concept & \rotatebox{90}{AurA} & \rotatebox{90}{SVM} & \rotatebox{90}{LogReg} & \rotatebox{90}{Linear-AcT} & \rotatebox{90}{Linear-AcT$^*$} & \rotatebox{90}{LAT} & \rotatebox{90}{DiffMean} & \rotatebox{90}{Local DiffMean} & \rotatebox{90}{Dual (Primal MD)} & \rotatebox{90}{Dual$^*$ (Primal MD)} & \rotatebox{90}{Dual (Dual MD)} & \rotatebox{90}{Dual$^*$ (Dual MD)} & \rotatebox{90}{ODESteer} & \rotatebox{90}{MLP} \\
\midrule
Attractive & $.11$ & $.06$ & $.05$ & $.24$ & $.26$ & $.23$ & $.23$ & $\underline{.27}$ & $.22$ & $.23$ & $.00$ & $.01$ & $.21$ & $\mathbf{.28}$ \\
Bald & $.13$ & $.26$ & $.26$ & $.22$ & $.27$ & $.26$ & $.27$ & $\underline{.32}$ & $.16$ & $.26$ & $.03$ & $.05$ & $.24$ & $\mathbf{.33}$ \\
Bangs & $.07$ & $.08$ & $.06$ & $.12$ & $\underline{.15}$ & $\underline{.15}$ & $\underline{.15}$ & $\mathbf{.19}$ & $.11$ & $\underline{.15}$ & $.01$ & $.03$ & $.13$ & $\mathbf{.19}$ \\
Black Hair & $.07$ & $.06$ & $.08$ & $.15$ & $\underline{.18}$ & $.17$ & $.17$ & $\mathbf{.20}$ & $.12$ & $.16$ & $.02$ & $.06$ & $.15$ & $\mathbf{.20}$ \\
Blond Hair & $.12$ & $.24$ & $.24$ & $.24$ & $.25$ & $.24$ & $.24$ & $\underline{.27}$ & $.12$ & $.24$ & $.06$ & $.14$ & $.22$ & $\mathbf{.28}$ \\
Blurry & $.05$ & $.08$ & $.05$ & $.07$ & $.09$ & $.10$ & $\underline{.11}$ & $\mathbf{.12}$ & $.10$ & $\underline{.11}$ & $.00$ & $.00$ & $.09$ & $\mathbf{.12}$ \\
Brown Hair & $.11$ & $.21$ & $.22$ & $.23$ & $.25$ & $.22$ & $.22$ & $\underline{.27}$ & $.14$ & $.22$ & $.06$ & $.10$ & $.21$ & $\mathbf{.28}$ \\
\bottomrule
\end{tabular}
\end{table}

\begin{table}[!ht]
\centering
\footnotesize
\caption{\textbf{Per-concept cosine ($\uparrow$) evaluation of steering methods for SigLIP with $\lambda$ chosen by MAE.}}
\label{tab:per-concept-siglip-mae-cos}
\begin{tabular}{lcccccccccccccc}
\toprule
Concept & \rotatebox{90}{AurA} & \rotatebox{90}{SVM} & \rotatebox{90}{LogReg} & \rotatebox{90}{Linear-AcT} & \rotatebox{90}{Linear-AcT$^*$} & \rotatebox{90}{LAT} & \rotatebox{90}{DiffMean} & \rotatebox{90}{Local DiffMean} & \rotatebox{90}{Dual (Primal MD)} & \rotatebox{90}{Dual$^*$ (Primal MD)} & \rotatebox{90}{Dual (Dual MD)} & \rotatebox{90}{Dual$^*$ (Dual MD)} & \rotatebox{90}{ODESteer} & \rotatebox{90}{MLP} \\
\midrule
Attractive & $.21$ & $.12$ & $.11$ & $.41$ & $\underline{.45}$ & $.42$ & $.42$ & $\mathbf{.47}$ & $.40$ & $.42$ & $.01$ & $.01$ & $.39$ & $\mathbf{.47}$ \\
Bald & $.23$ & $.43$ & $.44$ & $.36$ & $.44$ & $.44$ & $.44$ & $\underline{.52}$ & $.29$ & $.44$ & $.05$ & $.10$ & $.41$ & $\mathbf{.53}$ \\
Bangs & $.12$ & $.15$ & $.11$ & $.21$ & $.26$ & $.26$ & $.26$ & $\underline{.32}$ & $.21$ & $.26$ & $.01$ & $.05$ & $.24$ & $\mathbf{.33}$ \\
Black Hair & $.13$ & $.12$ & $.15$ & $.26$ & $\underline{.31}$ & $.30$ & $.30$ & $\mathbf{.35}$ & $.22$ & $.30$ & $.04$ & $.11$ & $.28$ & $\mathbf{.35}$ \\
Blond Hair & $.21$ & $.42$ & $.42$ & $.41$ & $.44$ & $.43$ & $.43$ & $\underline{.46}$ & $.22$ & $.43$ & $.12$ & $.26$ & $.39$ & $\mathbf{.47}$ \\
Blurry & $.08$ & $.16$ & $.11$ & $.15$ & $.18$ & $.19$ & $\underline{.20}$ & $\mathbf{.22}$ & $.19$ & $\underline{.20}$ & $.00$ & $.00$ & $.19$ & $\mathbf{.22}$ \\
Brown Hair & $.20$ & $.38$ & $.39$ & $.40$ & $.43$ & $.41$ & $.40$ & $\underline{.47}$ & $.28$ & $.40$ & $.11$ & $.19$ & $.37$ & $\mathbf{.48}$ \\
\bottomrule
\end{tabular}
\end{table}

\begin{table}[!ht]
\centering
\footnotesize
\caption{\textbf{Per-concept logit difference $\Delta\mathrm{logit}$ ($\uparrow$) evaluation of steering methods for SigLIP with $\lambda$ chosen by MAE.}}
\label{tab:per-concept-siglip-mae-logit}
\begin{tabular}{lcccccccccccccc}
\toprule
Concept & \rotatebox{90}{AurA} & \rotatebox{90}{SVM} & \rotatebox{90}{LogReg} & \rotatebox{90}{Linear-AcT} & \rotatebox{90}{Linear-AcT$^*$} & \rotatebox{90}{LAT} & \rotatebox{90}{DiffMean} & \rotatebox{90}{Local DiffMean} & \rotatebox{90}{Dual (Primal MD)} & \rotatebox{90}{Dual$^*$ (Primal MD)} & \rotatebox{90}{Dual (Dual MD)} & \rotatebox{90}{Dual$^*$ (Dual MD)} & \rotatebox{90}{ODESteer} & \rotatebox{90}{MLP} \\
\midrule
Attractive & $.06$ & $.02$ & $.02$ & $.02$ & $.03$ & $.06$ & $.06$ & $.09$ & $.05$ & $\underline{.17}$ & $.11$ & $\mathbf{.95}$ & $.08$ & $-.04$ \\
Bald & $.58$ & $.96$ & $\underline{1.02}$ & $1.23$ & $\mathbf{1.01}$ & $1.04$ & $1.03$ & $1.08$ & $.10$ & $\underline{.98}$ & $.41$ & $\underline{.98}$ & $.96$ & $.95$ \\
Bangs & $.56$ & $\mathbf{.90}$ & $.64$ & $1.42$ & $1.35$ & $1.34$ & $1.38$ & $1.47$ & $.16$ & $1.29$ & $.34$ & $1.51$ & $\underline{1.16}$ & $1.18$ \\
Black Hair & $.44$ & $.43$ & $.56$ & $1.28$ & $\underline{.96}$ & $.95$ & $.95$ & $.94$ & $.15$ & $.95$ & $.28$ & $.68$ & $.83$ & $\mathbf{.97}$ \\
Blond Hair & $.47$ & $1.10$ & $1.05$ & $1.10$ & $1.02$ & $\mathbf{1.00}$ & $\underline{1.01}$ & $1.03$ & $.05$ & $\underline{.99}$ & $.29$ & $.74$ & $.89$ & $.96$ \\
Blurry & $.89$ & $.61$ & $.29$ & $1.20$ & $.93$ & $1.15$ & $\underline{1.05}$ & $1.30$ & $.26$ & $.82$ & $.28$ & $.08$ & $.79$ & $\mathbf{.99}$ \\
Brown Hair & $.28$ & $\mathbf{.66}$ & $.61$ & $.45$ & $.53$ & $.57$ & $.58$ & $.62$ & $.05$ & $\underline{.65}$ & $.10$ & $-1.50$ & $.57$ & $.56$ \\
\bottomrule
\end{tabular}
\end{table}

\begin{table}[!ht]
\centering
\footnotesize
\caption{\textbf{Per-concept off-target logit difference $\Delta\mathrm{logit}_{\mathrm{off}}$ ($\uparrow$) evaluation of steering methods for SigLIP with $\lambda$ chosen by MAE.}}
\label{tab:per-concept-siglip-mae-logit-off}
\begin{tabular}{lcccccccccccccc}
\toprule
Concept & \rotatebox{90}{AurA} & \rotatebox{90}{SVM} & \rotatebox{90}{LogReg} & \rotatebox{90}{Linear-AcT} & \rotatebox{90}{Linear-AcT$^*$} & \rotatebox{90}{LAT} & \rotatebox{90}{DiffMean} & \rotatebox{90}{Local DiffMean} & \rotatebox{90}{Dual (Primal MD)} & \rotatebox{90}{Dual$^*$ (Primal MD)} & \rotatebox{90}{Dual (Dual MD)} & \rotatebox{90}{Dual$^*$ (Dual MD)} & \rotatebox{90}{ODESteer} & \rotatebox{90}{MLP} \\
\midrule
Attractive & $.03$ & $.09$ & $.07$ & $.20$ & $.24$ & $.20$ & $.20$ & $\underline{.26}$ & $.11$ & $.23$ & $.07$ & $.09$ & $.15$ & $\mathbf{.29}$ \\
Bald & $.23$ & $.28$ & $.30$ & $.25$ & $.31$ & $.30$ & $.30$ & $\mathbf{.36}$ & $.02$ & $.22$ & $.02$ & $-1.31$ & $.29$ & $\underline{.35}$ \\
Bangs & $-.06$ & $\underline{.05}$ & $.02$ & $-.01$ & $.01$ & $-.01$ & $.01$ & $\underline{.05}$ & $.03$ & $-.10$ & $-.08$ & $-2.09$ & $-.16$ & $\mathbf{.06}$ \\
Black Hair & $.09$ & $.08$ & $.10$ & $.10$ & $\underline{.13}$ & $\underline{.13}$ & $\underline{.13}$ & $\underline{.13}$ & $.06$ & $\mathbf{.14}$ & $-.01$ & $-.18$ & $.10$ & $.12$ \\
Blond Hair & $.27$ & $.35$ & $.34$ & $.32$ & $.34$ & $.34$ & $.34$ & $\underline{.36}$ & $.15$ & $.33$ & $.14$ & $-.10$ & $.30$ & $\mathbf{.37}$ \\
Blurry & $.00$ & $.02$ & $-.07$ & $-.00$ & $.06$ & $.07$ & $.07$ & $\underline{.10}$ & $-.03$ & $.05$ & $-.02$ & $-.01$ & $.09$ & $\mathbf{.13}$ \\
Brown Hair & $.25$ & $.34$ & $.34$ & $.32$ & $.35$ & $.35$ & $.34$ & $\underline{.39}$ & $.15$ & $.34$ & $.18$ & $-1.51$ & $.35$ & $\mathbf{.41}$ \\
\bottomrule
\end{tabular}
\end{table}

\begin{table}[!ht]
\centering
\footnotesize
\caption{\textbf{Per-concept $\ell_1$ ($\uparrow$) evaluation of steering methods for CLIP with $\lambda$ chosen by COS.}}
\label{tab:per-concept-clip-cos-l1}
\begin{tabular}{lcccccccccccccc}
\toprule
Concept & \rotatebox{90}{AurA} & \rotatebox{90}{SVM} & \rotatebox{90}{LogReg} & \rotatebox{90}{Linear-AcT} & \rotatebox{90}{Linear-AcT$^*$} & \rotatebox{90}{LAT} & \rotatebox{90}{DiffMean} & \rotatebox{90}{Local DiffMean} & \rotatebox{90}{Dual (Primal MD)} & \rotatebox{90}{Dual$^*$ (Primal MD)} & \rotatebox{90}{Dual (Dual MD)} & \rotatebox{90}{Dual$^*$ (Dual MD)} & \rotatebox{90}{ODESteer} & \rotatebox{90}{MLP} \\
\midrule
Attractive & $.09$ & $.05$ & $.05$ & $.22$ & $.24$ & $.19$ & $.19$ & $\underline{.25}$ & $.18$ & $.19$ & $.00$ & $.01$ & $.20$ & $\mathbf{.27}$ \\
Bald & $.11$ & $.23$ & $.24$ & $.23$ & $.25$ & $.24$ & $.24$ & $\underline{.32}$ & $.17$ & $.24$ & $.03$ & $.05$ & $.22$ & $\mathbf{.33}$ \\
Bangs & $.07$ & $.11$ & $.12$ & $.12$ & $\underline{.15}$ & $.14$ & $\underline{.15}$ & $\mathbf{.18}$ & $.11$ & $.14$ & $.01$ & $.03$ & $.13$ & $\mathbf{.18}$ \\
Black Hair & $.08$ & $.07$ & $.11$ & $.14$ & $\underline{.15}$ & $\underline{.15}$ & $\underline{.15}$ & $\mathbf{.20}$ & $.10$ & $\underline{.15}$ & $.01$ & $.04$ & $.14$ & $\mathbf{.20}$ \\
Blond Hair & $.11$ & $.12$ & $.19$ & $.24$ & $.26$ & $.25$ & $.25$ & $\underline{.28}$ & $.14$ & $.24$ & $.04$ & $.09$ & $.23$ & $\mathbf{.29}$ \\
Blurry & $.05$ & $.07$ & $.04$ & $.12$ & $\underline{.14}$ & $\underline{.14}$ & $\underline{.14}$ & $\mathbf{.17}$ & $.13$ & $\underline{.14}$ & $-.00$ & $.00$ & $.11$ & $\mathbf{.17}$ \\
Brown Hair & $.09$ & $.20$ & $.20$ & $.23$ & $.24$ & $.20$ & $.20$ & $\underline{.28}$ & $.12$ & $.20$ & $.05$ & $.09$ & $.20$ & $\mathbf{.30}$ \\
\bottomrule
\end{tabular}
\end{table}

\begin{table}[!ht]
\centering
\footnotesize
\caption{\textbf{Per-concept cosine ($\uparrow$) evaluation of steering methods for CLIP with $\lambda$ chosen by COS.}}
\label{tab:per-concept-clip-cos-cos}
\begin{tabular}{lcccccccccccccc}
\toprule
Concept & \rotatebox{90}{AurA} & \rotatebox{90}{SVM} & \rotatebox{90}{LogReg} & \rotatebox{90}{Linear-AcT} & \rotatebox{90}{Linear-AcT$^*$} & \rotatebox{90}{LAT} & \rotatebox{90}{DiffMean} & \rotatebox{90}{Local DiffMean} & \rotatebox{90}{Dual (Primal MD)} & \rotatebox{90}{Dual$^*$ (Primal MD)} & \rotatebox{90}{Dual (Dual MD)} & \rotatebox{90}{Dual$^*$ (Dual MD)} & \rotatebox{90}{ODESteer} & \rotatebox{90}{MLP} \\
\midrule
Attractive & $.19$ & $.10$ & $.10$ & $.42$ & $.47$ & $.44$ & $.44$ & $\underline{.49}$ & $.39$ & $.41$ & $.01$ & $.01$ & $.38$ & $\mathbf{.50}$ \\
Bald & $.19$ & $.40$ & $.41$ & $.38$ & $.41$ & $.40$ & $.40$ & $\underline{.51}$ & $.30$ & $.41$ & $.05$ & $.10$ & $.38$ & $\mathbf{.52}$ \\
Bangs & $.12$ & $.19$ & $.20$ & $.20$ & $.25$ & $.24$ & $.24$ & $\mathbf{.30}$ & $.19$ & $.25$ & $.02$ & $.05$ & $.23$ & $\underline{.29}$ \\
Black Hair & $.14$ & $.14$ & $.19$ & $.24$ & $.27$ & $.27$ & $.27$ & $\mathbf{.35}$ & $.19$ & $.26$ & $.02$ & $.08$ & $.25$ & $\underline{.34}$ \\
Blond Hair & $.18$ & $.22$ & $.33$ & $.38$ & $.43$ & $.41$ & $.41$ & $\underline{.46}$ & $.26$ & $.41$ & $.08$ & $.16$ & $.39$ & $\mathbf{.47}$ \\
Blurry & $.09$ & $.18$ & $.10$ & $.21$ & $.26$ & $.26$ & $.26$ & $\mathbf{.31}$ & $.27$ & $.28$ & $.00$ & $.01$ & $.26$ & $\underline{.29}$ \\
Brown Hair & $.15$ & $.34$ & $.35$ & $.39$ & $.41$ & $.38$ & $.39$ & $\underline{.49}$ & $.24$ & $.37$ & $.10$ & $.16$ & $.35$ & $\mathbf{.50}$ \\
\bottomrule
\end{tabular}
\end{table}

\begin{table}[!ht]
\centering
\footnotesize
\caption{\textbf{Per-concept target logit difference $\Delta\mathrm{logit}$ ($\uparrow$) evaluation of steering methods for CLIP with $\lambda$ chosen by COS.}}
\label{tab:per-concept-clip-cos-logit}
\begin{tabular}{lcccccccccccccc}
\toprule
Concept & \rotatebox{90}{AurA} & \rotatebox{90}{SVM} & \rotatebox{90}{LogReg} & \rotatebox{90}{Linear-AcT} & \rotatebox{90}{Linear-AcT$^*$} & \rotatebox{90}{LAT} & \rotatebox{90}{DiffMean} & \rotatebox{90}{Local DiffMean} & \rotatebox{90}{Dual (Primal MD)} & \rotatebox{90}{Dual$^*$ (Primal MD)} & \rotatebox{90}{Dual (Dual MD)} & \rotatebox{90}{Dual$^*$ (Dual MD)} & \rotatebox{90}{ODESteer} & \rotatebox{90}{MLP} \\
\midrule
Attractive & $.87$ & $.50$ & $.50$ & $.33$ & $\mathbf{.96}$ & $1.20$ & $1.24$ & $1.29$ & $1.48$ & $1.43$ & $-.08$ & $-.18$ & $1.35$ & $\underline{.95}$ \\
Bald & $.66$ & $1.08$ & $1.10$ & $1.19$ & $1.06$ & $1.11$ & $1.13$ & $1.08$ & $.12$ & $1.07$ & $.51$ & $\mathbf{1.01}$ & $\underline{.95}$ & $.88$ \\
Bangs & $\underline{.79}$ & $1.23$ & $1.27$ & $1.76$ & $1.45$ & $1.52$ & $1.56$ & $1.48$ & $-.06$ & $1.43$ & $.56$ & $1.51$ & $1.46$ & $\mathbf{1.12}$ \\
Black Hair & $.35$ & $.34$ & $.53$ & $.65$ & $.55$ & $.60$ & $.59$ & $\underline{.74}$ & $-.09$ & $.64$ & $-.07$ & $.62$ & $.56$ & $\mathbf{.76}$ \\
Blond Hair & $.66$ & $1.09$ & $1.31$ & $\underline{1.08}$ & $\mathbf{1.06}$ & $1.11$ & $1.14$ & $1.09$ & $-.06$ & $1.14$ & $.37$ & $1.14$ & $1.26$ & $\mathbf{.94}$ \\
Blurry & $1.45$ & $.51$ & $.40$ & $1.26$ & $\underline{1.01}$ & $.96$ & $\underline{1.01}$ & $\mathbf{1.00}$ & $.32$ & $.71$ & $.06$ & $.34$ & $.79$ & $.92$ \\
Brown Hair & $.15$ & $.27$ & $.30$ & $.29$ & $.27$ & $.30$ & $.30$ & $\mathbf{.34}$ & $.23$ & $\underline{.31}$ & $-.00$ & $.05$ & $\mathbf{.34}$ & $.10$ \\
\bottomrule
\end{tabular}
\end{table}

\begin{table}[!ht]
\centering
\footnotesize
\caption{\textbf{Per-concept off-target logit difference $\Delta\mathrm{logit}_{\mathrm{off}}$ ($\uparrow$) evaluation of steering methods for CLIP with $\lambda$ chosen by COS.}}
\label{tab:per-concept-clip-cos-logit-off}
\begin{tabular}{lcccccccccccccc}
\toprule
Concept & \rotatebox{90}{AurA} & \rotatebox{90}{SVM} & \rotatebox{90}{LogReg} & \rotatebox{90}{Linear-AcT} & \rotatebox{90}{Linear-AcT$^*$} & \rotatebox{90}{LAT} & \rotatebox{90}{DiffMean} & \rotatebox{90}{Local DiffMean} & \rotatebox{90}{Dual (Primal MD)} & \rotatebox{90}{Dual$^*$ (Primal MD)} & \rotatebox{90}{Dual (Dual MD)} & \rotatebox{90}{Dual$^*$ (Dual MD)} & \rotatebox{90}{ODESteer} & \rotatebox{90}{MLP} \\
\midrule
Attractive & $-.12$ & $-.22$ & $-.20$ & $\mathbf{.19}$ & $.15$ & $-.02$ & $-.10$ & $\underline{.17}$ & $-.65$ & $-.34$ & $-.02$ & $.03$ & $-.22$ & $.10$ \\
Bald & $-.07$ & $.18$ & $.15$ & $.11$ & $.16$ & $.13$ & $.13$ & $\mathbf{.23}$ & $-.10$ & $.14$ & $.12$ & $.00$ & $.14$ & $\underline{.20}$ \\
Bangs & $.10$ & $.08$ & $.08$ & $.13$ & $\underline{.15}$ & $\underline{.15}$ & $\underline{.15}$ & $.14$ & $.08$ & $\underline{.15}$ & $.08$ & $.04$ & $\mathbf{.16}$ & $.12$ \\
Black Hair & $.08$ & $.12$ & $.10$ & $.09$ & $.09$ & $\underline{.13}$ & $\underline{.13}$ & $\mathbf{.16}$ & $.02$ & $\underline{.13}$ & $-.08$ & $-.05$ & $.12$ & $.10$ \\
Blond Hair & $.09$ & $.01$ & $.14$ & $.39$ & $\underline{.40}$ & $.39$ & $.39$ & $\mathbf{.44}$ & $.11$ & $.39$ & $.16$ & $.30$ & $.24$ & $\underline{.40}$ \\
Blurry & $-.23$ & $-.28$ & $-.23$ & $.12$ & $.26$ & $\underline{.27}$ & $\underline{.27}$ & $\mathbf{.30}$ & $.22$ & $.16$ & $-.07$ & $-.14$ & $.14$ & $.26$ \\
Brown Hair & $.17$ & $.16$ & $.22$ & $.44$ & $.47$ & $.42$ & $.42$ & $\underline{.48}$ & $.03$ & $.37$ & $.14$ & $.41$ & $.26$ & $\mathbf{.53}$ \\
\bottomrule
\end{tabular}
\end{table}

\begin{table}[!ht]
\centering
\footnotesize
\caption{\textbf{Per-concept $\ell_1$ ($\uparrow$) evaluation of steering methods for CLIP with $\lambda$ chosen by MAE.}}
\label{tab:per-concept-clip-mae-l1}
\begin{tabular}{lcccccccccccccc}
\toprule
Concept & \rotatebox{90}{AurA} & \rotatebox{90}{SVM} & \rotatebox{90}{LogReg} & \rotatebox{90}{Linear-AcT} & \rotatebox{90}{Linear-AcT$^*$} & \rotatebox{90}{LAT} & \rotatebox{90}{DiffMean} & \rotatebox{90}{Local DiffMean} & \rotatebox{90}{Dual (Primal MD)} & \rotatebox{90}{Dual$^*$ (Primal MD)} & \rotatebox{90}{Dual (Dual MD)} & \rotatebox{90}{Dual$^*$ (Dual MD)} & \rotatebox{90}{ODESteer} & \rotatebox{90}{MLP} \\
\midrule
Attractive & $.10$ & $.05$ & $.05$ & $.22$ & $.24$ & $.20$ & $.20$ & $\underline{.25}$ & $.19$ & $.20$ & $.00$ & $.01$ & $.20$ & $\mathbf{.27}$ \\
Bald & $.11$ & $.23$ & $.24$ & $.23$ & $.25$ & $.24$ & $.24$ & $\underline{.32}$ & $.17$ & $.24$ & $.03$ & $.05$ & $.22$ & $\mathbf{.33}$ \\
Bangs & $.07$ & $.11$ & $.12$ & $.12$ & $\underline{.15}$ & $.14$ & $\underline{.15}$ & $\mathbf{.18}$ & $.11$ & $.14$ & $.01$ & $.03$ & $.13$ & $\mathbf{.18}$ \\
Black Hair & $.08$ & $.07$ & $.11$ & $.14$ & $.16$ & $.15$ & $.15$ & $\mathbf{.21}$ & $.10$ & $.15$ & $.01$ & $.04$ & $.14$ & $\underline{.20}$ \\
Blond Hair & $.11$ & $.12$ & $.19$ & $.24$ & $.26$ & $.25$ & $.25$ & $\underline{.28}$ & $.14$ & $.25$ & $.04$ & $.09$ & $.23$ & $\mathbf{.29}$ \\
Blurry & $.05$ & $.08$ & $.04$ & $.12$ & $.14$ & $\underline{.15}$ & $\underline{.15}$ & $\mathbf{.17}$ & $.13$ & $.14$ & $.00$ & $.00$ & $.11$ & $\mathbf{.17}$ \\
Brown Hair & $.09$ & $.20$ & $.20$ & $.23$ & $.24$ & $.21$ & $.21$ & $\underline{.29}$ & $.12$ & $.21$ & $.05$ & $.09$ & $.20$ & $\mathbf{.30}$ \\
\bottomrule
\end{tabular}
\end{table}

\begin{table}[!ht]
\centering
\footnotesize
\caption{\textbf{Per-concept cosine ($\uparrow$) evaluation of steering methods for CLIP with $\lambda$ chosen by MAE.}}
\label{tab:per-concept-clip-mae-cos}
\begin{tabular}{lcccccccccccccc}
\toprule
Concept & \rotatebox{90}{AurA} & \rotatebox{90}{SVM} & \rotatebox{90}{LogReg} & \rotatebox{90}{Linear-AcT} & \rotatebox{90}{Linear-AcT$^*$} & \rotatebox{90}{LAT} & \rotatebox{90}{DiffMean} & \rotatebox{90}{Local DiffMean} & \rotatebox{90}{Dual (Primal MD)} & \rotatebox{90}{Dual$^*$ (Primal MD)} & \rotatebox{90}{Dual (Dual MD)} & \rotatebox{90}{Dual$^*$ (Dual MD)} & \rotatebox{90}{ODESteer} & \rotatebox{90}{MLP} \\
\midrule
Attractive & $.19$ & $.10$ & $.10$ & $.42$ & $.46$ & $.42$ & $.43$ & $\underline{.48}$ & $.38$ & $.40$ & $.01$ & $.01$ & $.38$ & $\mathbf{.50}$ \\
Bald & $.19$ & $.40$ & $.41$ & $.38$ & $.41$ & $.40$ & $.40$ & $\underline{.51}$ & $.30$ & $.41$ & $.05$ & $.10$ & $.38$ & $\mathbf{.52}$ \\
Bangs & $.12$ & $.19$ & $.20$ & $.20$ & $.25$ & $.24$ & $.24$ & $\mathbf{.30}$ & $.19$ & $.25$ & $.02$ & $.05$ & $.23$ & $\underline{.29}$ \\
Black Hair & $.14$ & $.13$ & $.19$ & $.24$ & $.27$ & $.27$ & $.27$ & $\mathbf{.35}$ & $.19$ & $.26$ & $.02$ & $.07$ & $.25$ & $\underline{.34}$ \\
Blond Hair & $.18$ & $.22$ & $.33$ & $.38$ & $.43$ & $.41$ & $.41$ & $\underline{.46}$ & $.26$ & $.41$ & $.08$ & $.15$ & $.39$ & $\mathbf{.47}$ \\
Blurry & $.09$ & $.17$ & $.09$ & $.21$ & $.26$ & $.25$ & $.26$ & $\mathbf{.30}$ & $.26$ & $.27$ & $.00$ & $.00$ & $.25$ & $\underline{.29}$ \\
Brown Hair & $.15$ & $.34$ & $.35$ & $.39$ & $.41$ & $.38$ & $.38$ & $\underline{.49}$ & $.24$ & $.37$ & $.09$ & $.16$ & $.35$ & $\mathbf{.50}$ \\
\bottomrule
\end{tabular}
\end{table}

\begin{table}[!ht]
\centering
\footnotesize
\caption{\textbf{Per-concept target logit difference $\Delta\mathrm{logit}$ ($\uparrow$) evaluation of steering methods for CLIP with $\lambda$ chosen by MAE.}}
\label{tab:per-concept-clip-mae-logit}
\begin{tabular}{lcccccccccccccc}
\toprule
Concept & \rotatebox{90}{AurA} & \rotatebox{90}{SVM} & \rotatebox{90}{LogReg} & \rotatebox{90}{Linear-AcT} & \rotatebox{90}{Linear-AcT$^*$} & \rotatebox{90}{LAT} & \rotatebox{90}{DiffMean} & \rotatebox{90}{Local DiffMean} & \rotatebox{90}{Dual (Primal MD)} & \rotatebox{90}{Dual$^*$ (Primal MD)} & \rotatebox{90}{Dual (Dual MD)} & \rotatebox{90}{Dual$^*$ (Dual MD)} & \rotatebox{90}{ODESteer} & \rotatebox{90}{MLP} \\
\midrule
Attractive & $.53$ & $.34$ & $.35$ & $.33$ & $.71$ & $.78$ & $.81$ & $\mathbf{.95}$ & $1.15$ & $\underline{1.13}$ & $-.10$ & $-.29$ & $1.45$ & $.77$ \\
Bald & $.62$ & $\mathbf{1.03}$ & $1.06$ & $1.19$ & $\underline{1.04}$ & $1.08$ & $1.10$ & $1.05$ & $.10$ & $\mathbf{1.03}$ & $.45$ & $.92$ & $.95$ & $.87$ \\
Bangs & $.75$ & $\underline{1.17}$ & $1.21$ & $1.76$ & $1.44$ & $1.51$ & $1.56$ & $1.47$ & $-.06$ & $1.47$ & $.57$ & $1.51$ & $1.47$ & $\mathbf{1.13}$ \\
Black Hair & $.33$ & $.32$ & $.50$ & $.65$ & $.55$ & $.58$ & $.58$ & $\underline{.70}$ & $-.09$ & $.63$ & $-.14$ & $.57$ & $.58$ & $\mathbf{.74}$ \\
Blond Hair & $.62$ & $1.06$ & $1.29$ & $1.08$ & $\mathbf{1.03}$ & $1.06$ & $1.10$ & $\underline{1.05}$ & $-.06$ & $1.06$ & $.32$ & $1.07$ & $1.26$ & $.91$ \\
Blurry & $1.26$ & $.38$ & $.29$ & $1.26$ & $\underline{1.03}$ & $1.07$ & $1.10$ & $1.09$ & $.31$ & $.73$ & $.02$ & $.20$ & $.73$ & $\mathbf{.98}$ \\
Brown Hair & $.08$ & $.14$ & $.16$ & $\mathbf{.29}$ & $.22$ & $.18$ & $.16$ & $.22$ & $.15$ & $.16$ & $-.08$ & $-.04$ & $\underline{.24}$ & $.06$ \\
\bottomrule
\end{tabular}
\end{table}

\begin{table}[!ht]
\centering
\footnotesize
\caption{\textbf{Per-concept off-target logit difference $\Delta\mathrm{logit}_{\mathrm{off}}$ ($\uparrow$) evaluation of steering methods for CLIP with $\lambda$ chosen by MAE.}}
\label{tab:per-concept-clip-mae-logit-off}
\begin{tabular}{lcccccccccccccc}
\toprule
Concept & \rotatebox{90}{AurA} & \rotatebox{90}{SVM} & \rotatebox{90}{LogReg} & \rotatebox{90}{Linear-AcT} & \rotatebox{90}{Linear-AcT$^*$} & \rotatebox{90}{LAT} & \rotatebox{90}{DiffMean} & \rotatebox{90}{Local DiffMean} & \rotatebox{90}{Dual (Primal MD)} & \rotatebox{90}{Dual$^*$ (Primal MD)} & \rotatebox{90}{Dual (Dual MD)} & \rotatebox{90}{Dual$^*$ (Dual MD)} & \rotatebox{90}{ODESteer} & \rotatebox{90}{MLP} \\
\midrule
Attractive & $.03$ & $-.12$ & $-.11$ & $\underline{.19}$ & $.18$ & $.15$ & $.10$ & $\mathbf{.23}$ & $-.41$ & $-.13$ & $-.01$ & $.04$ & $-.25$ & $.11$ \\
Bald & $-.05$ & $.18$ & $.16$ & $.11$ & $.17$ & $.14$ & $.14$ & $\mathbf{.24}$ & $-.08$ & $.15$ & $.12$ & $.03$ & $.14$ & $\underline{.20}$ \\
Bangs & $.10$ & $.08$ & $.08$ & $.13$ & $\underline{.15}$ & $\underline{.15}$ & $\underline{.15}$ & $.14$ & $.08$ & $\underline{.15}$ & $.05$ & $.05$ & $\mathbf{.16}$ & $.11$ \\
Black Hair & $.07$ & $.12$ & $.10$ & $.09$ & $.09$ & $.12$ & $.12$ & $\mathbf{.15}$ & $.01$ & $\underline{.13}$ & $-.02$ & $-.02$ & $.12$ & $.10$ \\
Blond Hair & $.09$ & $.01$ & $.14$ & $.39$ & $\underline{.41}$ & $.40$ & $.40$ & $\mathbf{.44}$ & $.12$ & $.39$ & $.17$ & $.31$ & $.24$ & $\underline{.41}$ \\
Blurry & $-.09$ & $-.26$ & $-.19$ & $.12$ & $\mathbf{.27}$ & $\mathbf{.27}$ & $\underline{.26}$ & $\mathbf{.27}$ & $.20$ & $.13$ & $-.02$ & $-.06$ & $.12$ & $\underline{.26}$ \\
Brown Hair & $.16$ & $.18$ & $.24$ & $.44$ & $.47$ & $.44$ & $.44$ & $\underline{.49}$ & $.04$ & $.38$ & $.15$ & $.41$ & $.27$ & $\mathbf{.53}$ \\
\bottomrule
\end{tabular}
\end{table}

\begin{table}[!ht]
\centering
\footnotesize
\caption{\textbf{Per-concept $\ell_1$ ($\uparrow$) evaluation of steering methods for DINOv2 with $\lambda$ chosen by COS.}}
\label{tab:per-concept-dinov2-cos-l1}
\begin{tabular}{lcccccccccc}
\toprule
Concept & \rotatebox{90}{AurA} & \rotatebox{90}{SVM} & \rotatebox{90}{LogReg} & \rotatebox{90}{Linear-AcT} & \rotatebox{90}{Linear-AcT$^*$} & \rotatebox{90}{LAT} & \rotatebox{90}{DiffMean} & \rotatebox{90}{Local DiffMean} & \rotatebox{90}{ODESteer} & \rotatebox{90}{MLP} \\
\midrule
Attractive & $.10$ & $.03$ & $.02$ & $.16$ & $.20$ & $.20$ & $.20$ & $\underline{.26}$ & $.18$ & $\mathbf{.27}$ \\
Bald & $.07$ & $.08$ & $.06$ & $.12$ & $\underline{.15}$ & $.14$ & $.14$ & $\mathbf{.17}$ & $.13$ & $\mathbf{.17}$ \\
Bangs & $.05$ & $.06$ & $.04$ & $.08$ & $\underline{.11}$ & $.10$ & $\underline{.11}$ & $\mathbf{.13}$ & $.10$ & $\mathbf{.13}$ \\
Black Hair & $.05$ & $.04$ & $.04$ & $.08$ & $.10$ & $.10$ & $.10$ & $\mathbf{.13}$ & $.09$ & $\underline{.12}$ \\
Blond Hair & $.07$ & $.09$ & $.06$ & $.11$ & $.14$ & $.14$ & $.14$ & $\underline{.16}$ & $.12$ & $\mathbf{.17}$ \\
Blurry & $.03$ & $.03$ & $.02$ & $.05$ & $.06$ & $.06$ & $\underline{.07}$ & $\mathbf{.09}$ & $.06$ & $\mathbf{.09}$ \\
Brown Hair & $.05$ & $.05$ & $.04$ & $.09$ & $.11$ & $.10$ & $.10$ & $\underline{.13}$ & $.09$ & $\mathbf{.14}$ \\
\bottomrule
\end{tabular}
\end{table}

\begin{table}[!ht]
\centering
\footnotesize
\caption{\textbf{Per-concept cosine ($\uparrow$) evaluation of steering methods for DINOv2 with $\lambda$ chosen by COS.}}
\label{tab:per-concept-dinov2-cos-cos}
\begin{tabular}{lcccccccccc}
\toprule
Concept & \rotatebox{90}{AurA} & \rotatebox{90}{SVM} & \rotatebox{90}{LogReg} & \rotatebox{90}{Linear-AcT} & \rotatebox{90}{Linear-AcT$^*$} & \rotatebox{90}{LAT} & \rotatebox{90}{DiffMean} & \rotatebox{90}{Local DiffMean} & \rotatebox{90}{ODESteer} & \rotatebox{90}{MLP} \\
\midrule
Attractive & $.18$ & $.05$ & $.04$ & $.28$ & $.35$ & $.35$ & $.35$ & $\underline{.43}$ & $.31$ & $\mathbf{.44}$ \\
Bald & $.13$ & $.14$ & $.12$ & $.21$ & $\underline{.26}$ & $\underline{.26}$ & $.25$ & $\mathbf{.30}$ & $.23$ & $\mathbf{.30}$ \\
Bangs & $.10$ & $.11$ & $.08$ & $.13$ & $\underline{.20}$ & $.18$ & $\underline{.20}$ & $\mathbf{.23}$ & $.19$ & $\mathbf{.23}$ \\
Black Hair & $.09$ & $.08$ & $.08$ & $.14$ & $.18$ & $.17$ & $.18$ & $\mathbf{.23}$ & $.17$ & $\underline{.22}$ \\
Blond Hair & $.13$ & $.17$ & $.11$ & $.19$ & $\underline{.25}$ & $\underline{.25}$ & $\underline{.25}$ & $\mathbf{.29}$ & $.22$ & $\mathbf{.29}$ \\
Blurry & $.06$ & $.05$ & $.03$ & $.11$ & $.13$ & $.13$ & $.13$ & $\mathbf{.18}$ & $.12$ & $\underline{.17}$ \\
Brown Hair & $.10$ & $.10$ & $.09$ & $.17$ & $\underline{.20}$ & $.19$ & $.19$ & $\mathbf{.25}$ & $.17$ & $\mathbf{.25}$ \\
\bottomrule
\end{tabular}
\end{table}

\begin{table}[!ht]
\centering
\footnotesize
\caption{\textbf{Per-concept $\ell_1$ ($\uparrow$) evaluation of steering methods for DINOv2 with $\lambda$ chosen by MAE.}}
\label{tab:per-concept-dinov2-mae-l1}
\begin{tabular}{lcccccccccc}
\toprule
Concept & \rotatebox{90}{AurA} & \rotatebox{90}{SVM} & \rotatebox{90}{LogReg} & \rotatebox{90}{Linear-AcT} & \rotatebox{90}{Linear-AcT$^*$} & \rotatebox{90}{LAT} & \rotatebox{90}{DiffMean} & \rotatebox{90}{Local DiffMean} & \rotatebox{90}{ODESteer} & \rotatebox{90}{MLP} \\
\midrule
Attractive & $.10$ & $.03$ & $.02$ & $.16$ & $.20$ & $.20$ & $.20$ & $\underline{.26}$ & $.18$ & $\mathbf{.27}$ \\
Bald & $.07$ & $.08$ & $.06$ & $.12$ & $\underline{.15}$ & $.14$ & $.14$ & $\mathbf{.17}$ & $.13$ & $\mathbf{.17}$ \\
Bangs & $.05$ & $.06$ & $.04$ & $.08$ & $\underline{.11}$ & $.10$ & $\underline{.11}$ & $\mathbf{.13}$ & $.10$ & $\mathbf{.13}$ \\
Black Hair & $.05$ & $.04$ & $.04$ & $.08$ & $.10$ & $.10$ & $.10$ & $\mathbf{.13}$ & $.09$ & $\underline{.12}$ \\
Blond Hair & $.07$ & $.09$ & $.06$ & $.11$ & $.14$ & $.14$ & $.14$ & $\underline{.16}$ & $.12$ & $\mathbf{.17}$ \\
Blurry & $.03$ & $.03$ & $.02$ & $.05$ & $.06$ & $\underline{.07}$ & $\underline{.07}$ & $\mathbf{.09}$ & $.06$ & $\mathbf{.09}$ \\
Brown Hair & $.05$ & $.05$ & $.05$ & $.09$ & $.11$ & $.10$ & $.10$ & $\underline{.13}$ & $.09$ & $\mathbf{.14}$ \\
\bottomrule
\end{tabular}
\end{table}

\begin{table}[!ht]
\centering
\footnotesize
\caption{\textbf{Per-concept cosine ($\uparrow$) evaluation of steering methods for DINOv2 with $\lambda$ chosen by MAE.}}
\label{tab:per-concept-dinov2-mae-cos}
\begin{tabular}{lcccccccccc}
\toprule
Concept & \rotatebox{90}{AurA} & \rotatebox{90}{SVM} & \rotatebox{90}{LogReg} & \rotatebox{90}{Linear-AcT} & \rotatebox{90}{Linear-AcT$^*$} & \rotatebox{90}{LAT} & \rotatebox{90}{DiffMean} & \rotatebox{90}{Local DiffMean} & \rotatebox{90}{ODESteer} & \rotatebox{90}{MLP} \\
\midrule
Attractive & $.17$ & $.05$ & $.04$ & $.28$ & $.35$ & $.34$ & $.34$ & $\underline{.43}$ & $.31$ & $\mathbf{.44}$ \\
Bald & $.13$ & $.14$ & $.12$ & $.21$ & $\underline{.26}$ & $.25$ & $.25$ & $\mathbf{.30}$ & $.23$ & $\mathbf{.30}$ \\
Bangs & $.10$ & $.11$ & $.08$ & $.13$ & $\underline{.20}$ & $.18$ & $\underline{.20}$ & $\mathbf{.23}$ & $.18$ & $\mathbf{.23}$ \\
Black Hair & $.09$ & $.08$ & $.08$ & $.14$ & $.18$ & $.17$ & $.18$ & $\mathbf{.23}$ & $.17$ & $\underline{.22}$ \\
Blond Hair & $.12$ & $.17$ & $.11$ & $.19$ & $\underline{.25}$ & $\underline{.25}$ & $\underline{.25}$ & $\mathbf{.29}$ & $.22$ & $\mathbf{.29}$ \\
Blurry & $.06$ & $.05$ & $.03$ & $.11$ & $.12$ & $.13$ & $.13$ & $\mathbf{.18}$ & $.11$ & $\underline{.17}$ \\
Brown Hair & $.10$ & $.10$ & $.09$ & $.17$ & $\underline{.20}$ & $.19$ & $.19$ & $\mathbf{.25}$ & $.17$ & $\mathbf{.25}$ \\
\bottomrule
\end{tabular}
\end{table}

\end{document}